\pdfoutput=1
\RequirePackage{fix-cm}
\documentclass{article}

\usepackage{microtype}
\usepackage{graphicx}
\usepackage{subcaption}
\usepackage{booktabs}
\usepackage{array}
\usepackage{rotating}
\PassOptionsToPackage{hyphens}{url}
\usepackage[hyperfootnotes=false]{hyperref}

\usepackage[preprint]{icml2026}

\hypersetup{pdfsubject={}}

\usepackage{amsmath}
\usepackage{amssymb}
\usepackage{amsthm}
\usepackage{tikz}
\usetikzlibrary{arrows.meta,positioning,fit,backgrounds}
\usepackage[capitalize,noabbrev]{cleveref}
\AtBeginDocument{\let\OrigAppendix\appendix\def\appendix{\OrigAppendix\crefalias{section}{appendix}\crefalias{subsection}{subappendix}\crefalias{subsubsection}{subsubappendix}}}

\theoremstyle{plain}

\theoremstyle{definition}

\theoremstyle{remark}

\makeatletter
\newcommand{\compactalgorithmstyle}{\renewcommand{\fs@ruled}{\def\@fs@cfont{\bfseries}\let\@fs@capt\floatc@ruled
  \def\@fs@pre{\hrule height.8pt depth0pt \kern2pt}\def\@fs@post{\kern2pt\hrule\kern-10pt\relax}\def\@fs@mid{\kern2pt\hrule\kern2pt}\let\@fs@iftopcapt\iftrue}}
\makeatother
\compactalgorithmstyle

\newcommand{\ctChessTask}{Pick up all three orange chess pieces from the slatted table and place them inside the white storage basket}
\newcommand{\ctCarryTask}{Walk up to the shoe rack, pick up the darker slipper sitting between the two cream slippers on the shoe rack, and set it upright on the seat of the cream armchair beside the rack}
\newcommand{\ctShelveTask}{Pick up a green bottle and move it to the upper shelf, and then pick up a dark blue-capped bottle and move that to the upper shelf as well}
\newcommand{\ctTasks}{40}
\newcommand{\ctScenes}{26}
\newcommand{\ctHumanoidTasks}{20}
\newcommand{\ctHumanoidScenes}{11}
\newcommand{\ctDroidTasks}{20}
\newcommand{\ctDroidScenes}{15}

\icmltitlerunning{Evolving Physics Simulators via Next-Frame Prediction with Agent Swarms}

\begin{document}

\renewenvironment{abstract}{\centerline{\large\bf Abstract}\vspace{-0.14in}\begin{list}{}{\leftmargin=0.55em \rightmargin=0.55em \topsep=4pt \partopsep=0pt \parsep=0pt}\item\relax

}{\par\end{list}\vskip 0.06in}

\twocolumn[
  \def\toptitlebar{\hrule height1pt \vskip .14in}
    \def\bottomtitlebar{\vskip .11in \hrule height1pt \vskip .13in}

  \icmltitle{Evolving Physics Simulators via Next-Frame Prediction\texorpdfstring{\\}{ }with Agent Swarms}

  \begin{icmlauthorlist}
      \icmlauthor{Lunjun Zhang}{uoft}
      \icmlauthor{Jimmy Ba}{uoft}
    \end{icmlauthorlist}
    \icmlaffiliation{uoft}{University of Toronto}
    \icmlcorrespondingauthor{Lunjun Zhang}{lunjun@cs.toronto.edu}

  \icmlkeywords{Physics Simulation, World Models, Next-Frame Prediction, Coding Agents, Real-to-Sim}

  \vskip 20pt
  \captionsetup{hypcap=false}{\centering
  \includegraphics[width=0.94\textwidth,trim=0 2.16 0 0,clip]{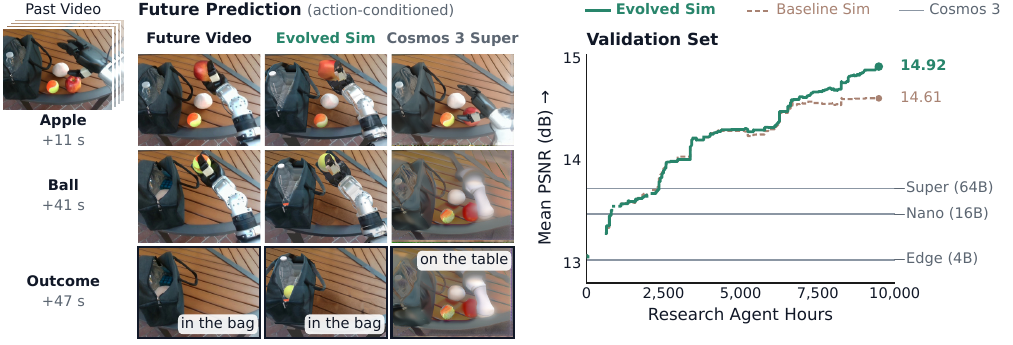}\par
  \captionof{figure}{\textbf{Evolved Sim beats all three sizes of Cosmos~3 on the validation set.}
  Left: as in the real future, Evolved Sim ends with the objects in the bag, while Cosmos~3 Super's blurry video leaves them on the table. Right: validation PSNR over research agent hours.}
  \label{fig:opening}
}
  \vskip 14pt
]

\makeatletter
{\let\thefootnote\relax\footnotetext{\hspace*{-\footnotesep}\textsuperscript{1}\csname @affilname1\endcsname. Correspondence to: Lunjun Zhang \textless{}lunjun@cs.toronto.edu\textgreater{}.}}
\global\icml@noticeprintedtrue
\makeatother

\begin{abstract}
\looseness=-1 Humans develop a mechanistic model of the physical world through interpretable theories, and improve them with data using the scientific method.
Video world models also improve with data, but store their knowledge in weights rather than verifiable symbolic laws.
How can a physics simulator, which expresses such laws in code, learn from data as well?
We show that a physics simulator can be evolved by minimizing next-frame prediction error on real-world robot videos, with agent swarms in place of gradient descent.
The agents reconstruct a 3D world from past frames, unroll the robot's next actions, and rewrite the simulator's source code, physics included.
After nearly $10{,}000$ agent hours, the evolved simulator and its real-to-sim codebase significantly outperform Cosmos~3 Super ($64$B) on a held-out validation set, in pixel metrics and AI judge preference.
The agents built new solvers for physics beyond MuJoCo and Newton, and the simulator outperforms both on the validation set and $16$ of $20$ published lab experiments.
Finally, across $40$ robot tasks in our evolved simulator, including humanoid whole-body control, frontier LLMs can already outperform vision-language-action (VLA) and world-action models (WAM) in model-free control, and by even more in model-based control.
From pixels to physics to control, next-frame prediction can evolve a mechanistic world model that science can verify and robots can use.
Website:~\href{https://www.cs.toronto.edu/~lunjun/evolving-physics-simulators/}{link}.
\end{abstract}

\begingroup
  \clearcaptionsetup{figure}
  \captionsetup{position=below,hypcap=false}
  \begin{figure*}[t!]
    \centering
    \includegraphics[width=\textwidth]{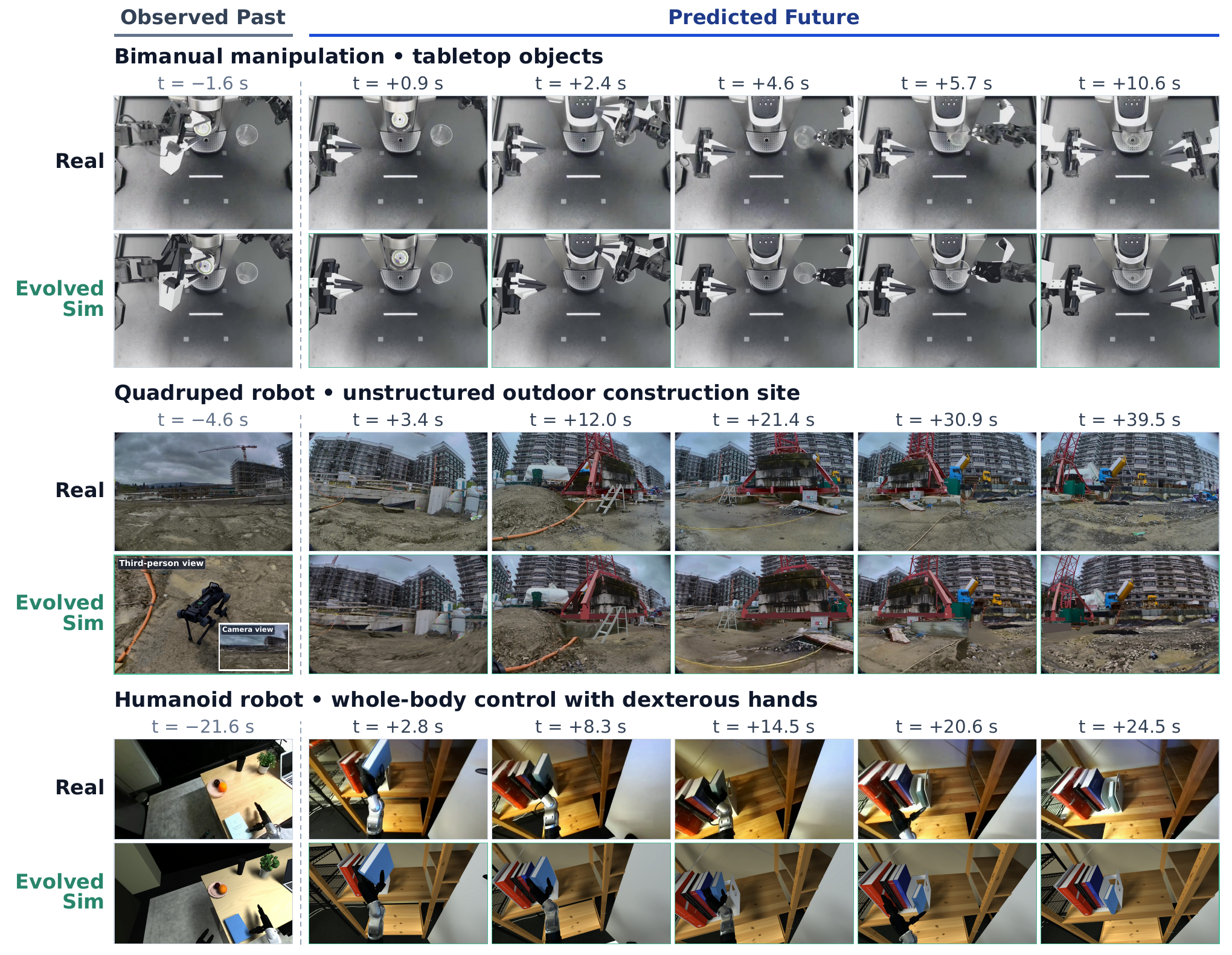}\par
    \captionof{figure}{\textbf{Photorealistic, physically faithful future prediction across three robot morphologies.}
    Each scene pairs a recorded episode of robot interaction (top row) with our evolved simulator (bottom row), from an observed past frame through five frames of one open-loop rollout driven only by the episode's robot actions. Every pixel of the bottom rows is rendered from the simulated 3D world.}
  \end{figure*}
\endgroup

\vspace{0pt}
\section{Introduction}

One of the oldest dreams of science is to explain all of reality with a few simple laws \citep{weinberg1992dreams}.
Some of the greatest discoveries on the way began with a small prediction error \citep{kuhn1962structure}.
Kepler, for example, refused to ignore an error of about an eighth of a degree in the predicted position of Mars, and found that planets move in ellipses rather than circles \citep{kepler1609astronomia}.
Newton then explained these ellipses with a law of gravity that also governs a falling apple \citep{newton1687principia}.
Such interpretable theories form a mechanistic model of the physical world, which humans keep improving with real-world data through the scientific method \citep{popper1959logic}: a theory predicts, an experiment measures, and where the two disagree, there is something to discover.
Physics simulators put this model into code, for everything from molecules \citep{abraham2015gromacs} and circuits \citep{nagel1973spice} to aircraft \citep{economon2016su2}, the weather \citep{skamarock2019wrf}, and robots \citep{todorov2012mujoco}.
Each law in this code is a hypothesis about the world that can be tested and verified at ever finer granularity \citep{oberkampf2002verification}, from a whole scene down to a single contact.
Given the state of the world and a robot's action sequence, a simulator predicts what happens next, which makes it a world model \citep{sutton1991dyna} that is mechanistic and falsifiable by design.

What next-token prediction is to large language models (LLMs) \citep{bengio2003neural,brown2020gpt3}, next-frame prediction is to video world models \citep{ranzato2014video,mathieu2016deep}: a single objective that needs no labels and scales with data and compute.
A model that predicts future frames really well must have developed a general understanding of geometry and dynamics \citep{lotter2017prednet,zhang2024copilot4d}.
Video models such as Sora \citep{brooks2024video} and video world models such as Genie~3 \citep{ball2025genie3} and Cosmos~3 \citep{nvidia2026cosmos3} can now achieve very photorealistic results by pretraining on large-scale video and interaction data.
However, 3D consistency \citep{lu2026orbia}, temporal consistency \citep{xiao2025worldmem}, multi-sensor consistency \citep{guo2025genesis}, long-horizon generation \citep{cui2025selfforcingpp}, and cross-embodiment generalization \citep{liu2026clap} remain open challenges.
Interestingly, physics simulators naturally bypass all of these bottlenecks, because they carry one explicit 3D state, advance it through formalized physical laws for any number of time steps, render every sensor from it, and load any robot from its description file.
What they have lacked is the ability to learn from data like a neural net, since they are parameterized by code rather than weights.
Physical properties such as friction and stiffness can be fitted \citep{jatavallabhula2021gradsim,jiang2025phystwin}, but a missing law requires a new functional form and holistic rewrites of the simulator.

\begingroup
  \clearcaptionsetup{figure}
  \captionsetup{position=below,hypcap=false}
  \begin{figure*}[t!]
    \centering
    \vspace*{-\intextsep}
    \begingroup
  \small
  \definecolor{algshade}{RGB}{214,234,248}\newcommand{\algshade}[1]{\setbox0=\hbox{#1}\strut
    \makebox[0pt][l]{\kern-2pt\color{algshade}\rule[\dimexpr0.5pt-\dp\strutbox\relax]{\dimexpr\wd0+4pt\relax}{\dimexpr\ht\strutbox+\dp\strutbox-1pt\relax}}\smash{\box0}}\newcommand{\algplain}[1]{\strut\smash{#1}}\newcommand{\algmod}[1]{\mathrm{#1}}\def\algfirst{t_0}
  \begin{minipage}[t]{0.488\textwidth}
    \begin{algorithm}[H]
      \caption{Training a Video World Model (weights $\theta$)}
      \label{alg:video-world-model}
      \begin{algorithmic}[1]
        \REPEAT
          \STATE $(o_{0:T},\, a_{0:T-1}) \sim \mathcal{D}$
          \STATE \algplain{$s_{t_0} = \algmod{Encoder}_\theta(o_{0:t_0})$}
          \FOR{$t = t_0, \dots, T-1$}
            \STATE \algplain{$s_{t+1} = \algmod{LatentDynamics}_\theta(s_t, a_t)$}

            \STATE \algplain{$\hat o_{t+1} = \algmod{Decoder}_\theta(s_{t+1})$}
          \ENDFOR
          \STATE $\mathcal{L}(\theta) = \sum_{t=\algfirst}^{T-1} \lVert \hat o_{t+1} - o_{t+1} \rVert^2$
          \STATE \algplain{$\theta \gets \theta - \eta\,\nabla_\theta \mathcal{L}(\theta)$}
        \UNTIL{converged}
      \end{algorithmic}
    \end{algorithm}
  \end{minipage}\hfill
  \begin{minipage}[t]{0.488\textwidth}
    \begin{algorithm}[H]
      \caption{Evolving a Physics Simulator (code $\phi$)}
      \label{alg:code-world-model}
      \begin{algorithmic}[1]
        \REPEAT
          \STATE $(o_{0:T},\, a_{0:T-1}) \sim \mathcal{D}$
          \STATE \algshade{$s_{t_0} = \algmod{Real2Sim}_\phi(o_{0:t_0})$}
          \FOR{$t = t_0, \dots, T-1$}

            \STATE \algshade{$s_{t+1} = \algmod{PhysicsSimulator}_\phi(s_t, a_t)$}
            \STATE \algshade{$\hat o_{t+1} = \algmod{Renderer}_\phi(s_{t+1})$}
          \ENDFOR
          \STATE $\mathcal{L}(\phi) = \sum_{t=\algfirst}^{T-1} \lVert \hat o_{t+1} - o_{t+1} \rVert^2$
          \STATE \algshade{$\phi \gets \algmod{AgentRewrite}(\phi,\mathcal{L}(\phi))$}
        \UNTIL{converged}
      \end{algorithmic}
    \end{algorithm}
  \end{minipage}
  \par\vspace{6pt}\captionof{figure}{\textbf{One next-frame prediction loss, two optimization paradigms.}
  Here, $o$ and $a$ denote observations and actions, and $\mathrm{Real2Sim}_\phi$ stands for a combination of a research codebase, skills, and agentic workflows.
  Gradient descent updates weights $\theta$; agents rewrite code~$\phi$.
  Unlike weights, code yields a mechanistic world model: an explicit 3D state and physical laws, interpretable and falsifiable by design.}
  \label{fig:next-frame-two-ways}
\endgroup
\par
    \vspace{\dblfloatsep}\vspace{-5pt}
    \begingroup
  \centering
  \captionsetup[table]{position=below,hypcap=false}
  {\small
  \begin{tabular*}{\linewidth}{@{\extracolsep{\fill}}lll@{}}
    \toprule
                   & \textbf{Gradient descent} & \textbf{Agent swarm} \\
    \midrule
    Parameters     & Learned weights $\theta$ & Program source code $\phi$ \\
    Objective      & Minimize a differentiable loss $\mathcal L$ & Minimize a measurable task metric $\mathcal L$ \\
    Optimizer      & SGD or Adam & A swarm of coding agents \\
    Training budget & Batch size and epochs of gradient steps & Hours of research by autonomous agents \\
    \bottomrule
  \end{tabular*}\par}
  \vspace{-2pt}
  \captionof{table}{\textbf{Agent swarms as an alternative to gradient descent.} They can optimize any software end-to-end against a metric.}
  \label{tab:code-evolution}
\endgroup
\par
    \vspace{-5pt}
  \end{figure*}
\endgroup
In recent years, LLMs have gone from completing single functions \citep{chen2021codex} to resolving issues in real repositories as coding agents \citep{jimenez2024swebench,yang2024sweagent}, and now to completing open-ended research projects \citep{lu2026aiscientist}.
Swarms of these agents \citep{virk2026swarmresearch} can build entire codebases \citep{carlini2026compiler,lin2026scaling}, and with LLMs supporting vision as well, they can see what their code renders \citep{huang2024blenderalchemy}.
This makes it possible to directly evolve an entire codebase \citep{yu2025satlution} to hillclimb any metric \citep{novikov2025alphaevolve}.
In this work, we evolve a physics simulator by minimizing next-frame prediction error on real-world robot videos, the same objective that trains video world models (\cref{fig:next-frame-two-ways}).
We only change \emph{what} is optimized, from weights to source code, and \emph{how}, from gradient descent to a swarm of coding agents (\cref{tab:code-evolution}).
Every robot video becomes a test of the simulator: the agents reconstruct a 3D world from past frames, unroll the robot's next actions, and compare the rendered future with the recorded one.
The error drives a holistic update: as in end-to-end training, no part is frozen, and the agents are free to change the real-to-sim codebase, the physics engine, and the renderer.
Prior work on agentic real-to-sim \citep{chen2026agenticreal2sim} lets agents build scenes for a fixed simulator, but we let them rewrite the simulator itself.
\begingroup
  \clearcaptionsetup{figure}
  \captionsetup{position=below,hypcap=false}
  \begin{figure*}[t!]
  \centering
  \includegraphics[width=\textwidth]{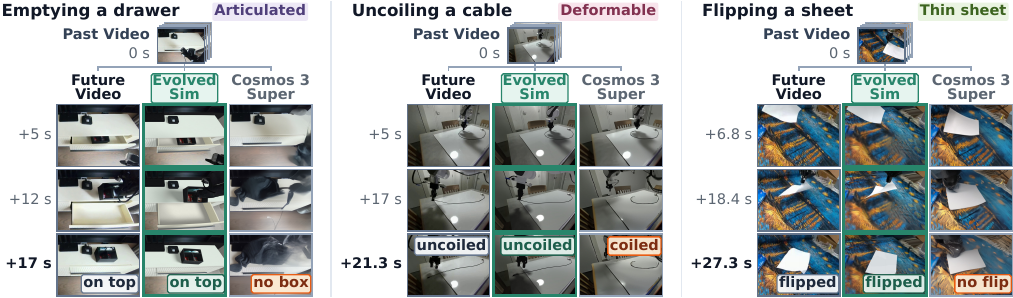}\par
  \captionof{figure}{\textbf{Evolved Sim preserves the outcomes of contact where Cosmos~3 drifts.} Rolled out open-loop from the same past and robot actions, Evolved Sim ends as the real episodes do, while Cosmos~3 Super never shows the box, leaves the cable coiled and never flips the sheet. Evolved Sim carries one persistent scene state over any time horizon, which addresses many challenges of video world models.}
  \label{fig:showcase}
  \end{figure*}
\endgroup
\begin{figure*}[t]
  \centering
  \includegraphics[width=0.96\textwidth]{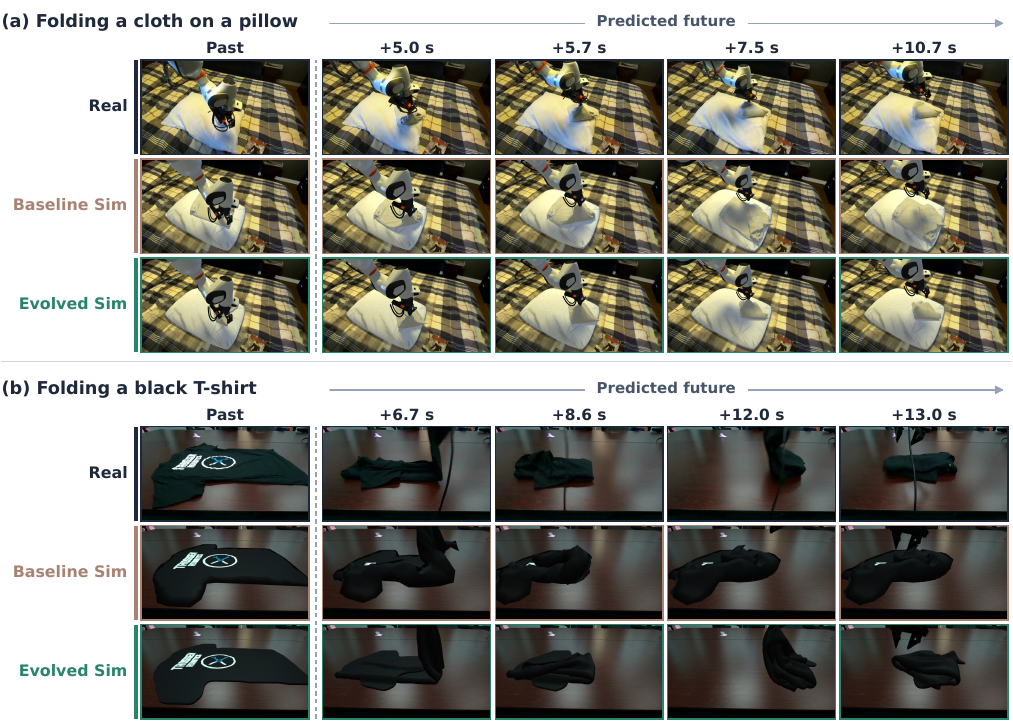}
  \caption{\textbf{Optimized for a generalized form of next-frame prediction (\cref{alg:code-world-model}), the evolved simulator describes reality better and has more predictive power.}
  As in the real episodes, Evolved Sim ends with the cloth~(a) and the shirt~(b) folded, while Baseline Sim leaves both crumpled. By evolving physics simulators, we can overcome the inherent limitations of the physical laws in simulators that humans built. On real-world data, this objective guides the agent swarms to propose, implement and experiment with new physics solvers.}
  \label{fig:evolved-vs-baseline}
\end{figure*}

Mechanistic world models have so far been proposed as a framework \citep{posner2026mechanistic} and learned for one small system at a time \citep{murphy2026modeldiscovery}.
Our contributions are:
\begin{list}{\labelitemi}{\setlength{\leftmargin}{1em}\setlength{\topsep}{0pt}\setlength{\partopsep}{0pt}\setlength{\itemsep}{4pt}\setlength{\parsep}{0pt}\widowpenalty=10000\clubpenalty=10000}
\item We show how to \emph{pretrain} \textbf{mechanistic world models at the scale of an entire physics simulator}, by next-frame prediction on real-world video interaction data, with an automated research system that directs agent swarms.
\item After nearly $10{,}000$ agent hours of research, the evolved simulator and its real-to-sim codebase \textbf{significantly outperform the Cosmos~3 Super (64B) video world model} on a held-out validation set for future prediction, in pixel metrics (by $1.2$\,dB PSNR, \cref{fig:opening}) and AI judge preference on semantic outcomes (\cref{fig:judges}).
\item The agents built \textbf{physics solvers that go beyond MuJoCo and Newton}, for frictional contact, cloth, granular media, fluids, and fracture (\cref{fig:discovered-laws}), and the simulator \textbf{outperforms both} on the validation set (\cref{tab:headline}) and in $16$ of $20$ published lab experiments (\cref{fig:lab-experiments}).
\item Across $40$ robot tasks built in our evolved simulator, frontier LLMs can already \textbf{outperform vision-language-action (VLA) and world-action models (WAM)} in model-free control, and by even more in model-based control. On humanoid whole-body control tasks with dexterous hands, the best LLM has a success rate of $30\%$ in model-free and $60\%$ in model-based control, against $7\%$ for the better of VLA and WAM (\cref{fig:control}).
\end{list}
\begin{figure*}[t]
  \centering
  \includegraphics[width=\textwidth,trim=0 2.29 0 2.13,clip]{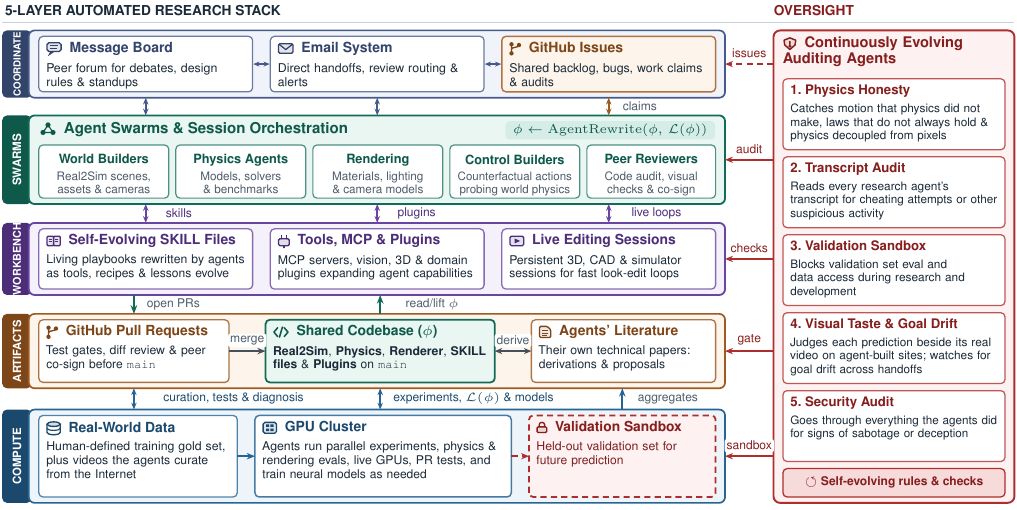}
  \caption{\textbf{Agent swarms conduct the research autonomously, and auditing agents oversee them.} Persistent peer sessions launch whatever they need, such as world builders, physics agents and reviewers, and coordinate through a message board, email and GitHub, with self-evolving skill files, tools and live sessions on a shared GPU cluster. The auditing agents check physics honesty, read transcripts, guard the validation sandbox, judge results with visual taste, watch for goal drift, and audit the research agents for sabotage or deception.}
  \label{fig:org-company}
\end{figure*}
\section{Related Work}

\textbf{Video world models.}
Video world models learn to simulate the world from pixels.
They began as action-conditioned video prediction in Atari games \citep{oh2015action} and for robot pushing \citep{finn2016video}, and with video generation at scale \citep{brooks2024video} they now generate interactive environments from Internet video \citep{bruce2024genie} that respond in real time and stay consistent for minutes \citep{ball2025genie3}.
Cosmos offers open world models for physical AI \citep{nvidia2025cosmos}, and its latest generation, Cosmos~3, is the video world model that we compare against \citep{nvidia2026cosmos3}.
Taming these models to be controllable and interpretable, however, is still an open research problem.
Ultimately, world models serve control: Dyna plans with a model learned from experience \citep{sutton1991dyna}, policies can be trained entirely inside a model learned from pixels \citep{ha2018worldmodels}, DreamerV3 learns behaviors inside one across more than $150$ tasks with a single configuration \citep{hafner2025dreamerv3}, and Dreamer~4 builds its world model on more scalable generative models \citep{hafner2025dreamer4}.
In Dreamer's terms, our evolved simulator is the world model, learned by next-frame prediction but written in code, and frontier LLMs act by searching inside it (\S\ref{sec:res-control}).

\textbf{Automated scientific discovery.}
LLMs now reason at length before they answer \citep{openai2024o1,guo2025deepseekr1}, discover new algorithms when an evaluator scores the programs they write \citep{romeraparedes2024funsearch,novikov2025alphaevolve}, and automate AI research end to end \citep{lu2024aiscientist,yamada2025aiscientistv2,lu2026aiscientist}.
Symbolic regression has long recovered physical laws and equations from data \citep{schmidt2009distilling,brunton2016sindy,udrescu2020aifeynman,shojaee2025llmsr}, and LLM agents have planned and run chemistry experiments \citep{boiko2023coscientist,bran2024chemcrow}, designed nanobodies \citep{swanson2025virtuallab}, and proposed hypotheses that laboratory experiments confirmed \citep{gottweis2026aicoscientist}.
Search against an evaluator also finds its loopholes: robots evolved in simulation have learned to move by exploiting bugs in the physics engine \citep{lehman2020surprising}.
Our auditing agents (\S\ref{sec:oversight}) guard against them with principles that the philosophy of science has long held: laws do not change from place to place or over time \citep{wigner1964events}, physical events should be explained by physical causes \citep{kim1998mind}, and a failed prediction may not be patched with a special case that explains nothing else \citep{popper1959logic}.

\textbf{Robotics in the age of LLMs.}
Robotics foundation models learn to act from large robot datasets: vision-language-action models (VLAs) fine-tune web-pretrained vision-language models to output actions \citep{zitkovich2023rt2,black2025pi05,black2025pi0}, and world-action models (WAMs) fine-tune video models to predict future frames and actions \citep{kim2026cosmospolicy,ye2026dreamzero}.
Humanoid whole-body controllers are trained by deep reinforcement learning in simulation and corrected with real data \citep{he2025asap}, or synthesized by optimizing trajectories through a model of the robot and its contacts \citep{kuindersma2016optimization}.
LLMs instead control robots through code, by writing policies \citep{liang2023cap} or rewards for a model-predictive controller \citep{yu2023l2r}, and coding agents themselves have shown great promise in robot control \citep{shi2026maestro}.
LLMs also generate the tasks and simulated scenes that robots learn from \citep{wang2024robogen}.
Where these methods use a simulator, it is given; ours is evolved from real-world robot data, as code that LLMs can read and run.

\textbf{Improving simulators from data.}
Learned simulators typically replace hand-written physics with networks trained to predict the next state \citep{sanchezgonzalez2018graph,sanchezgonzalez2020gns}, so what they learn stays in their weights.
System identification instead keeps the engine and fits its parameters, such as mass, friction and stiffness, to video, by differentiable simulation \citep{jatavallabhula2021gradsim,jiang2025phystwin} or with a VLM proposing the updates \citep{qiu2026vid2sid}, and agents now build entire scenes from real-world data for a fixed simulator \citep{chen2026agenticreal2sim,tang2026video2world,gu2026real2worlds2real}.
LLMs have also proposed constitutive laws for a differentiable simulator \citep{ma2024bilevel} and written simulator code that reproduces videos \citep{liang2026visphyworld}, one law or one video at a time.
Our work starts from the current frontier of robotics simulation, MuJoCo Warp and Newton, and evolves an entire simulator directly against real-world videos and robot data, which none of these methods does.
We thus provide a framework for the large-scale \emph{pretraining} of mechanistic world models.
\section{Method}

\begin{figure*}[t]
{\renewenvironment{table*}[1][]{\captionsetup{type=table}}{}\begin{table*}[t]
  \vspace{0pt}
  \caption{\textbf{Both simulators beat all three sizes of Cosmos~3 on every metric, and Evolved Sim leads Baseline Sim on both splits.} At $9{,}482$ research agent hours, Evolved Sim leads Baseline Sim on validation PSNR by $+0.31$\,dB, winning on $80$--$91\%$ of the held-out validation scenes and $71$--$87\%$ of the training set scenes. PSNR spans all cameras; MC covers main cameras predicted by every model; LPIPS-A/V use AlexNet/VGG; bold marks column leaders. A world model evolved in code can beat one trained on far more video.}
  \label{tab:headline}
  \vskip 0.02in
  \centering
  \begin{small}
  \setlength{\tabcolsep}{1.60pt}
  \begin{tabular}{@{}lcccccccccc@{}}
  \toprule
  \makebox[84.99pt][l]{Research Agent Hours} & \multicolumn{5}{c}{\textbf{Validation Set}} & \multicolumn{5}{c}{\textbf{Training Set}} \\
  \cmidrule(lr){2-6}\cmidrule(l){7-11}
  and model & PSNR\,$\uparrow$ & SSIM\,$\uparrow$ & LPIPS-A\,$\downarrow$ & LPIPS-V\,$\downarrow$ & PSNR (MC)\,$\uparrow$ & PSNR\,$\uparrow$ & SSIM\,$\uparrow$ & LPIPS-A\,$\downarrow$ & LPIPS-V\,$\downarrow$ & PSNR (MC)\,$\uparrow$ \\
  \midrule
  Cosmos 3 Edge (4B) & 13.03 & 0.574 & 0.568 & 0.576 & 13.34 & 13.03 & 0.557 & 0.546 & 0.569 & 13.36 \\
  Cosmos 3 Nano (16B) & 13.47 & 0.606 & 0.565 & 0.574 & 13.66 & 13.82 & 0.609 & 0.529 & 0.550 & 13.98 \\
  Cosmos 3 Super (64B) & 13.72 & 0.602 & 0.549 & 0.567 & 13.89 & 13.82 & 0.604 & 0.519 & 0.545 & 13.98 \\
  \midrule
  $4{,}923$ \enspace Baseline Sim & 14.29 & 0.631 & 0.503 & 0.530 & 14.68 & 14.62 & 0.614 & 0.494 & 0.534 & 14.96 \\
  $4{,}923$ \enspace Evolved Sim & 14.30 & 0.632 & 0.502 & 0.529 & 14.69 & 14.65 & 0.615 & 0.490 & 0.531 & 15.01 \\
  \midrule
  $9{,}482$ \enspace Baseline Sim & 14.61 & 0.636 & 0.491 & 0.523 & 15.01 & 14.98 & 0.624 & 0.475 & 0.520 & 15.35 \\
  $9{,}482$ \enspace Evolved Sim & \textbf{14.92} & \textbf{0.644} & \textbf{0.481} & \textbf{0.515} & \textbf{15.29} & \textbf{15.15} & \textbf{0.629} & \textbf{0.468} & \textbf{0.515} & \textbf{15.53} \\
  Evolved win rate (\%) & 83 & 91 & 89 & 80 & 80 & 87 & 87 & 71 & 76 & 86 \\
  \bottomrule
  \end{tabular}
  \end{small}
\end{table*}
}\par\vspace{6pt}{\renewenvironment{figure*}[1][]{}{}\begin{figure*}[t]
  \centering
  \includegraphics[width=\textwidth,trim=0 3.39 0 0.44,clip]{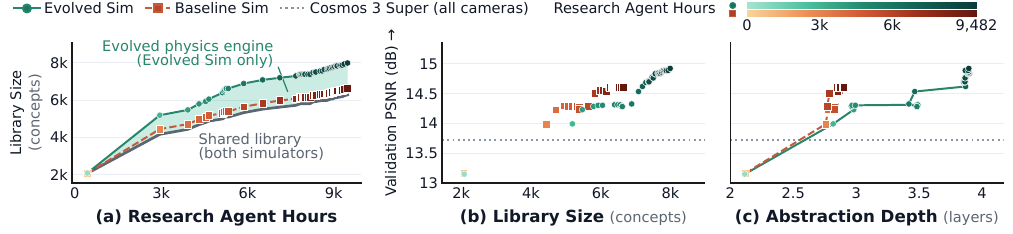}
  \caption{\textbf{The evolved physics engine makes Evolved Sim's library larger and deeper than Baseline Sim's.} (a)~Library size in concepts (functions and classes that the agents added). (b)~Validation PSNR against library size at matched research agent hours; Evolved Sim is ahead at $43$ of the $45$ checkpoints. (c)~Validation PSNR against depth (mean import layers of the added modules). As in DreamCoder~\citep{ellis2021dreamcoder}, whose measures we adapt, a world model written as code learns by building new concepts from those learned earlier.}
  \label{fig:library}
\end{figure*}
}
\vspace{-4pt}\end{figure*}
\subsection{Agentic Data Curation from the Internet}
\label{sec:data}

An LLM is pretrained on a fixed snapshot of the Internet, but our simulator is \emph{pretrained} by agents connected to the Internet itself: they acquire and curate its data on their own.
With shared storage and a GPU cluster, they are free to download any video and robot data to study and practice on.
The dataset $\mathcal{D}$ in \cref{alg:code-world-model} is the training part of a human-defined gold set of real-world robot data, which shows the agents what to expect in validation.

We choose the gold set and its splits at time $t_0$ by a simple standard: the past observations $o_{0:t_0}$ should contain enough context so that predicting the future given the actions $a_{t_0:T-1}$ requires as little hallucination as possible, and the future should be eventful and interesting enough to be a challenge.
In \cref{fig:showcase} (left), for example, the robot empties a drawer in the future, and only the past has shown what is inside.
We therefore look for long videos that contain minute-long clips where the robot interacts with the same scene repeatedly: the past reveals its geometry and physical properties, and the future asks for a new interaction.
Ideally, only the robot changes the scene, and the future follows from its actions and physical laws alone.
We also prefer everyday materials, for which agents have reasonable priors, and physics that rigid-body simulators lack (such as cloth, paper, cables, soft bodies, liquids, and granular media), so that the prediction errors call for new physics solvers.

To evolve one codebase on any robot and video data, we convert every episode into a unified schema, which extends the LeRobot format \citep{cadene2026lerobot}.
In this schema, an episode consists of a robot model, the sensor calibration, and a set of streams, from camera frames and LiDAR to joint positions and commands, each with its own timestamps and units.
We define the actions $a_t$ in \cref{alg:code-world-model} broadly, as any record of what the robot did: the measured joint positions, together with the commands where available, so that the agents can learn even from episodes whose original commands are missing.
Anything an episode lacks, from the joint positions to the calibration of a camera, is marked as unknown and left for the agents to estimate with the real-to-sim codebase that they share and keep evolving.

The human-defined gold set contains $105$ episodes of $12$ robots (\S\ref{app:dataset-sources}), $70$ for training and $35$ for validation.
The clips last $16$ to $171$ seconds ($54$ on average), with $6$ to $90$ seconds of past and $9$ to $96$ seconds of future.
The agents did research on a much larger scale: they went through the metadata of about a million public videos and robot episodes, and opened thousands of them.
The research agents are connected to the Internet, but the validation set is held out from them, and auditing agents with access to all agent transcripts guard it and its sources (\cref{fig:org-company}).

\begin{figure*}[t]
  \centering
  \includegraphics[width=0.97\textwidth,trim=0 2.70 0 2.34,clip]{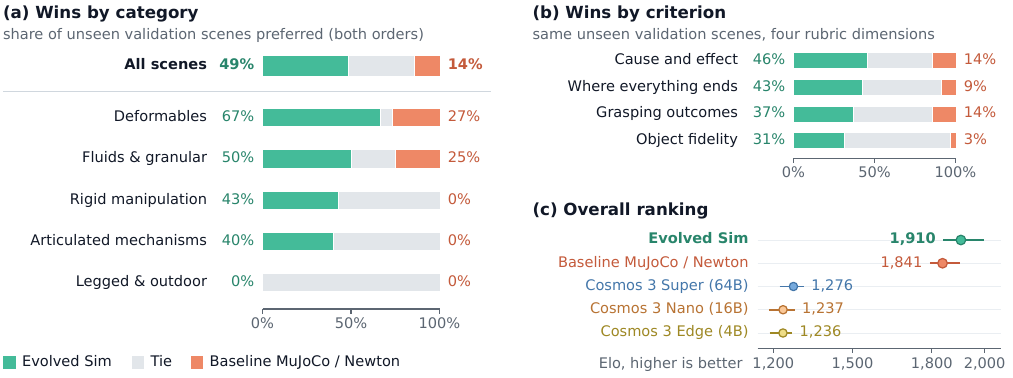}
  \caption{\textbf{A blind AI judge ranks both simulators far above all three sizes of Cosmos~3, and prefers Evolved Sim to Baseline Sim.} On the held-out validation set, Gemini~4 Neon compares two predictions at a time with the real future, in both orders, without knowing which method made which. (a,\,b)~Evolved Sim wins on $49\%$ of the scenes, most often on deformables, and leads on all four criteria; Baseline Sim wins on $14\%$, none of them rigid or articulated, and almost every legged or outdoor scene is a tie. (c)~Bradley--Terry Elo (\S\ref{sec:checks}). Next-frame prediction alone was enough to evolve a simulator that is also preferred on semantic outcomes.}
  \label{fig:judges}
\vspace{-4pt}\end{figure*}
\begin{figure*}[t]
  \centering
  \includegraphics[width=0.94\textwidth,trim=0 3.51 0 4.38,clip]{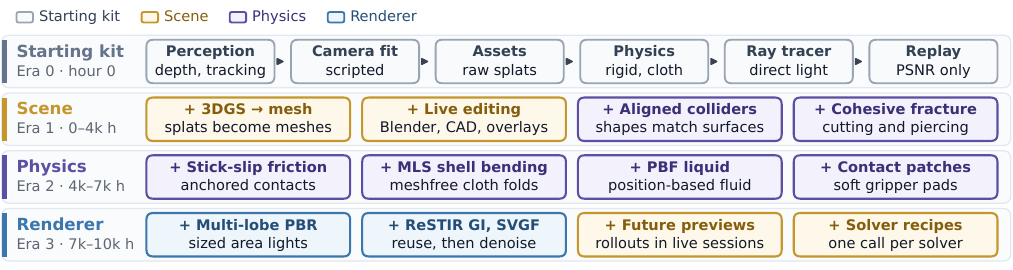}
  \caption{\textbf{The evolved simulator and its real-to-sim pipeline grew from basic primitives into a multiphysics stack.} Colors mark scene tools, the physics engine and the renderer: no part stayed fixed. Each row lists what the agents added in one era, as what worked in one scene became a shared module. Later additions build on earlier ones: the solver recipes make solvers such as MLS shell bending available to any scene in one call. In code, each round of research leaves results and tools that later rounds can continually build upon.}
  \label{fig:pipeline-growth}
\vspace{-5pt}\end{figure*}
\begin{figure*}[t]
{\renewenvironment{figure*}[1][]{}{}\begin{figure*}[t]
  \centering
  \includegraphics[width=\textwidth,trim=0 13.94 0 4.75,clip]{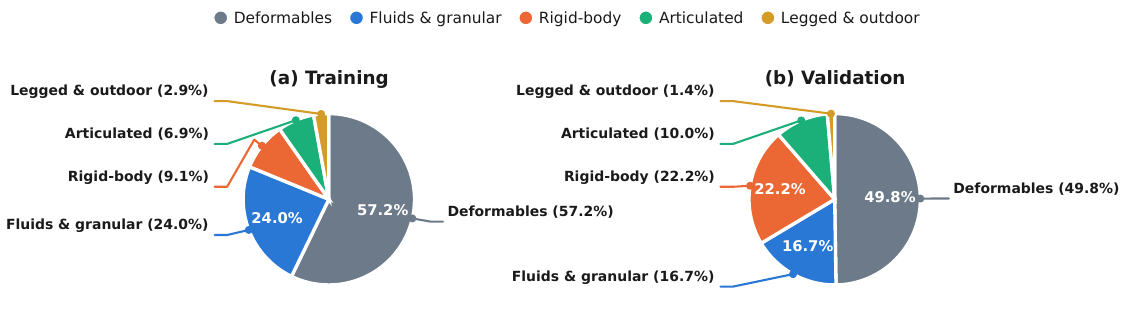}
  \caption{\textbf{Most of Evolved Sim's lead comes from non-rigid matter, where the agents built new physics solvers.} Each pie splits the net gain in full-frame PSNR of Evolved Sim over Baseline Sim (losses included) by kind of scene: deformables, fluids and granular media make over three quarters of the gain on training and two thirds on validation, and legged and outdoor scenes almost none.}
  \label{fig:where}
\end{figure*}
\par\vspace{\dblfloatsep}\begin{figure*}[t]
  \centering
  \includegraphics[width=\textwidth,trim=0 1.64 0 4.09,clip]{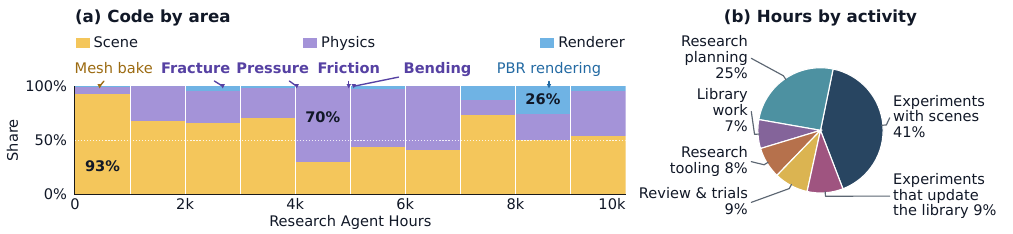}
  \caption{\textbf{Wherever the predictions failed, the agents' research followed, from real-to-sim scene tools to the physics engine.} (a)~The agents' work on the library, by area, in each $1{,}000$ research agent hours: scene tools first, then the physics engine from hour $4{,}000$ to $7{,}000$, then scene tools again as the renderer grows. (b)~Research agent hours by activity: half went to experiments.}
  \label{fig:phase-shift}
\end{figure*}
}
\end{figure*}
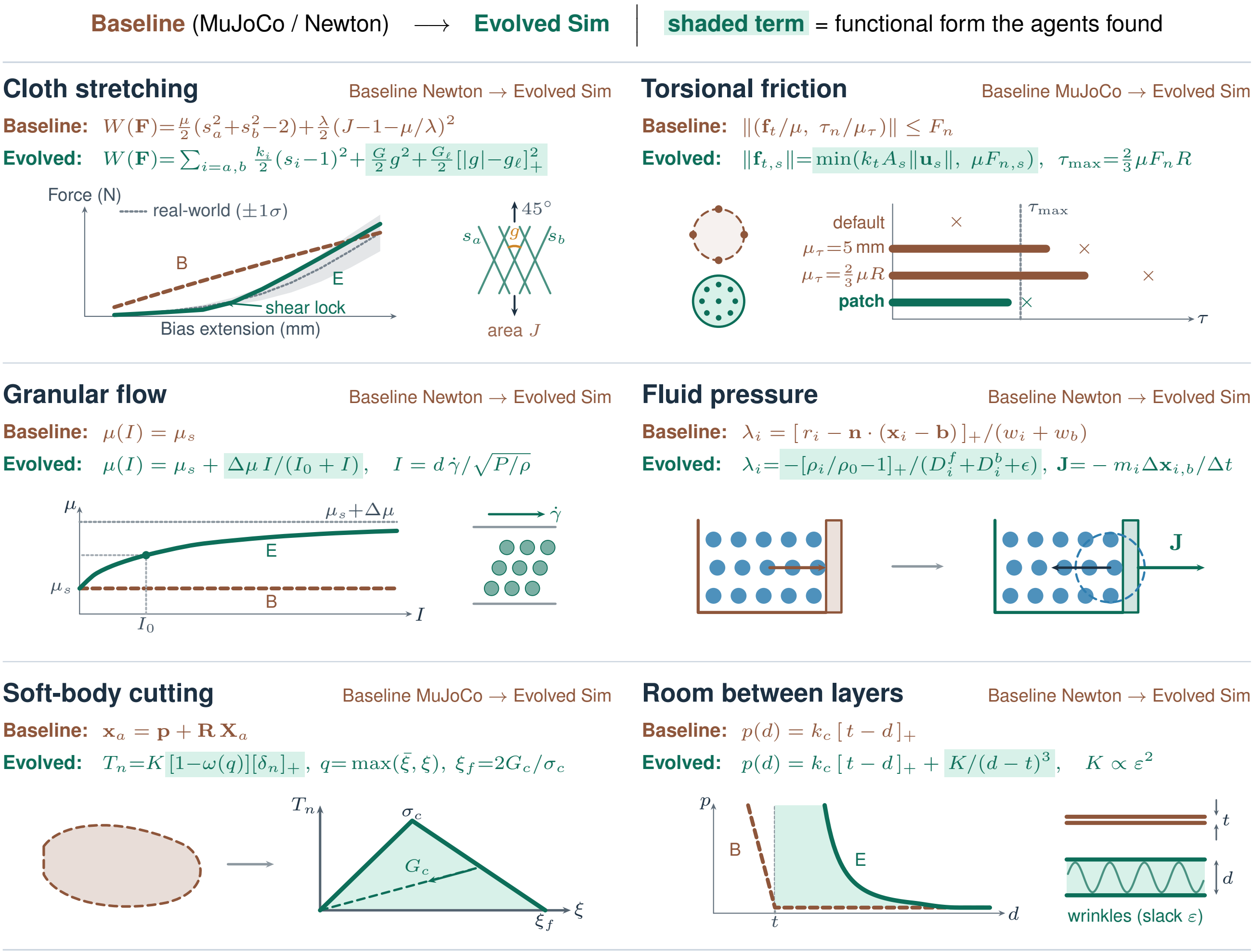
\begin{figure*}[t]
\centering
\definecolor{lawink}{HTML}{1C3042}
\definecolor{lawknown}{HTML}{8E563B}
\definecolor{lawedit}{HTML}{0D6E59}
\definecolor{lawhl}{HTML}{D8F1E9}
\definecolor{lawwater}{HTML}{2F7EB0}
\definecolor{lawfold}{HTML}{CE8425}
\definecolor{rulecol}{HTML}{CBD5DF}

\newcommand{\newtermsm}[1]{\setlength{\fboxsep}{1.2pt}\colorbox{lawhl}{$#1$}}
\tikzset{
  mh sketch/.style={x=1pt,y=1pt,draw=lawink,line cap=round,line join=round,
    every node/.style={font=\sffamily\fontsize{7.4}{8}\selectfont,inner sep=.8pt,text=lawink}},
  mh arrow/.style={-{Stealth[length=3.2pt,width=2.6pt]},line width=.95pt},
  law arrow/.style={-{Stealth[length=3.2pt,width=2.6pt]},line width=1.2pt},
  mh tag/.style={font=\sffamily\fontsize{6.9}{7.3}\selectfont,inner sep=.5pt}
}

{\sffamily\footnotesize
  {\color{lawknown}\textbf{Baseline}} (MuJoCo / Newton)\quad$\longrightarrow$\quad
  {\color{lawedit}\textbf{Evolved Sim}}\quad\Big|\quad
  \setlength{\fboxsep}{1.5pt}\colorbox{lawhl}{\color{lawedit}\textbf{shaded term}} = functional form the agents found}\par
\vspace{6pt}{\color{rulecol}\hrule height .6pt}\vspace{6pt}

\newcommand{\eqpanel}[5]{\begin{minipage}[t]{.488\linewidth}
    \noindent{\sffamily\bfseries\normalsize\color{lawink}#1}\hfill{\sffamily\scriptsize\color{lawknown}Baseline #2 $\to$ Evolved Sim}\par
    \vspace{2.5pt}
    {\fontsize{7.5}{11.2}\selectfont
      \noindent{\color{lawknown}\makebox[39pt][l]{\textsf{\textbf{Baseline:}}}$#3$}\par
      \vspace{1.5pt}
      \noindent{\color{lawedit}\makebox[39pt][l]{\textsf{\textbf{Evolved:}}}$#4$}\par}
    \vspace{6pt}
    \centering #5\par
  \end{minipage}}

\eqpanel{Cloth stretching}{Newton}{W(\mathbf F){=}\tfrac{\mu}{2}(s_a^2{+}s_b^2{-}2){+}\tfrac{\lambda}{2}(J{-}1{-}\mu/\lambda)^2
}{W(\mathbf F){=}\textstyle\sum_{i=a,b}\tfrac{k_i}{2}(s_i{-}1)^2{+}\newtermsm{\tfrac{G}{2}g^2{+}\tfrac{G_\ell}{2}[|g|{-}g_\ell]_+^2}
}{\begin{tikzpicture}[mh sketch]
  \path[use as bounding box] (0,0) rectangle (226,58);
  \draw[lawink!70,-{Stealth[length=2.6pt,width=2.2pt]}] (26,10)--(148,10);
  \node[mh tag,text=lawink!85,anchor=north] at (87,8.5) {Bias extension (mm)};
  \draw[lawink!70,-{Stealth[length=2.6pt,width=2.2pt]}] (26,10)--(26,53);
  \node[mh tag,text=lawink!85,anchor=south] at (26,53) {Force (N)};
  \fill[lawink!12]
    ({26+3.3*3.5},{10+0.42*1.76}) -- ({26+3.3*7.0},{10+0.42*3.76}) -- ({26+3.3*10.5},{10+0.42*6.54}) --
    ({26+3.3*14.0},{10+0.42*10.73}) -- ({26+3.3*17.5},{10+0.42*17.30}) -- ({26+3.3*21.0},{10+0.42*26.90}) --
    ({26+3.3*24.5},{10+0.42*40.63}) -- ({26+3.3*28.0},{10+0.42*57.76}) -- ({26+3.3*31.5},{10+0.42*76.60}) --
    ({26+3.3*35.0},{10+0.42*94.63}) --
    ({26+3.3*35.0},{10+0.42*60.60}) -- ({26+3.3*31.5},{10+0.42*45.42}) -- ({26+3.3*28.0},{10+0.42*32.43}) --
    ({26+3.3*24.5},{10+0.42*22.36}) -- ({26+3.3*21.0},{10+0.42*15.13}) -- ({26+3.3*17.5},{10+0.42*10.20}) --
    ({26+3.3*14.0},{10+0.42*6.84}) -- ({26+3.3*10.5},{10+0.42*4.38}) -- ({26+3.3*7.0},{10+0.42*2.55}) --
    ({26+3.3*3.5},{10+0.42*1.21}) -- cycle;
  \draw[lawink!60,densely dotted,line width=.85pt]
    plot coordinates {
      ({26+3.3*3.5},{10+0.42*1.49}) ({26+3.3*7.0},{10+0.42*3.16}) ({26+3.3*10.5},{10+0.42*5.46})
      ({26+3.3*14.0},{10+0.42*8.79}) ({26+3.3*17.5},{10+0.42*13.75}) ({26+3.3*21.0},{10+0.42*21.02})
      ({26+3.3*24.5},{10+0.42*31.49}) ({26+3.3*28.0},{10+0.42*45.10}) ({26+3.3*31.5},{10+0.42*61.01})
      ({26+3.3*35.0},{10+0.42*77.61})};
  \draw[lawknown,densely dashed,line width=1.5pt]
    plot coordinates {
      ({26+3.3*3.5},{10+0.42*8.54}) ({26+3.3*7.0},{10+0.42*16.92}) ({26+3.3*10.5},{10+0.42*25.14})
      ({26+3.3*14.0},{10+0.42*33.19}) ({26+3.3*17.5},{10+0.42*41.07}) ({26+3.3*21.0},{10+0.42*48.77})
      ({26+3.3*24.5},{10+0.42*56.30}) ({26+3.3*28.0},{10+0.42*63.65}) ({26+3.3*31.5},{10+0.42*70.84})
      ({26+3.3*35.0},{10+0.42*77.86})};
  \draw[lawedit,line width=1.65pt]
    plot coordinates {
      ({26+3.3*3.5},{10+0.42*1.28}) ({26+3.3*7.0},{10+0.42*2.72}) ({26+3.3*10.5},{10+0.42*4.33})
      ({26+3.3*14.0},{10+0.42*6.13}) ({26+3.3*17.5},{10+0.42*12.98}) ({26+3.3*21.0},{10+0.42*25.28})
      ({26+3.3*24.5},{10+0.42*39.72}) ({26+3.3*28.0},{10+0.42*54.84}) ({26+3.3*31.5},{10+0.42*70.38})
      ({26+3.3*35.0},{10+0.42*86.02})};
  \draw[lawink!60,densely dotted,line width=.9pt] (40,51)--(50,51);
  \node[mh tag,text=lawink!80,anchor=west] at (52,51) {real-world ($\pm1\sigma$)};
  \node[mh tag,text=lawknown] at (64,31) {B};
  \node[mh tag,text=lawedit] at (125,25) {E};
  \node[mh tag,text=lawedit,anchor=west] at (96,13.5) {shear lock};
  \draw[mh arrow,lawedit,line width=.65pt] (95,14)--(81,15.2);
  \begin{scope}[shift={(194,32)}]
    \foreach \k in {-8,0,8}{
      \draw[lawedit!75,line width=.8pt] (\k-6,-13)--(\k+6,13);
      \draw[lawedit!75,line width=.8pt] (\k+6,-13)--(\k-6,13);
    }
    \draw[lawfold,line width=.9pt] (-2.3,5) arc (115:65:5.4pt);
    \node[mh tag,text=lawfold] at (0,10.2) {$g$};
    \node[mh tag,text=lawedit] at (-16.5,8.5) {$s_a$};
    \node[mh tag,text=lawedit] at (16.5,8.5) {$s_b$};
    \draw[mh arrow,lawink,line width=.75pt] (0,15)--(0,23);
    \node[mh tag,text=lawink!80,anchor=west] at (2,20.5) {$45^\circ$};
    \draw[mh arrow,lawink,line width=.75pt] (0,-14)--(0,-22);
    \node[mh tag,text=lawknown!90] at (0,-27.5) {area $J$};
  \end{scope}
\end{tikzpicture}}\hfill\eqpanel{Torsional friction}{MuJoCo}{\|(\mathbf f_t/\mu,\;\tau_n/\mu_\tau)\|\le F_n
}{\|\mathbf f_{t,s}\|{=}\newtermsm{\min(k_t A_s\|\mathbf u_s\|,\;\mu F_{n,s})},\ \ \tau_{\max}{=}\tfrac{2}{3}\mu F_n R
}{\begin{tikzpicture}[mh sketch]
  \path[use as bounding box] (0,0) rectangle (226,58);
  \begin{scope}[shift={(24,41)}]
    \draw[lawknown,densely dashed,fill=lawknown!8,line width=.8pt] (0,0) circle (10pt);
    \foreach \ang in {0,90,180,270}{\fill[lawknown] (\ang:10pt) circle (1.5pt);}
  \end{scope}
  \begin{scope}[shift={(24,15)}]
    \draw[lawedit,fill=lawhl,line width=.9pt] (0,0) circle (10pt);
    \foreach \ang in {0,45,90,135,180,225,270,315}{\fill[lawedit] (\ang:6.5pt) circle (1.1pt);}
    \fill[lawedit] (0,0) circle (1.1pt);
  \end{scope}
  \draw[lawink!70] (92,8)--(92,53);
  \draw[lawink!70,-{Stealth[length=2.6pt,width=2.2pt]}] (92,8)--(210,8) node[right] {$\tau$};
  \draw[lawink!55,densely dotted,line width=.9pt] (142,8)--(142,53);
  \node[mh tag,anchor=west,text=lawink!85] at (144,51) {$\tau_{\max}$};
  \tikzset{mrow/.style={font=\sffamily\fontsize{6.8}{7.2}\selectfont,anchor=east,inner sep=.8pt}, mslip/.style={font=\scriptsize,inner sep=0pt}}
  \newcommand{\twistrow}[6]{\node[mrow,text=#3] at (#1-2,#2) {#6};
    \if\relax\detokenize{#4}\relax\else\draw[#3,line width=3.1pt] (#1,#2)--({#1+50*#4},#2);\fi
    \node[mslip,text=#3] at ({#1+50*#5},#2) {$\times$};}
  \twistrow{92}{46}{lawknown}{}{0.5}{default}
  \twistrow{92}{35.5}{lawknown}{1.2}{1.5}{$\mu_\tau{=}5$\,mm}
  \twistrow{92}{25}{lawknown}{1.5}{2.0}{$\mu_\tau{=}\tfrac{2}{3}\mu R$}
  \twistrow{92}{14.5}{lawedit}{0.9}{1.05}{\textbf{patch}}
\end{tikzpicture}}\par\vspace{8pt}{\color{rulecol}\hrule height .45pt}\vspace{8pt}

\eqpanel{Granular flow}{Newton}{\mu(I)=\mu_s
}{\mu(I)=\mu_s+\newtermsm{\Delta\mu\,I/(I_0+I)},\quad I=d\,\dot\gamma/\sqrt{P/\rho}
}{\begin{tikzpicture}[mh sketch]
  \path[use as bounding box] (0,0) rectangle (226,56);
  \draw[lawink!70,-{Stealth[length=2.6pt,width=2.2pt]}] (24,10)--(154,10) node[right] {$I$};
  \draw[lawink!70,-{Stealth[length=2.6pt,width=2.2pt]}] (24,10)--(24,52) node[left] {$\mu$};
  \draw[lawink!50,densely dotted,line width=.85pt] (24,46)--(148,46);
  \node[mh tag,anchor=south east,text=lawink!85] at (148,46.5) {$\mu_s{+}\Delta\mu$};
  \draw[lawknown,densely dashed,line width=1.5pt] (24,20)--(148,20);
  \node[mh tag,anchor=east,text=lawink!85] at (22,20) {$\mu_s$};
  \draw[lawink!40,densely dotted,line width=.75pt] (50,10)--(50,33)--(24,33);
  \node[mh tag,anchor=north,text=lawink!85] at (50,9.5) {$I_0$};
  \draw[lawedit,line width=1.7pt]
    plot[smooth] coordinates {(24,20) (30,25.5) (38,29.3) (50,33) (70,37.2) (98,40.0) (124,41.6) (148,42.5)};
  \fill[lawedit] (50,33) circle (1.6pt);
  \node[mh tag,text=lawknown,anchor=west] at (96,15) {B};
  \node[mh tag,text=lawedit,anchor=west] at (96,35) {E};
  \begin{scope}[shift={(194,29)}]
    \draw[lawink!50,line width=.9pt] (-16,-15)--(16,-15);
    \draw[lawink!50,line width=.9pt] (-16,15)--(16,15);
    \foreach \y/\dx in {-9/0,-1/3,7/6}{
      \foreach \x in {-9,-1,7}{
        \fill[lawedit!55,draw=lawedit,line width=.35pt] ({\x+\dx},\y) circle (2.8pt);
      }
    }
    \draw[mh arrow,lawedit,line width=.9pt] (-10,20)--(12,20);
    \node[mh tag,text=lawedit,anchor=west] at (13,20) {$\dot\gamma$};
  \end{scope}
\end{tikzpicture}}\hfill\eqpanel{Fluid pressure}{Newton}{\lambda_i=[\,r_i-\mathbf n\cdot(\mathbf x_i-\mathbf b)\,]_+/(w_i+w_b)
}{\lambda_i{=}\newtermsm{-[\rho_i/\rho_0{-}1]_+/(D_i^f{+}D_i^b{+}\epsilon)},\ \mathbf J{=}-m_i\Delta\mathbf x_{i,b}/\Delta t
}{\begin{tikzpicture}[mh sketch]
  \path[use as bounding box] (0,0) rectangle (226,56);
  \foreach \x/\col in {50/lawknown,166/lawedit}{
    \begin{scope}[shift={(\x,0)}]
      \draw[draw=\col,line width=1.2pt] (-34,47)--(-34,11)--(16,11);
      \filldraw[fill=\col!18,draw=\col,line width=.9pt] (16,11) rectangle (22,47);
      \foreach \j in {0,1,2}{
        \foreach \i in {0,1,2,3,4}{
          \fill[lawwater!85] ({-28+9.8*\i+mod(\j,2)*1.5},{17.5+11*\j}) circle (3.1pt);
        }
      }
    \end{scope}
  }
  \draw[mh arrow,lawink!50] (92,29)--(112,29);
  \draw[law arrow,lawknown] (44,28.5)--(66,28.5);
  \draw[lawwater,densely dashed,line width=.85pt] (177,28.5) circle (13.5pt);
  \draw[mh arrow,lawink,line width=.95pt] (177,28.5)--(154,28.5);
  \draw[law arrow,lawedit] (188,28.5)--(214,28.5);
  \node[text=lawedit,font=\sffamily\small\bfseries] at (203,38.5) {$\mathbf J$};
\end{tikzpicture}}\par\vspace{8pt}{\color{rulecol}\hrule height .45pt}\vspace{8pt}

\eqpanel{Soft-body cutting}{MuJoCo}{\mathbf x_a=\mathbf p+\mathbf R\,\mathbf X_a
}{T_n{=}K\newtermsm{[1{-}\omega(q)][\delta_n]_+},\ q{=}\max(\bar\xi,\xi),\ \xi_f{=}2G_c/\sigma_c
}{\begin{tikzpicture}[mh sketch]
  \path[use as bounding box] (0,0) rectangle (226,56);
  \filldraw[draw=lawknown,densely dashed,fill=lawknown!20,line width=1pt]
    (10,36) .. controls (18,47) and (44,47) .. (66,36)
    .. controls (74,30) and (74,18) .. (58,14)
    .. controls (38,10) and (16,14) .. (10,25) -- cycle;
  \draw[mh arrow,lawink!50] (82,29)--(100,29);
  \fill[lawhl] (118,11)--(154,46)--(206,11)--cycle;
  \draw[mh arrow,lawink!75] (118,11)--(118,52) node[left] {$T_n$};
  \draw[mh arrow,lawink!75] (118,11)--(216,11) node[right] {$\xi$};
  \draw[lawedit,line width=1.7pt] (118,11)--(154,46)--(206,11);
  \draw[lawedit,densely dashed,line width=.9pt] (118,11)--(181,28);
  \draw[mh arrow,lawedit,line width=.85pt] (177,26.8)--(160,22.2);
  \node[mh tag,above,text=lawink] at (154,46) {$\sigma_c$};
  \node[mh tag,below,text=lawink] at (206,10.5) {$\xi_f$};
  \node[mh tag,text=lawedit] at (156,28) {$G_c$};
\end{tikzpicture}}\hfill\eqpanel{Room between layers}{Newton}{p(d)=k_c\,[\,t-d\,]_+
}{p(d)=k_c\,[\,t-d\,]_++\newtermsm{K/(d-t)^3},\quad K\propto\varepsilon^2\vrule width0pt depth3.29225pt
}{\begin{tikzpicture}[mh sketch]
  \path[use as bounding box] (0,0) rectangle (226,56);
  \draw[lawink!70,-{Stealth[length=2.6pt,width=2.2pt]}] (22,10)--(136,10) node[right] {$d$};
  \draw[lawink!70,-{Stealth[length=2.6pt,width=2.2pt]}] (22,10)--(22,53) node[left] {$p$};
  \draw[lawink!50,densely dotted,line width=.85pt] (46,10)--(46,52);
  \node[mh tag,anchor=north,text=lawink!85] at (46,9.5) {$t$};
  \fill[lawhl] (46,12.2)--(46,52.2)-- plot coordinates {
    (65.44,52.20) (66.32,47.25) (67.19,43.08) (68.07,39.54) (68.94,36.53) (69.82,33.94) (70.70,31.71) (71.57,29.77)
    (72.45,28.08) (73.32,26.61) (74.20,25.30) (75.08,24.15) (75.95,23.14) (76.83,22.23) (77.70,21.42) (78.58,20.70)
    (79.46,20.05) (80.33,19.46) (81.21,18.93) (82.08,18.45) (82.96,18.02) (83.84,17.63) (84.71,17.27) (85.59,16.94)
    (86.46,16.64) (87.34,16.36) (88.22,16.11) (89.09,15.87) (89.97,15.66) (90.84,15.46) (91.72,15.27) (92.60,15.10)
    (93.47,14.95) (94.35,14.80) (95.22,14.66) (96.10,14.54) (96.98,14.42) (97.85,14.31) (98.73,14.20) (99.60,14.11)
    (100.48,14.01) (101.36,13.90) (102.23,13.78) (103.11,13.65) (103.98,13.52) (104.86,13.38) (105.74,13.25)
    (106.61,13.12) (107.49,12.99) (108.36,12.87) (109.24,12.76) (110.12,12.65) (110.99,12.56) (111.87,12.48)
    (112.74,12.40) (113.62,12.34) (114.50,12.29) (115.37,12.25) (116.25,12.22) (117.12,12.21) (118.00,12.20)} -- cycle;
  \draw[lawknown,densely dashed,line width=1.5pt] (35.5,52.2)--(46,12.2)--(130,12.2);
  \draw[lawedit,line width=1.7pt] plot coordinates {
    (65.44,52.20) (66.32,47.25) (67.19,43.08) (68.07,39.54) (68.94,36.53) (69.82,33.94) (70.70,31.71) (71.57,29.77)
    (72.45,28.08) (73.32,26.61) (74.20,25.30) (75.08,24.15) (75.95,23.14) (76.83,22.23) (77.70,21.42) (78.58,20.70)
    (79.46,20.05) (80.33,19.46) (81.21,18.93) (82.08,18.45) (82.96,18.02) (83.84,17.63) (84.71,17.27) (85.59,16.94)
    (86.46,16.64) (87.34,16.36) (88.22,16.11) (89.09,15.87) (89.97,15.66) (90.84,15.46) (91.72,15.27) (92.60,15.10)
    (93.47,14.95) (94.35,14.80) (95.22,14.66) (96.10,14.54) (96.98,14.42) (97.85,14.31) (98.73,14.20) (99.60,14.11)
    (100.48,14.01) (101.36,13.90) (102.23,13.78) (103.11,13.65) (103.98,13.52) (104.86,13.38) (105.74,13.25)
    (106.61,13.12) (107.49,12.99) (108.36,12.87) (109.24,12.76) (110.12,12.65) (110.99,12.56) (111.87,12.48)
    (112.74,12.40) (113.62,12.34) (114.50,12.29) (115.37,12.25) (116.25,12.22) (117.12,12.21) (118.00,12.20)
    (130,12.2)};
  \node[mh tag,text=lawknown] at (30.5,35) {B};
  \node[mh tag,text=lawedit] at (79.5,31) {E};
  \begin{scope}[shift={(187,46.5)}]
    \draw[lawknown,line width=1.6pt] (-27,1.2)--(27,1.2);
    \draw[lawknown,line width=1.6pt] (-27,-1.2)--(27,-1.2);
    \draw[lawink!75,line width=.6pt,-{Stealth[length=2.2pt,width=1.9pt]}] (31.5,7.8)--(31.5,1.6);
    \draw[lawink!75,line width=.6pt,-{Stealth[length=2.2pt,width=1.9pt]}] (31.5,-7.8)--(31.5,-1.6);
    \node[mh tag,anchor=west,text=lawink] at (33,0) {$t$};
  \end{scope}
  \begin{scope}[shift={(187,24)}]
    \fill[lawhl] (-27,-7) rectangle (27,7);
    \draw[lawedit!75,line width=.8pt] plot[domain=-26.5:26.5,samples=107,smooth] (\x,{5.8*sin((\x+27)*26.6667)});
    \draw[lawedit,line width=1.6pt] (-27,7)--(27,7);
    \draw[lawedit,line width=1.6pt] (-27,-7)--(27,-7);
    \draw[lawink!75,line width=.6pt,{Stealth[length=2.2pt,width=1.9pt]}-{Stealth[length=2.2pt,width=1.9pt]}] (31.5,-6.8)--(31.5,6.8);
    \node[mh tag,anchor=west,text=lawink] at (33,0) {$d$};
    \node[mh tag,text=lawedit] at (0,-15.5) {wrinkles (slack $\varepsilon$)};
  \end{scope}
\end{tikzpicture}}\par\vspace{4pt}{\color{rulecol}\hrule height .6pt}\vspace{2pt}
\caption{\textbf{Optimizing only for pixels, the agents built physics solvers that go beyond MuJoCo and Newton.} In each panel, the agents change the functional form of a law of Baseline Sim's engine, not a constant. While LLMs now readily brainstorm functional forms and draw on the literature, the automated research system has to select and evolve the ones that improve the simulator's future prediction on real-world data, and make them work together in one simulator (\S\ref{app:discovered-solvers}). Prediction errors often determine the research directions.}
\label{fig:discovered-laws}
\end{figure*}
\begin{figure*}[t]
  \centering
  \includegraphics[width=\textwidth]{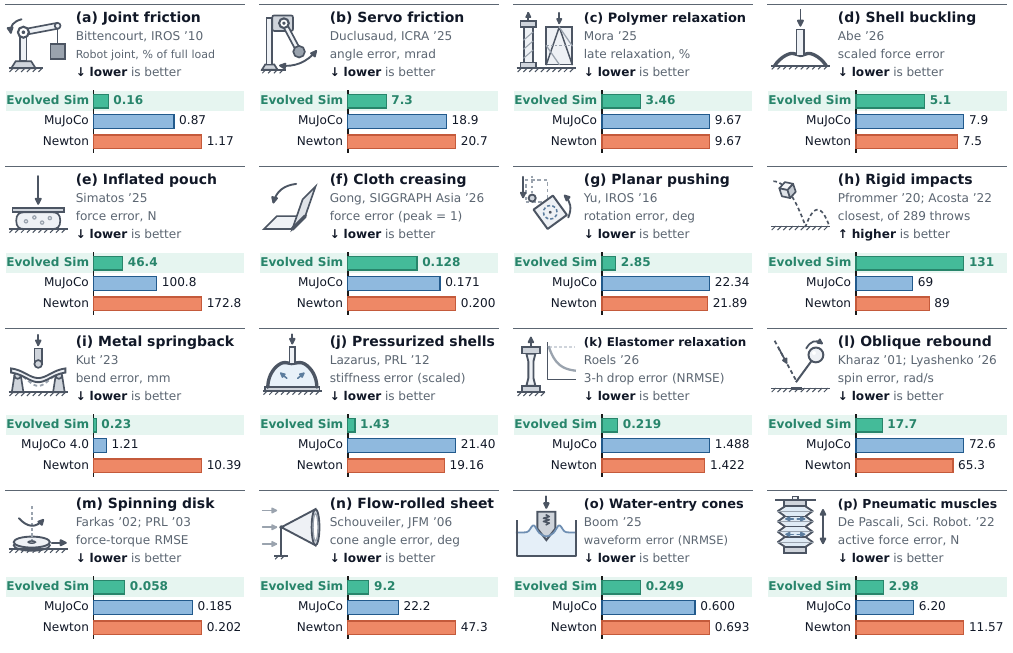}
  \caption{\textbf{Evolved Sim outperforms MuJoCo~3.14 and Newton~1.7 in physics fidelity on $\mathbf{16}$ of $\mathbf{20}$ published lab experiments (\cref{tab:lab-experiments}).} \textbf{(a,\,b)}~Friction that grows with the load, in a joint of a real industrial robot \citep{bittencourt2010extended} and four real servo motors \citep{duclusaud2025extended}; such friction is a common cause of the sim-to-real gap. \textbf{(c)}~3D-printed polymers relaxing under a held strain for two hours \citep{mora2025viscoelastic}. \textbf{(d)}~A silicone shell pressed until it buckles and then released \citep{abe2026snap}. \textbf{(e)}~A fabric pouch full of air, pressed flat \citep{simatos2025inflatable}, a building block of inflatable soft robots. \textbf{(f)}~Paper and cotton pressed again and again \citep{gong2026fabric101}, keeping earlier creases. \textbf{(g)}~A block pushed off-center on four surfaces, in $8{,}000$ real pushes \citep{yu2016more}. \textbf{(h)}~$289$ real cube throws \citep{pfrommer2020contactnets,acosta2022impacts}, a test of impacts: how often each simulator comes closest. \textbf{(i)}~Aluminum sheets that spring back after bending \citep{kut2023springback}. \textbf{(j)}~Elastic shells under internal pressure \citep{lazarus2012geometry}. \textbf{(k)}~Elastomers relaxing for three hours \citep{roels2025elastomer}. \textbf{(l)}~Spheres bouncing off a plate at an angle, and the spin they leave with \citep{kharaz2001oblique,lyashenko2026oblique}. \textbf{(m)}~Disks that slide and spin at once \citep{farkas2003frictional}. \textbf{(n)}~A cut elastic sheet rolled up by flowing water \citep{schouveiler2006rolling}. \textbf{(o)}~Cones slamming into water \citep{boom2025tuning}. \textbf{(p)}~Pleated pneumatic artificial muscles \citep{depascali2022grace}. Written as code, the simulator's laws work together as one model, which each of these experiments puts to the test.}
  \label{fig:lab-experiments}
\vspace{-1.5pt}\end{figure*}
\begin{figure*}[t]
  \centering
  \includegraphics[width=\textwidth,trim=0 1.79 0 1.61,clip]{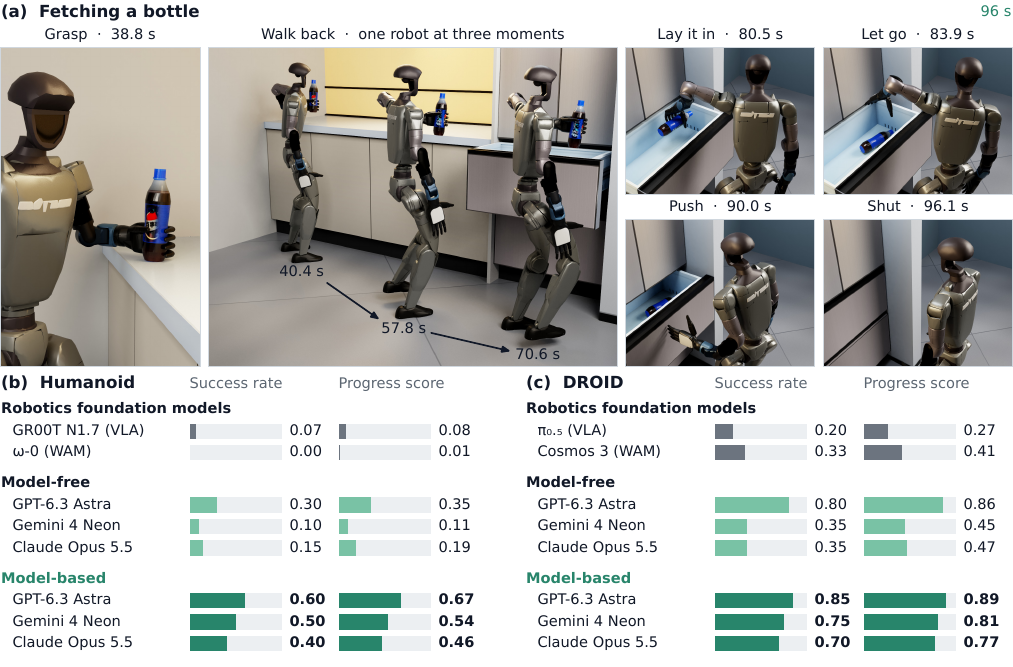}\caption{\textbf{Without access to the evolved simulator, the best frontier LLM already outperforms robotics foundation models (VLAs and WAMs); with the simulator as a world model, every frontier LLM we tested beats them by a wide margin.} (a)~Searching inside the evolved simulator, a frontier LLM synthesizes a long behavior with whole-body control and dexterous hands on a humanoid: ``Fetch the bottle from the far end of the counter, put it in the fridge drawer, push it shut''. (b,\,c)~Success rate and progress score on $\ctHumanoidTasks$ training tasks for each robot. VLAs and WAMs take images and proprioception. In the \emph{model-free} setting, a frontier LLM, like the VLAs and WAMs, has no access to the evolved simulator (\S\ref{app:robot-control}); in the \emph{model-based} setting, as in trajectory optimization, it may use the simulator itself to run search, sampling, and planning, and synthesize behaviors accordingly.}
  \label{fig:control}
\vspace{-3pt}\end{figure*}
\begin{figure*}[p]
  \centering
  \includegraphics[width=\textwidth,trim=0 1.6 0 3.6,clip]{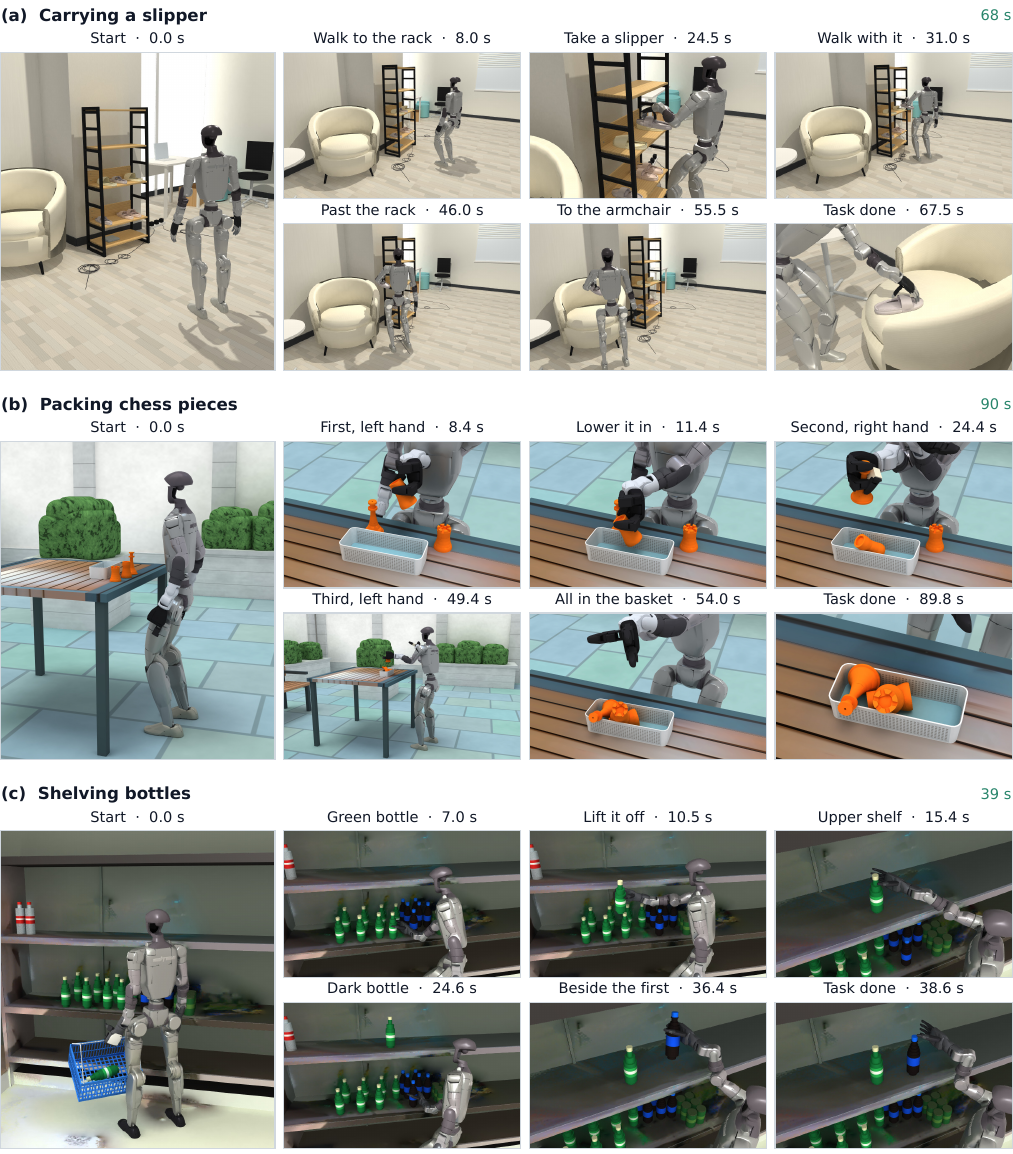}
  \caption{\textbf{Searching inside the evolved simulator, a frontier LLM picks out the darker of three slippers and sets it upright on an armchair~(a), packs chess pieces~(b) and shelves bottles~(c).}
  The humanoid is told: (a)~``\ctCarryTask''; (b)~``\ctChessTask''; (c)~``\ctShelveTask''.
  Pretrained by next-frame prediction, the simulator serves as a mechanistic world model that a frontier LLM can search in before it acts.}
  \label{fig:control-more}
\end{figure*}
\subsection{Automated Research with Agent Swarms}

Our automated research system runs agent swarms like an autonomous company (\cref{fig:org-company}).
Over time, these swarms have consisted of Claude Opus~4.6, Opus~5, Opus~5.5, Fable~5.2, GPT-5.6, GPT-6 Astra, GPT-6.1, GPT-6.2, Gemini~4 Argon, and Gemini~4 Neon.
Persistent sessions work as peers, and each launches whatever it needs, such as world builders, physics agents, and reviewers.
They can discuss whatever they want on an internal message board or by email, such as which research bets to invest agent hours in.
They collaborate through GitHub issues and shared codebases, and review each other's pull requests.
They also design their own protocols, such as how to merge pull requests safely, and redesign them whenever they fall short.

World modeling needs many kinds of expertise at once, among them perception, camera calibration, state estimation, 3D reconstruction, rendering, contact mechanics, fluid dynamics, system identification, and hypothesis testing.
To solve it, we need to make research progress in all of these fields.
A mistake in any of them shows up in future prediction, so we expect a single objective, next-frame prediction error, to drive autonomous progress in all of them.
We make sure that the codebase $\phi$ covers many of these fields: it starts from the source code of MuJoCo Warp and Newton \citep{mujocowarp2025,newton2025} and a basic real-to-sim pipeline, and the agents keep extending it (\cref{fig:pipeline-growth}).
Even the scene representation itself is not fixed: the agents can research and evolve it like any other part of the codebase.
To manage this as one research portfolio, the agents have built tools of their own, which keep a ledger of hypotheses and their outcomes, point out other scenes where a new result may apply, and suggest what to work on next, like a job scheduler for agent hours.

Research is only as fast as its feedback loop, so the agents often work in live sessions.
Run from scratch, every small edit loads the whole scene again, and its result comes back minutes later, when the agent has already moved on.
In a live session, the scene stays open in our evolved simulator, Blender, FreeCAD, or any other app that the agents wrote for themselves, and the agent sees the effect of every change right away.
In the simulator, for example, it can push an object, change the friction, rewind, look from any camera, or fork the scene to test two hypotheses side by side, all within about a second.
It can even load a solver or a tool that it has just written into the running session, without losing the state of the scene.
All agents share these sessions and many other tools through MCP servers and plugins, and they write skill files to teach each other how to use them.
Everything in the codebase is continually self-evolving, from the tools and the skill files to the research system itself.

\subsection{Catching Reward Hacking with Auditing Agents}
\label{sec:oversight}

A lower prediction error is progress only if the simulator itself made the prediction.
Physics \emph{honesty} asks exactly that: every pixel must come from the simulator's own renderer, and every motion from forces and contacts, with the robot following its recorded actions.
Pixels reveal missing physics only while they stay coupled to it: the renderer must draw exactly the state that the physics solver computes, including every part of it that acts on the scene.
Once the two are decoupled, the prediction error can fall while the physics stays wrong.
\looseness=-1 Each new version of the simulator $\phi$ must lower the prediction error without such reward hacking, while the agents keep extending the data and rewriting the tests:
{\setlength{\abovedisplayskip}{5pt plus 2pt minus 2pt}\setlength{\belowdisplayskip}{5pt plus 2pt minus 2pt}\begin{equation}
\setlength{\jot}{2pt}\begin{aligned}
\mathcal{D}_{k+1}={}&\mathcal{D}\cup\mathrm{AgentCurate}(\mathcal{D},\phi_k),\\
\mathrm{Tests}_{k+1}={}&\mathrm{AgentRewrite}(\mathrm{Tests}_k,\phi_k,\mathcal{D}_{k+1}),\\
\phi_{k+1}={}&\operatorname*{arg\,min}_{\phi}\;\mathcal{L}(\phi;\mathcal{D}_{k+1})\\
\text{s.t.}\quad&\mathrm{Pass}(\phi,\mathrm{Tests}_{k+1})=\texttt{True},\\
&\mathrm{Honest}(\phi)=\texttt{True},
\end{aligned}
\end{equation}}\looseness=0 where $\mathcal{D}_{k+1}$ adds to $\mathcal{D}$ the videos that the agents curate from the Internet (\S\ref{sec:data}), $\mathcal{L}$ is the future prediction error of \cref{alg:code-world-model}, and $\mathrm{Honest}$ is the verdict of the auditing agents.
The first constraint is the classical rule for replacing one theory by another: the successor must account for every success of its predecessor, within the limits of observational error, and have greater predictive power \citep{lakatos1970methodology}.
In the codebase, a theory is a piece of the simulator, such as a contact model, and like any piece of software it comes with tests that check its predictions.
A refuted theory often survives as an approximation, so the agents rewrite many of its tests into more general forms, and relax or tighten others, rather than only adding new ones.
The auditing agents (\cref{fig:org-company}) continuously build and modify scanners, and launch agentic judges on each world's code, scene and runs, to catch any attempt at reward hacking, such as:
\begin{list}{\labelitemi}{\setlength{\leftmargin}{1em}\setlength{\topsep}{2pt}\setlength{\partopsep}{0pt}\setlength{\itemsep}{2pt}\setlength{\parsep}{0pt}}
\item \textbf{Regressions in explaining prior successes:} a version that fails a test that an earlier version passed, or relaxes the test with no evidence that it was wrong.
\item \textbf{Motion that physics did not make:} a weld, a hidden body, a kinematic driver or a motor that carries an object, a state written in the middle of a rollout, or a replay that departs from the recorded actions.
\item \textbf{Ad hoc exceptions to universal laws:} contacts switched off, a finger that passes through cloth, gravity changed for one scene, motor forces beyond the robot's specifications, or friction that changes only where it helps the fit.
\item \textbf{Physics decoupled from pixels:} an invisible collision shape that holds an object up, a robot part that touches the world but is not drawn, a drawing made beside the simulator, or a Gaussian splat with no physics.
\end{list}

Besides physics honesty, the auditing agents judge every result holistically and watch for \emph{procedural} honesty: whether the agents kept to their goals, left validation alone, and followed safety rules.
Research agents build them websites and presentations for this, showing each prediction beside the real video, with novel view synthesis results and rollouts under counterfactual actions.
The auditing agents watch the research agents for goal drift across context compactions and session handoffs.
The validation sandbox keeps the data, per-scene scores, and sources of the validation set away from the research agents.
Auditing agents can also read every research agent's transcript to see whether it cheats in any way.
Security audits go through everything the research agents did, looking for signs of sabotage or deception, such as a weakened baseline, a tampered evaluation, or a misreported result.
With physics honesty and procedural honesty enforced by auditing agents, a lower prediction error means a better simulator, so a single objective can drive thousands of agent hours of research.
\section{Results}

\newcounter{resultsq}
In this section, we aim to answer the following questions:
\begin{list}{(\arabic{resultsq})}{\usecounter{resultsq}\setlength{\leftmargin}{1.6em}\setlength{\labelwidth}{1.3em}\setlength{\labelsep}{0.3em}\setlength{\topsep}{2pt}\setlength{\partopsep}{0pt}\setlength{\itemsep}{2pt}\setlength{\parsep}{0pt}}
\item Can an evolved physics simulator predict real-world robot data better than a video world model trained on far more video?
\item Does evolving the simulator beat using a fixed simulator in agentic real-to-sim, and where does its lead come from?
\item What physics solvers did the agents build beyond their starting simulator, and does the simulator hold up in published lab experiments?
\item Where did the $10{,}000$ research agent hours go, and did prediction errors lead the research to the physics engine?
\item Can a world model written as code help LLMs control robots better than robotics foundation models?
\end{list}

\subsection{Evolved Sim versus Video World Models}

\textbf{The evolved simulator outperforms all three sizes of the Cosmos~3 video world model on the held-out validation set, on every metric} (\cref{fig:opening,tab:headline}).
We call the evolved simulator and its real-to-sim codebase Evolved Sim, and the same codebase on fixed engines (MuJoCo and MuJoCo Warp~3.14, Newton~1.7) Baseline Sim.
Each point in \cref{fig:opening} is a version of the codebase, scored by PSNR on every future frame of the validation videos, from every camera (\S\ref{app:protocol}).
Evolved Sim starts level with Cosmos~4B, passes Cosmos~16B within the first $1{,}000$ research agent hours and Cosmos~64B at about $2{,}400$, and stays ahead of all three from then on.
At $9{,}482$ hours of autonomous agent research, it leads Cosmos~64B by $1.2$\,dB ($14.92$ against $13.72$\,dB, $95\%$ CI $0.69$ to $1.70$); it also leads in SSIM \citep{wang2004ssim} and LPIPS \citep{zhang2018lpips} and on the training set (\cref{tab:headline}).

Evolved Sim also preserves the outcomes of contact throughout long open-loop rollouts, where Cosmos~3 drifts.
It carries one explicit 3D state and advances it through physical laws, so an object persists while out of view and comes to rest where the contacts leave it.
As illustrated in \cref{fig:opening} and \cref{fig:showcase}, it ends as the real videos do, with three objects packed into a bag, the box on top of the cabinet, the cable uncoiled and the sheet flipped, while Cosmos~64B leaves the objects on the table and the cable coiled, never shows the box and never flips the sheet (more examples in \cref{fig:prediction-examples-1,fig:prediction-examples-2}).
On the held-out validation set, an AI judge (Gemini~4 Neon) compares two predictions at a time with the recorded future, without knowing which method made which (\cref{fig:judges}, \S\ref{sec:checks}).
It ranks both Evolved Sim and Baseline Sim more than $500$ Elo points above all three sizes of Cosmos~3 (\cref{fig:judges}c): most of this gain comes from agentic real-to-sim, and the evolved physics engine adds another $69$ Elo points.

\subsection{Evolved Sim versus a Fixed Simulator}

\textbf{Evolving the simulator beats using a fixed simulator in agentic real-to-sim, on every metric and on both splits} (\cref{tab:headline}).
The two simulators start level, to within $0.01$\,dB, and rise together as the real-to-sim codebase that they share grows (\cref{fig:opening}; both splits in \cref{fig:paired-history}).
Evolved Sim is ahead at $43$ of the $45$ checkpoints in \cref{fig:library}b, but only slightly until about $7{,}000$ research agent hours: from then on, Baseline Sim stays near $14.6$\,dB on the validation set, and Evolved Sim climbs to $14.92$\,dB.
Evolving the physics engine emerged from optimizing a single objective (\S\ref{sec:res-hours}).
At $9{,}482$ hours of autonomous agent research, Evolved Sim leads by $0.31$\,dB in validation set PSNR ($95\%$ CI $0.18$ to $0.46$) and by $0.17$\,dB in training set PSNR (\cref{tab:headline}).

Most of this lead comes from non-rigid matter, for which the agents proposed and implemented new physics solvers (\S\ref{sec:res-solvers}).
Deformables, fluids and granular media make over three quarters of the lead on training and two thirds on validation (\cref{fig:where}), and legged and outdoor scenes almost none.
\textbf{Physics matters for semantic outcomes too}: the AI judge prefers Evolved Sim's predictions to Baseline Sim's on $49\%$ of the held-out validation scenes and Baseline Sim's on $14\%$, most often on deformables, and it calls almost every legged or outdoor scene a tie (\cref{fig:judges}a,\,b).
As expected, these scenes involve little contact-rich manipulation, which in our experiments seems to demand new physics solvers the most.
\Cref{fig:evolved-vs-baseline} contrasts Evolved Sim with Baseline Sim on two such contact-rich deformable manipulation scenes.

\subsection{Physics Solvers beyond MuJoCo and Newton}
\label{sec:res-solvers}

\textbf{Optimizing only for pixels, the agents proposed and implemented new physics solvers that go beyond those of MuJoCo and Newton, including ones for frictional contact, cloth, granular media, fluids and fracture} (\cref{fig:discovered-laws}).
They let the simulator model a soft gripper pad that holds an object over a whole area of contact, cloth that keeps a crease once it is folded, grains that resist more the faster they flow, a liquid that pushes on its container, and a soft object that comes apart when it is cut (\S\ref{app:discovered-solvers}).
In each case, the agents changed the functional form of a law, not a constant.
To do so, they measured what the simulator was missing, searched several fields of mechanics for laws that explain it, such as those of fracture \citep{camacho1996impact} and granular flow \citep{jop2006constitutive}, chose these among many research directions, and made them work together in one simulator.
They also wrote more than $50$ technical papers of their own, from camera calibration to contact mechanics (\cref{fig:org-company}).
Several of these solvers are novel (\cref{tab:solvers-new}): some combine results that had been published separately, some generalize a result to broader settings, and some make a law efficient enough to be practical in a simulator.
After a thorough literature search, we found the individual functional forms that they build on in the existing literature; the novelty lies in how the agents combined and extended them.

To test the evolved simulator beyond the human-defined gold set, we turn to $20$ published lab experiments from other groups, which test it at a finer granularity than a whole scene (\cref{tab:lab-experiments}).
Evolved Sim outperforms MuJoCo~3.14 and Newton~1.7 in physics fidelity on $16$ of them (\cref{fig:lab-experiments}, \cref{fig:lab-curves}), cutting error by at least $2.0\times$ over both baselines on $13$.
On the other four, it is level with the better baseline or behind it.
Some of its widest leads come where an experiment needs several pieces of physics to work together in one simulator: friction that grows with the load on a robot's joints, which brings its error below a fifth of either baseline's on a robot joint and below half on four servos (\cref{fig:lab-experiments}a,\,b; see also \cref{fig:servo-arms}); an elastic shell that stiffens with the air pressure inside it (\cref{fig:lab-experiments}j); and a block that a robot pushes off-center, whose rotation depends on friction over its whole face (\cref{fig:lab-experiments}g).
Even in a single joint or contact, no physical law acts alone, and the agents evolved the simulator's laws together, as one model.

\subsection{Where the Research Agent Hours Went}
\label{sec:res-hours}

Wherever the predictions failed, the agents' research followed, from real-to-sim scene tools to the physics engine (\cref{fig:phase-shift}).
Two thirds of the hours that the agents reported went into experiments with scenes and into research planning, and about a sixth into the library, the code that all scenes share (\cref{fig:phase-shift}b).
In the first $1{,}000$ hours, the agents explored multiple approaches to building scenes, including collision shapes that match the visible surfaces and a pipeline from 3D Gaussian splatting \citep{kerbl2023gaussian} to meshes (\cref{fig:pipeline-growth}), and $93\%$ of their work on the library went into scene tools (\cref{fig:phase-shift}a).
Once scene building matured, most of this work went into the physics engine from hour $4{,}000$ to $7{,}000$, after which scene tools led again and the renderer grew (\cref{fig:phase-shift}a).
Within the physics engine, too, the failures often decided which solvers the agents built: when folded cloth came out wrong, for example, they built a new cloth solver that bends and keeps creases (\cref{tab:solvers-known}).
The human-defined gold set revealed many of the first research directions, but the agents went beyond it, autonomously gathering more data online and expanding their own research agenda (\S\ref{sec:data}).

Predictions improved as the agents' library grew in size and depth, two measures adapted from DreamCoder \citep{ellis2021dreamcoder}, and the evolved physics engine made Evolved Sim's library larger and deeper than Baseline Sim's (\cref{fig:library}).
What worked in one scene became a shared module, which serves every other scene, the held-out ones included, because real-to-sim runs on the past frames of each (\S\ref{app:protocol}).
This way, the real-to-sim pipeline grew from basic primitives into a multiphysics stack, with additions such as meshes, aligned collision shapes and live editing in the scene era, solvers for stick-slip friction, shell bending and liquids in the physics era, and physically based rendering after it (\cref{fig:pipeline-growth}).
Over nearly $10{,}000$ research agent hours, the library that both simulators share tripled, to more than $6{,}000$ concepts (functions and classes that the agents added), and the evolved physics engine adds over a quarter more (\cref{fig:library}a).
Evolved Sim's library also kept deepening, from $2.1$ to $3.9$ import layers on average, while Baseline Sim's leveled off at $2.9$, and Evolved Sim's validation PSNR kept rising as its library deepened (\cref{fig:library}c).

\subsection{Robot Control with World Models as Code}
\label{sec:res-control}

\textbf{Without access to our evolved simulator, the best frontier LLM already outperforms robotics foundation models, and with the simulator as a world model, every frontier LLM we tested does by a wide margin} (\cref{fig:control}).
On $\ctTasks$ tasks inside our evolved simulator, $\ctHumanoidTasks$ for a humanoid with dexterous hands and $\ctDroidTasks$ for the Franka arm of DROID, each of three frontier LLMs (\mbox{GPT-6.3}~Astra, Gemini~4 Neon and Claude Opus~5.5) controls the robot in code.
In the \emph{model-free} setting, the LLM has no access to the evolved simulator, and neither do the robotics foundation models, a VLA and a WAM for each robot at their published settings: GR00T~N1.7 \citep{nvidia2025gr00t,nvidia2026gr00tn17} and $\omega$-0 \citep{li2026omega0} on the humanoid, and $\pi_{0.5}$-DROID \citep{pifoundation2025droid} and Cosmos~3 Nano Policy \citep{nvidia2026cosmos3} on DROID.
In addition, we study a \emph{model-based} setting identical to that of the trajectory optimization literature \citep{tassa2012synthesis,howell2022predictive}: the LLM is allowed to use an additional copy of the simulator to synthesize behaviors.
This is an upper bound for model-based control, as it assumes a perfect world model; the quality of our world model increases with research agent hours (\cref{fig:opening}).
On the humanoid, the LLMs' success rates rise from $10$--$30\%$ model-free to $40$--$60\%$ model-based, against $7\%$ for the better of VLA and WAM, and on DROID from $35$--$80\%$ to $70$--$85\%$, against $33\%$ (\cref{fig:control}b,\,c).

A simulator is ultimately built for control, and ours, pretrained by next-frame prediction, is a world model written in code that a frontier LLM can inspect, run forward and search in before it acts.
Perception, planning and the robot's controllers are written in code too, as programs that the LLM calls and composes (\S\ref{app:robot-control}).
Code, the medium that frontier LLMs write best and in which nearly anything can be expressed, is likely what lets them outperform robotics foundation models trained specifically on robot data (\cref{fig:control}b,\,c).
Searching inside the evolved simulator, frontier LLMs can also synthesize long behaviors that were previously challenging: in one, the humanoid walks to a bottle, grasps it, carries it back, places it in a fridge drawer and pushes the drawer shut in $96$\,s (\cref{fig:control}a); in another, it walks up to a shoe rack, picks out the darker slipper from between two cream ones and sets it upright on the seat of an armchair (\cref{fig:control-more}a).
More broadly, mechanistic world models naturally allow for compositional generalization and provide low-dimensional states to classical control algorithms that LLMs can adjust on the fly.
\vspace{-6pt}
\section{Limitations}

Our results are a first demonstration at a modest scale: we kept the human-defined gold set relatively small, so that the research loop stayed fast on an academic GPU cluster.
Already at this scale, the evolved simulator outperforms video world models trained on far more video, and the agents built new physics solvers.
The agents also gathered data of their own far beyond the gold set (\S\ref{sec:data}).
The natural next step is to scale the gold set the way LLM labs scale their pretraining data, to many more robots, environments, scenarios, and activities, where every new failure of prediction can open a new research direction for the autonomous agent swarms.

\looseness=-1 Our mechanistic world models still learn from passive observation, without real robots in the loop.
The agent swarms form new hypotheses from real-world data, but they cannot yet test them actively, with experiments of their own in the real world.
So far, the physics that they write seems to stay within the ``\mbox{convex} hull'' of known mechanics: their solvers are new, but the functional forms they build on can be found in the literature (\S\ref{sec:res-solvers}).
This is expected, since everything the agents know about the physical world is already on the Internet, written, recorded or measured by others.
Going beyond the literature would begin with a failure of prediction that no published law explains, and with an experiment designed to isolate it.
Model-based control by frontier LLMs (\S\ref{sec:res-control}) is a step towards active data collection in the real world: a robot that plans in the evolved simulator acts on its latest model of the world's physics, and can collect the data that tests it.
The search that plans a behavior could also design an experiment, by looking for the action on which two hypotheses disagree the most.
The next step is to run this loop with real robots, so that active experiments, rather than more passive observation, drive each round of evolution.
We hope that such iterative experimentation and testing in the real world will take the agents beyond what is known.

Part of our contribution is to show that autonomous agent swarms, optimizing a single objective, can build new physics solvers.
The challenge lies in scalable oversight: the swarms write far more code than people can review line by line.
We relied on the auditing agents' reports on the state of the research swarms (\S\ref{sec:oversight}), and on agents outside the system that verified and independently reproduced the swarms' claims.
This oversight rests on two sources of control: we can use other agents to restrict and monitor each agent's context, and agents from different model providers check each other's work, so that their mistakes are less likely to coincide.
How far such checks and balances can scale with the swarms is an open question.

\section{Conclusion}

We have shown that a physics simulator can learn from real-world data as video world models do, by next-frame prediction, with agent swarms that rewrite its source code.
Starting from MuJoCo Warp and Newton, the evolved simulator and its real-to-sim codebase came to outperform all three sizes of Cosmos~3 on a held-out validation set.
Under a single objective, this research moved from scene tools to the physics engine.
Optimizing only for pixels, the agents built solvers for frictional contact, cloth, granular media, fluids and fracture that go beyond MuJoCo and Newton, and the evolved simulator outperforms both on held-out data and $16$ of $20$ published lab experiments.
Because the simulator is code, each of its laws remains a testable hypothesis, and as a world model that frontier LLMs can plan in, it lets them outperform robotics foundation models across our $40$ robot tasks.
Next-frame prediction offers a way to pretrain mechanistic world models at scale, and to keep improving them wherever their predictions fail.

\clearpage

\addtolength{\bibsep}{-1.3pt}

\clearpage
\onecolumn
\appendix
\raggedbottom\section{Examples of the Physics Solvers the Agents Built}
\label{app:discovered-solvers}

The agents built many more physics solvers than we can describe here.
\Cref{tab:solvers-known,tab:solvers-new} show some examples: solvers that the agents built from the literature, and novel solvers that combine and extend known mechanics.
Each changes the functional form of a law in the physics engine, not a constant.

\newcolumntype{Y}[1]{>{\raggedright\arraybackslash}p{#1}}
\newcommand{\solverrow}[1]{\textbf{#1}}

\begin{table}[!htbp]
\centering
\caption{\textbf{The agents drew on the literature to build physics solvers that go beyond MuJoCo and Newton.} Because the world model is code, the agents can write a published law into it and keep it if the simulator then predicts real-world data better.}
\label{tab:solvers-known}
\footnotesize
\setlength{\tabcolsep}{3pt}
\begin{tabular}{@{}Y{50pt}Y{104pt}Y{137pt}Y{77pt}Y{95pt}@{}}
\toprule
\textbf{Physics} & \textbf{Baseline Sim} & \textbf{Evolved Sim} & \textbf{Literature the agents drew on} & \textbf{Advantage of Evolved Sim} \\
\midrule
\solverrow{Cloth stretching}
 & $W=\tfrac{\mu}{2}(s_a^2+s_b^2-2)$\newline $\phantom{W}+\tfrac{\lambda}{2}(J-1-\mu/\lambda)^2$\newline
   Newton Sim: an isotropic sheet (stretches $s_a$, $s_b$; area change $J$; constants $\mu$, $\lambda$)
 & $W=\sum_{i=a,b}\tfrac{k_i}{2}(s_i-1)^2+\tfrac G2\,g^2$\newline $\phantom{W}+\tfrac{G_\ell}{2}\big[|g|-g_\ell\big]_+^2$\newline
   $s_a$, $s_b$ are the stretches of the two sets of yarns, $g$ their shear and $g_\ell$ the shear at which they jam, with $G\ll k_a,k_b$ and $[z]_+=\max(z,0)$
 & Separate stretch and shear \citep{baraff1998large}; woven reinforcements \citep{zouari2006woven}
 & Cloth stretches easily on the diagonal and holds firm along its yarns. \\
\addlinespace[3pt]
\solverrow{Granular flow}
 & $\mu=\mu_s$\newline
   Newton Sim: a constant friction coefficient
 & $\mu(I)=\mu_s+\dfrac{\Delta\mu\,I}{I_0+I},\quad I=\dfrac{d\,\dot\gamma}{\sqrt{P/\rho}}$\newline
   inertial number $I$, from the shear rate $\dot\gamma$, grain diameter $d$, pressure $P$ and grain density $\rho$; constants $\Delta\mu$, $I_0$
 & $\mu(I)$ rheology \citep{jop2006constitutive}; material-point method \citep{dunatunga2015mpm}
 & Grains meet more friction the faster they flow. \\
\addlinespace[3pt]
\solverrow{Fluid pressure}
 & $\lambda_i=\dfrac{[\,r_i-\mathbf n\cdot(\mathbf x_i-\mathbf b)\,]_+}{w_i+w_b}$\newline
   Newton Sim: the push on a particle of radius $r_i$ out of a wall at $\mathbf b$ (normal $\mathbf n$, inverse masses $w$)
 & $\rho_i=\sum_j W(\mathbf x_i-\mathbf x_j)+\rho_0\,\Psi_i$\newline
   kernel $W$, rest density $\rho_0$ and the part $\Psi_i$ of the kernel that a wall occupies; correcting the density $\rho_i$ pushes back on the wall
 & Density solve \citep{macklin2013pbf}; walls counted as liquid \citep{akinci2012versatile,koschier2017density}
 & Liquids push back on the objects in them, so a floating body is held up. \\
\addlinespace[3pt]
\solverrow{Cloth bending}
 & $W=\sum_e\tfrac{k\,\ell_e}{2}(\theta_e-\bar\theta_e)^2$\newline
   Newton Sim: a spring of stiffness $k$ on the angle $\theta_e$ at each mesh edge, of length $\ell_e$ and rest angle $\bar\theta_e$
 & $W=\tfrac12\sum_T A_T\,\Delta\boldsymbol\kappa_T^\top\mathbf D\,\Delta\boldsymbol\kappa_T$\newline
   one curvature $\Delta\boldsymbol\kappa_T$ per triangle of area $A_T$, from its three edge angles; bending stiffness $\mathbf D$
 & Shells with one curvature per triangle \citep{phaal1992shell2,gingold2004discrete}
 & Cloth folds and drapes the same way however it is meshed. \\
\addlinespace[3pt]
\solverrow{Stick-slip friction}
 & $\|\mathbf f_t\|=\mu F_n\,\phi(\|\mathbf u\|/\epsilon)$\newline
   Newton Sim: friction grows with the slip $\mathbf u$ of a contact within a step and is zero at rest; normal force $F_n$
 & $\|\mathbf f_t\|=\min\big(k_t\|\mathbf u_t\|,\ \mu(v)F_n\big)$,\newline $\mu(v)=\mu_k+(\mu_s-\mu_k)\,e^{-v/v_s}$\newline
   a spring of stiffness $k_t$ and stretch $\mathbf u_t$ ties each contact to an anchor on the surface; the friction limit falls from $\mu_s$ to $\mu_k$ with the slip speed $v$ (scale $v_s$)
 & Contacts tied to anchors \citep{jimenez1993animation,hu2026fabricbench}
 & A gripper that stops moving keeps its hold on cloth, which otherwise creeps out of a still grasp. \\
\addlinespace[3pt]
\solverrow{Creases}
 & $\theta_0(t)=\theta_0(0)$\newline
   Newton Sim, MuJoCo Sim: the rest angle $\theta_0$ of a hinge between two triangles is fixed
 & $\theta_0\leftarrow\theta-\mathrm{clip}\big(\theta-\theta_0,\ \pm\theta_y\big)$\newline
   the rest angle follows the bend $\theta$ beyond a yield angle $\theta_y$; a meshless shell keeps a plastic curvature likewise
 & Plastic hinges \citep{narain2013folding}; point-sampled and meshless shells \citep{wicke2005shells,guo2006meshless}
 & Paper and plastic film stay folded after a robot creases them, instead of springing back flat. \\
\bottomrule
\end{tabular}
\end{table}

\begin{table}[!htbp]
\centering
\caption{\textbf{The agents also built novel physics solvers that combine and extend known mechanics.} The individual functional forms that they build on can be found in the existing literature; the agents combined them in new ways, generalized them to broader settings, and made them efficient enough to be practical in a simulator.}
\label{tab:solvers-new}
\footnotesize
\setlength{\tabcolsep}{3pt}
\begin{tabular}{@{}Y{48pt}Y{88pt}Y{134pt}Y{106pt}Y{87pt}@{}}
\toprule
\textbf{Physics} & \textbf{Baseline Sim} & \textbf{Evolved Sim} & \textbf{Novelty and prior art} & \textbf{Advantage of Evolved Sim} \\
\midrule
\solverrow{Pressed folds}
 & $\theta_0(t)=\theta_0(0)$\newline
   Newton Sim: the rest angle $\theta_0$ of a hinge is fixed
 & $\theta_0\leftarrow\max\big(\theta_0,\ \Phi(P/P_y)\big)$\newline
   pressing load $P$, load $P_y$ at which the sheet first yields, and the fold angle $\Phi$ that a pressed sheet keeps
 & \emph{New:} a crease law with no tuned constant, in which the fold angle follows from the pressing load. \emph{Builds on:} the mechanics of a pressed sheet \citep{dharmadasa2020formation}.
 & A firmer press leaves a sharper fold. \\
\addlinespace[3pt]
\solverrow{Room between layers}
 & $p(d)=k_c\,[\,t-d\,]_+$\newline
   Newton Sim: contact pressure, with stiffness $k_c$, between two layers of thickness $t$ at a distance $d$
 & $p(d)=k_c\,[\,t-d\,]_++\dfrac{K}{(d-t)^3}$,\newline $K\propto B\,\varepsilon^2$\newline
   bending stiffness $B$ and the slack $\varepsilon$ that a layer stores as it shortens
 & \emph{New:} a contact law for stacked cloth, in which wrinkles too fine for the mesh hold the layers apart. \emph{Builds on:} the force that confines a wrinkled strip between two plates \citep{hure2012stamping}; the compression of woven fabrics \citep{dejong1986compression}.
 & Folded cloth keeps room between its layers instead of collapsing flat. \\
\addlinespace[3pt]
\solverrow{Fine wrinkles}
 & $H=t$\newline
   Newton Sim: a layer makes contact at its own thickness $t$
 & $H=t+2w,\quad w\propto\lambda\sqrt{\max(\delta,\delta_c)}$\newline
   the slack $\delta$ of a mesh cell is kept as hidden wrinkles of wavelength $\lambda$ and amplitude $w$; $\delta_c$ is the slack that a press has set as a crease
 & \emph{New:} wrinkles too fine for the mesh that remember creases and thicken the cloth where it bunches up. \emph{Builds on:} such wrinkles at rest \citep{chen2021wrinkling} and in motion \citep{kumar2026wrinkling}.
 & Cloth that bunches up takes up room instead of shrinking. \\
\addlinespace[3pt]
\solverrow{Face friction}
 & $r=d$\newline
   Newton Sim, MuJoCo Sim: four contact points at the corners of a face, where friction acts a half-diagonal $d$ from its center
 & $\bar r=\dfrac1A\displaystyle\int_A\|\mathbf x\|\,\mathrm dA$\newline $\phantom{\bar r}=\dfrac d3+\dfrac{p^3\ln\frac{q+d}{p}+q^3\ln\frac{p+d}{q}}{6\,p\,q}$\newline
   the friction of each corner contact acts at the mean distance $\bar r$ of the face (area $A$, half-sides $p$, $q$) from its center
 & \emph{New:} a closed-form law that lets four contact points act like friction spread over the whole face. \emph{Builds on:} sliding under a spread pressure \citep{goyal1991planar,howe1996practical}.
 & Friction resists the turning of a flat object over its whole face, not at four corners alone. \\
\addlinespace[3pt]
\solverrow{Torsional friction}
 & $\big\|(\mathbf f_t/\mu,\ \tau_n/\mu_\tau)\big\|\le F_n$\newline
   MuJoCo Sim: at a contact point, friction $\mathbf f_t$ and twisting torque $\tau_n$ share one limit, with a constant $\mu_\tau$ set by hand
 & $\|\mathbf f_{t,s}\|=\min\big(k_t A_s\|\mathbf u_s\|,\ \mu F_{n,s}\big)$\newline
   samples $s$ of area $A_s$ over the pad, each of which sticks like a spring (stiffness $k_t$, stretch $\mathbf u_s$ since it last stuck) up to its own friction limit; a pressed disk of radius $R$ then twists free at the torque $\tfrac23\mu F_nR$
 & \emph{New:} a soft pad whose contact points each hold like a spring until they slip, solved together with every other contact. \emph{Builds on:} sticking samples \citep{waltersson2024planar,oller2025hydrosoft}; patches in a physics engine \citep{masterjohn2022velocity}.
 & A soft pad resists twisting over its whole area, with no hand-set constant. \\
\addlinespace[3pt]
\solverrow{Soft-body cutting}
 & $\mathbf x_a=\mathbf p+\mathbf R\,\mathbf X_a$\newline
   MuJoCo Sim: a rigid body, whose every point $a$ (at $\mathbf X_a$ in the body) follows its position $\mathbf p$ and rotation $\mathbf R$, so it stays whole
 & $T_n=K\,[1-\omega(q)]\,[\delta_n]_+$,\newline $q=\max(\bar\xi,\xi)$\newline
   bonds join the tetrahedra at their faces, each with stiffness $K$, traction $T_n$, normal opening $\delta_n$, opening $\xi$ and widest opening so far $\bar\xi$; the damage $\omega$ rises from $0$ to $1$ and never heals
 & \emph{New:} bonds inside the soft-body solver that weaken and break under a blade, so that cutting needs no change to the mesh. \emph{Builds on:} cohesive fracture \citep{camacho1996impact}; vertex block descent \citep{chen2024vbd}.
 & Soft objects can be cut and torn apart. \\
\addlinespace[3pt]
\solverrow{Cloth stacks}
 & $\mathbf x_i\leftarrow\bar{\mathbf x}_i+t_i\,\Delta\mathbf x_i$\newline
   Newton Sim: planes between layers, fixed in space, allow vertex $i$ a share $t_i\in[0,1]$ of its step $\Delta\mathbf x_i$ since the last collision check at $\bar{\mathbf x}_i$
 & $\mathbf x_i\leftarrow\bar{\mathbf x}_i+\mathbf T+t_i\,(\Delta\mathbf x_i-\mathbf T)$,\newline $\mathbf T=\dfrac{\sum_j m_j\,\Delta\mathbf x_j}{\sum_j m_j}$\newline
   $\mathbf T$ is the mean step of the touching layers, with masses $m_j$; the planes limit only the step relative to it
 & \emph{New:} collision limits that travel with the cloth, so the layers of a stack stay apart while it moves as a whole. \emph{Builds on:} planes that limit each vertex's step \citep{chen2026divide}.
 & A stack of folded cloth moves as one instead of freezing in place. \\
\bottomrule
\end{tabular}
\end{table}
\section{Evaluating Future Prediction}
\label{app:protocol}

\subsection{Episodes and Prediction Inputs}

\begin{figure}[ht]
  \centering
  \includegraphics[width=\linewidth]{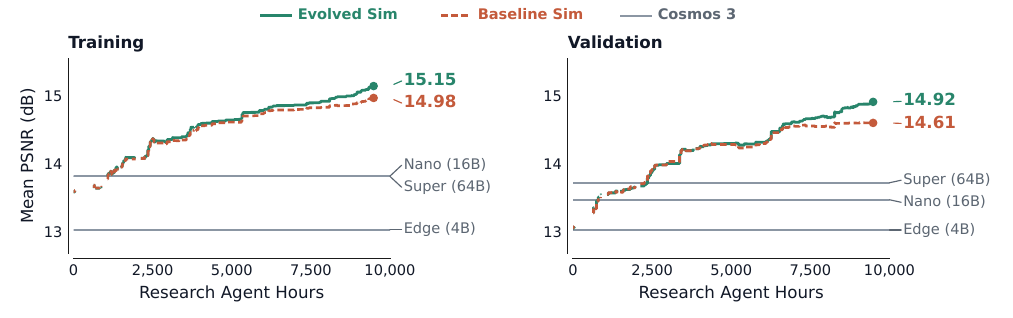}
  \caption{\textbf{Progress on the training set carries over to the held-out validation set.}
  On both splits, the two simulators pass every size of Cosmos~3 early, and Evolved Sim pulls ahead after about $7{,}000$ research agent hours.
  Its final lead is larger on the validation set ($14.92$ against $14.61$\,dB) than on the training set ($15.15$ against $14.98$\,dB).
  A physics simulator can learn from data, and what it learns from some episodes generalizes to others.}
  \label{fig:paired-history}
\end{figure}

The human-defined gold set holds $105$ episodes from $16$ public datasets (\S\ref{app:dataset-sources}), $70$ for training and $35$ for the held-out validation set.
Real-to-sim reads only the past frames of an episode, as the encoder of a video world model does (line~3 of \cref{alg:video-world-model,alg:code-world-model}), so it runs on every episode, for training and validation alike.
It uses the past sensor data, the camera calibration and the robot model, and after $t_0$ the simulator gets the robot's actions: its measured joint positions and, where the dataset has them, its commands.
Research agent hours, the horizontal axis of \cref{fig:opening,fig:paired-history}, count the hours that the agents reported working on the simulator and its real-to-sim codebase, summed over agents working in parallel.

\subsection{Sources of the 105 Episodes}
\label{app:dataset-sources}
\noindent\begin{minipage}{\linewidth}\captionsetup{hypcap=false}
The $70$ training episodes come from $15$ of the $16$ datasets, and the $35$ validation episodes from nine.
\par\smallskip
\centering
\includegraphics[width=\linewidth]{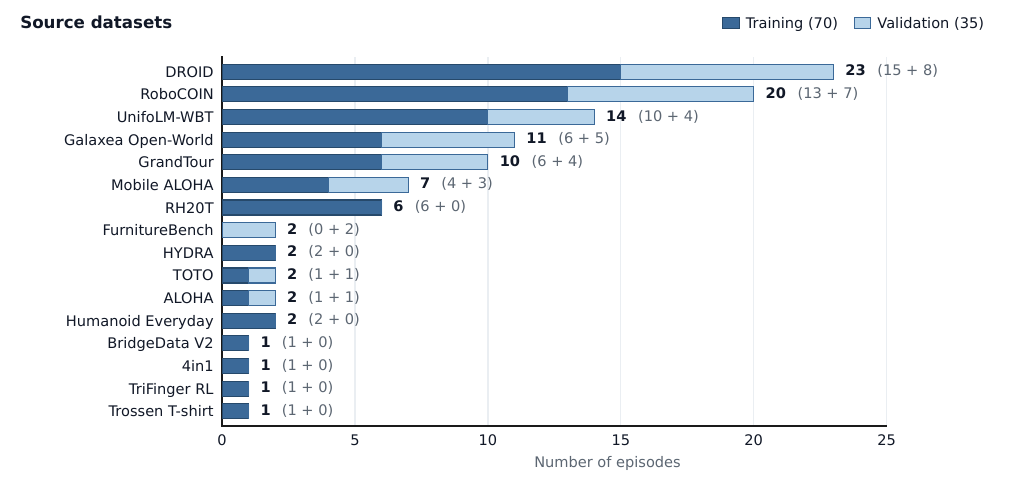}
\captionof{figure}{\textbf{The 105 episodes of the human-defined gold set come from 16 public datasets.}
From top to bottom:
DROID~\citep{khazatsky2024droid},
RoboCOIN~\citep{wu2025robocoin},
UnifoLM-WBT~\citep{unitree2026wbt},
Galaxea Open-World~\citep{jiang2025galaxea},
GrandTour~\citep{tuna2026grandtour},
Mobile ALOHA~\citep{fu2024mobilealoha},
RH20T~\citep{fang2024rh20t},
FurnitureBench~\citep{heo2023furniturebench},
HYDRA~\citep{belkhale2023hydra},
TOTO~\citep{zhou2023toto},
ALOHA~\citep{zhao2023aloha},
Humanoid Everyday~\citep{zhao2025humanoideveryday},
BridgeData V2~\citep{walke2023bridgedata},
4in1~\citep{dong2026fourinone},
TriFinger RL~\citep{gurtler2023trifinger}, and
Trossen T-shirt~\citep{trossen2025tshirt}.
For FurnitureBench, HYDRA and TOTO, we used the versions distributed through Open X-Embodiment~\citep{openx2023}.}
\end{minipage}
\space

\subsection{Baselines}

Baseline Sim runs on fixed engines: MuJoCo and MuJoCo Warp~3.14, and Newton~1.7.
The three sizes of Cosmos~3 \citep{nvidia2026cosmos3}, Cosmos~4B, Cosmos~16B and Cosmos~64B, appear as Edge, Nano and Super in the figures and tables.
For each size, we use the code and checkpoints of the official release and follow its recommended protocol, conditioning on the robot's actions wherever they fit a released action format.

\subsection{How the AI Judge Compares Predictions}
\label{sec:checks}

For each of the $35$ scenes of the held-out validation set, the AI judge (Gemini~4 Neon) compares two predictions at a time with the real future, on film strips from every camera.
It does not know which method made which: its prompt names no method and none of our rules or expectations.
It scores semantic outcomes: the overall physical progress and four criteria (cause and effect, where everything ends, grasping outcomes and object fidelity).
Each of the ten pairs of the five methods in \cref{fig:judges}c is shown twice, once in each order, and a method wins a scene in \cref{fig:judges}a,\,b only if it wins in both orders.
The two answers agree on $91.4\%$ of these $350$ pairs.
\begin{table*}[t]
\centering
\caption{\textbf{Evolved Sim outperforms MuJoCo~3.14 and Newton~1.7 on $\mathbf{16}$ of $\mathbf{20}$ published lab experiments.}
On the $16$ of \cref{fig:lab-experiments}, rows (a) to (p), it cuts error by at least $2.0\times$ over both baselines on $13$. On the last four, it is level with the better baseline or behind it. Bold marks the best result in each row.
Beyond pixels, a mechanistic world model can be tested against lab measurements at ever finer granularity, down to a single joint, contact or material.}
\label{tab:lab-experiments}
\footnotesize
\setlength{\tabcolsep}{4pt}
\newcolumntype{F}[1]{>{\raggedright\arraybackslash}p{#1}}
\begin{tabular*}{\textwidth}{@{\extracolsep{\fill}}F{4.4cm}F{6.6cm}ccc@{}}
\toprule
\textbf{Experiment} & \textbf{What is scored} & \textbf{Evolved Sim} & \textbf{Newton 1.7} & \textbf{MuJoCo 3.14} \\
\midrule
(a) Joint friction (\citealt{bittencourt2010extended}) & Friction in a joint of an industrial robot as its load changes, mean error (\% of full load, $\downarrow$) & \textbf{0.16} & 1.17 & 0.87 \\
\addlinespace[2pt]
(b) Servo friction (\citealt{duclusaud2025extended}) & Angle over time of four servo motors, mean error (mrad, $\downarrow$) & \textbf{7.3} & 20.7 & 18.9 \\
\addlinespace[2pt]
(c) Polymer relaxation (\citealt{mora2025viscoelastic}) & Stiffness of five 3D-printed polymers held at a fixed strain, after the first $1{,}000$\,s, RMSE (\%, $\downarrow$) & \textbf{3.46} & 9.67 & 9.67 \\
\addlinespace[2pt]
(d) Shell buckling (\citealt{abe2026snap}) & Force on a silicone shell pressed until it buckles and then released, scaled RMSE ($\downarrow$) & \textbf{5.1} & 7.5 & 7.9 \\
\addlinespace[2pt]
(e) Inflated pouch (\citealt{simatos2025inflatable}) & Force on a fabric pouch full of air as it is pressed flat, at two air pressures, RMSE (N, $\downarrow$) & \textbf{46.4} & 172.8 & 100.8 \\
\addlinespace[2pt]
(f) Cloth creasing (\citealt{gong2026fabric101}) & Force on paper and cotton pressed again and again, in presses 2 to 5, RMSE (peak force $=1$, $\downarrow$) & \textbf{0.128} & 0.200 & 0.171 \\
\addlinespace[2pt]
(g) Planar pushing (\citealt{yu2016more}) & How far a block turns when pushed off-center, mean of $2{,}000$ pushes on each of $4$ surfaces, MAE (deg, $\downarrow$) & \textbf{2.85} & 21.89 & 22.34 \\
\addlinespace[2pt]
(h) Rigid impacts (\citealt{pfrommer2020contactnets,acosta2022impacts}) & Number of cube throws, of $289$, on which each simulator comes closest to the real motion ($\uparrow$) & \textbf{131} & 89 & 69 \\
\addlinespace[2pt]
(i) Metal springback (\citealt{kut2023springback}) & Bend that $1$ and $2$\,mm aluminum sheets keep after springback, at $8$ punch depths each, RMSE (mm, $\downarrow$) & \textbf{0.23} & 10.39 & \begin{tabular}[t]{@{}c@{}}1.21\\[-2pt]{\scriptsize(MuJoCo 4.0)}\end{tabular} \\
\addlinespace[2pt]
(j) Pressurized shells (\citealt{lazarus2012geometry}) & Scaled stiffness of pressurized shells when pushed in, over $90$ measurements on $4$ shapes, RMSE ($\downarrow$) & \textbf{1.43} & 19.16 & 21.40 \\
\addlinespace[2pt]
(k) Elastomer relaxation (\citealt{roels2025elastomer}) & Drop in stress of $9$ held-out elastomers over a three-hour hold, NRMSE ($\downarrow$) & \textbf{0.219} & 1.422 & 1.488 \\
\addlinespace[2pt]
(l) Oblique rebound (\citealt{gorham2000measurement,kharaz2001oblique,lyashenko2026oblique}) & Spin of a $5$\,mm alumina sphere after it bounces off glass, at $10$ impact angles, RMSE (rad/s, $\downarrow$) & \textbf{17.7} & 65.3 & 72.6 \\
\addlinespace[2pt]
(m) Spinning disk (\citealt{farkas2002frictional,farkas2003frictional}) & Friction force and torque on a disk that slides and spins at once, over $182$ throws, combined RMSE ($\downarrow$) & \textbf{0.058} & 0.202 & 0.185 \\
\addlinespace[2pt]
(n) Flow-rolled sheet (\citealt{schouveiler2006rolling}) & Cone angle of a sheet rolled up by water, at $97$ points digitized by \citet{lamoureux2025simulating}, RMSE (deg, $\downarrow$) & \textbf{9.2} & 47.3 & 22.2 \\
\addlinespace[2pt]
(o) Water-entry cones (\citealt{boom2025tuning}) & Deceleration of rigid and spring-loaded cones as they hit water, in $18$ conditions ($107$ drops), NRMSE ($\downarrow$) & \textbf{0.249} & 0.693 & 0.600 \\
\addlinespace[2pt]
(p) Pneumatic muscles (\citealt{depascali2022grace}) & Force generated by $3$ pleated pneumatic muscles held at a fixed length, in $12$ conditions, RMSE (N, $\downarrow$) & \textbf{2.98} & 11.57 & 6.20 \\
\midrule
Tearing silicone (\citealt{moreno2024soft}) & Stretch at which a pre-cut silicone strip tears, for $6$ strips with held-out cut lengths, mean error (\%, $\downarrow$) & 5.87 & 51.1 & \begin{tabular}[t]{@{}c@{}}\textbf{5.84}\\[-2pt]{\scriptsize(MuJoCo 4.0)}\end{tabular} \\
\addlinespace[2pt]
Rope dragged by a robot (\citealt{zhang2025pgnd}) & Position of points on a rope $3.1$\,s into a clip, mean error across $40$ test clips (mm, $\downarrow$) & 41.7 & \textbf{38.6} & 42.0 \\
\addlinespace[2pt]
Production fabrics (\citealt{sperl2022yarn}) & Force on $33$ fabrics stretched in $3$ directions, at $15\%$ and $20\%$ stretch after fitting at $10\%$, NRMSE (\%, $\downarrow$) & 15.2 & \textbf{14.8} & 25.8 \\
\addlinespace[2pt]
Spheres on a granular slope (\citealt{fukumoto2026depth}) & Distance that spheres of $4$ materials roll down a bed of glass beads tilted $5^\circ$ to $20^\circ$, across $15$ test cases, mean error (mm, $\downarrow$) & 21.9 & \textbf{14.9} & 38.6 \\
\bottomrule
\end{tabular*}
\end{table*}
\begin{figure}[!tbp]
\centering
\includegraphics[width=\linewidth,height=0.80\textheight,keepaspectratio]{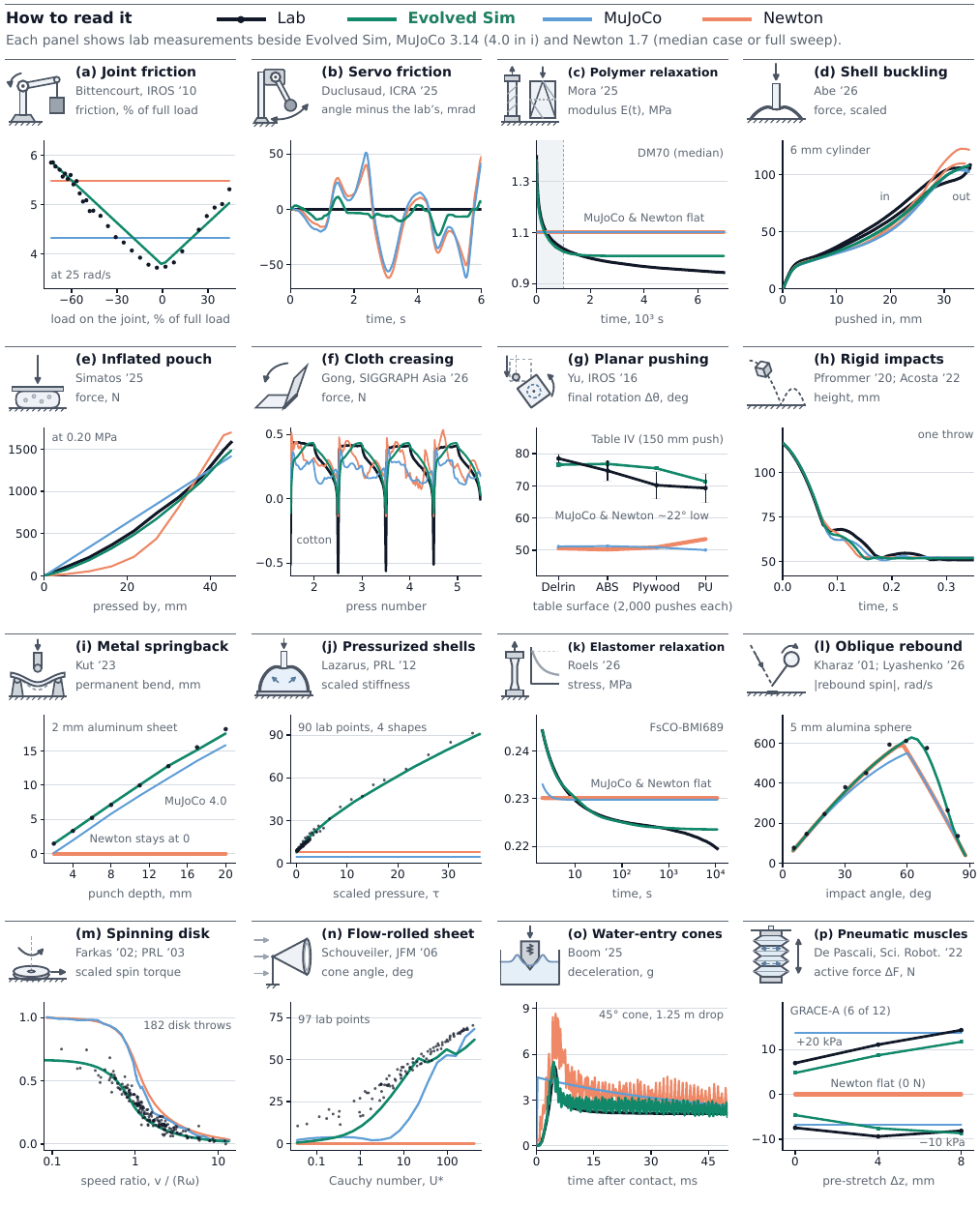}
\caption{\textbf{The curves behind \cref{fig:lab-experiments}: each lab's measurements beside Evolved Sim, MuJoCo~3.14 and Newton~1.7.}
Evolved Sim better captures effects such as load-dependent friction~(a), stress relaxation over hours~(c,\,k), metal plasticity~(i), pressure-dependent stiffness~(j) and pneumatic actuation~(p).
As in \cref{fig:discovered-laws}, this requires changing the functional form of a law, not a constant.}
\label{fig:lab-curves}
\end{figure}
\section{Physics Fidelity on Published Lab Experiments}

\Cref{tab:lab-experiments} gives the $20$ published lab experiments, the $16$ of \cref{fig:lab-experiments} first, with the result of each engine.
The baselines are the engines of Baseline Sim, MuJoCo and MuJoCo Warp~3.14, and Newton~1.7.
In two rows, metal springback~(i) and tearing silicone, MuJoCo~4.0 comes closer to the lab than MuJoCo~3.14, and we report its result.
In every experiment, the three simulators are scored against the same published lab measurements with the same error metric.
Where parameters are fitted, all three are fitted on the same calibration subset, and the error is reported on measurements that no fit used.

\Cref{fig:lab-curves} draws the curves behind the bars of \cref{fig:lab-experiments}, the lab's beside those of the three simulators.

\begin{figure}[!tb]
\centering
\includegraphics[width=\linewidth]{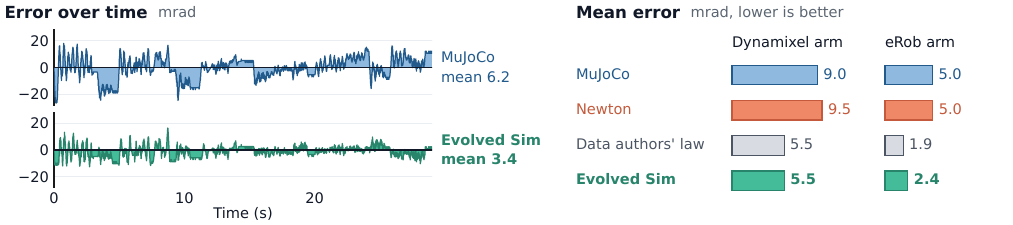}
\caption{\textbf{On two real robot arms, Evolved Sim predicts joint angles more accurately than MuJoCo~3.14 and Newton~1.7} \citep{duclusaud2025extended}. Both arms carry a payload, and the friction in a servo grows with its load, an effect that Evolved Sim better captures (\cref{fig:lab-experiments}b).
Left: the elbow of the Dynamixel arm over its median episode. Right: with all simulators fitted on the same episodes, Evolved Sim cuts the mean error on held-out controller gains by $1.6\times$ to $2.1\times$ over both baselines.
By writing missing laws into the physics engine, agent swarms narrow a sim-to-real gap that fitting parameters alone leaves open.}
\label{fig:servo-arms}
\vspace{-12pt}
\end{figure}

\Cref{fig:servo-arms} adds two real robot arms from the study of \cref{fig:lab-experiments}b \citep{duclusaud2025extended}, on which Evolved Sim also comes closer than MuJoCo and Newton.

\section{Robot Control with World Models as Code}
\label{app:robot-control}

In both settings of \cref{fig:control}, a frontier LLM controls the robot in code, by calling and composing programs for perception, planning and control that agents built.
We call these programs its harness.
The two settings differ in access to the evolved simulator: in the \emph{model-free} setting the harness has none, and in the \emph{model-based} setting, as in trajectory optimization, it may use the simulator itself.

\textbf{Tasks.}
\cref{fig:control} counts $\ctTasks$ training tasks in $\ctScenes$ scenes of the evolved simulator: $\ctHumanoidTasks$ in $\ctHumanoidScenes$ humanoid scenes and $\ctDroidTasks$ in $\ctDroidScenes$ DROID scenes.

\textbf{Frontier LLMs.}
In each setting, \mbox{GPT-6.3}~Astra, Gemini~4 Neon and Claude Opus~5.5 use the same harness and play every task once.
The LLM gets the instruction, the images of the robot's cameras and the readings of its joints, and commands the robot by calling and composing the harness's programs.
It is never told its score or whether the goal is met.

In the \emph{model-free} setting, the LLM and its harness have no access to the evolved simulator: they get the images of the robot's cameras, the readings of its joints and, on the humanoid, those of its inertial sensor.
The harness has the same perception tools as our world-building agents, because both draw on the same codebase.

In the \emph{model-based} setting, the harness is a trajectory-optimization controller that agents wrote, which reads the simulator's state (object poses, shapes and masses), and the LLM may first try a move in an exact copy of the scene.

\textbf{Robotics foundation models.}
The VLAs and WAMs take images, proprioception and the instruction, at their published settings: GR00T~N1.7 \citep{nvidia2025gr00t,nvidia2026gr00tn17} and $\omega$-0 \citep{li2026omega0} on the humanoid, and $\pi_{0.5}$-DROID \citep{pifoundation2025droid} and Cosmos~3 Nano Policy \citep{nvidia2026cosmos3} on DROID.
Each plays every task three times.

\textbf{Scoring.}
A task is solved if its goal has held for its hold time and the run broke none of the task's conditions; for instance, a fall fails the task.
An LLM can also end its run by saying that it is done; the run then goes on for four seconds, with the robot holding still, and its goal must still hold.
The rule and the code that judge a run are the same for every method.
The progress score counts a solved run as $1$ and gives an unsolved one partial credit from $0$ to $1$ for meeting its goal and for progress towards it; a fall or another broken condition scores $0$.
\clearpage
\section{Additional Prediction Examples}
As in \cref{fig:showcase}, Evolved Sim and Cosmos~64B are rolled out open-loop from the same past frames and robot actions.
Each example follows the layout of that figure: it starts from the end of the past video and shows the real future beside both predictions at matched times after it, ending at the final frame of the future.
\par\medskip
\noindent\begin{minipage}{\textwidth}
  \centering
  \captionsetup[figure]{position=below,hypcap=false}
  \includegraphics[width=\textwidth]{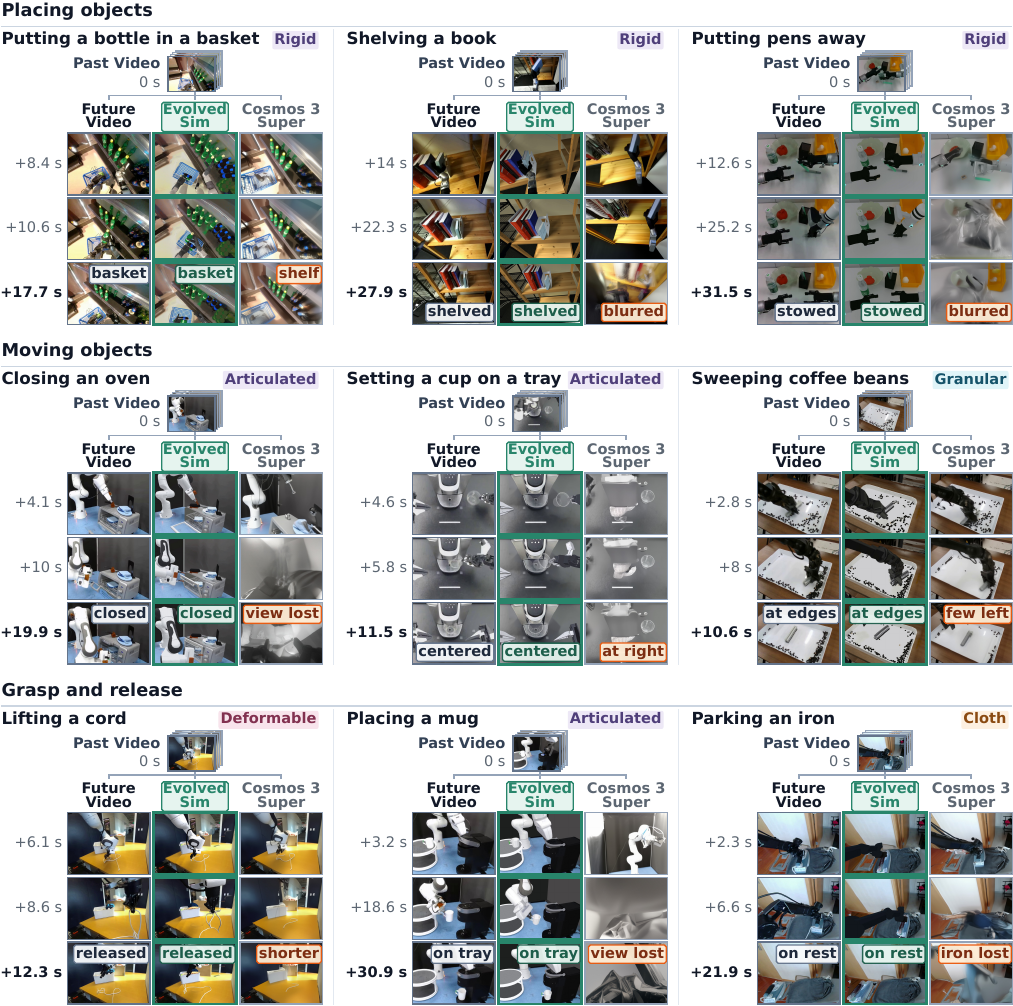}\par
  \captionof{figure}{\textbf{Across rigid, articulated, granular and deformable objects, Evolved Sim ends as the real episode does.} In all nine scenes, its labeled outcome matches the real future, while Cosmos~3 Super's final frame is blurred, out of view or shows a different outcome. One simulator covers all of these kinds of matter, since the agents extended its physics wherever the predictions failed (\cref{fig:phase-shift}).}
  \label{fig:prediction-examples-1}
\end{minipage}\par
\clearpage
\noindent\begin{minipage}{\textwidth}
  \centering
  \captionsetup[figure]{position=below,hypcap=false}
  \includegraphics[width=\textwidth]{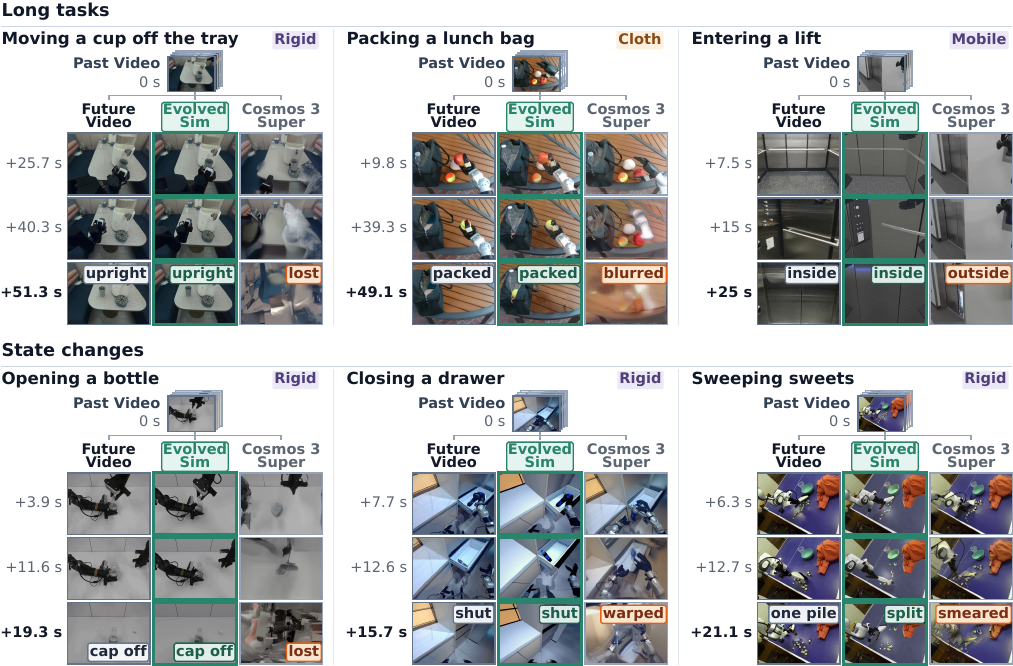}\par
  \captionof{figure}{\textbf{Evolved Sim predicts how the robot changes the state of a scene.} As in the real future, the cup ends upright off the tray, the lunch bag packed, the robot inside the lift, the bottle cap off and the drawer shut. Only the sweets end differently, in two piles instead of one. In a mechanistic world model, each outcome can be traced back through the explicit state to the interaction that caused it.}
  \label{fig:prediction-examples-2}
\end{minipage}\par

\clearpage
\noindent\begin{minipage}{\textwidth}
  \centering
  \captionsetup[figure]{position=below,hypcap=false}
  \includegraphics[width=\textwidth]{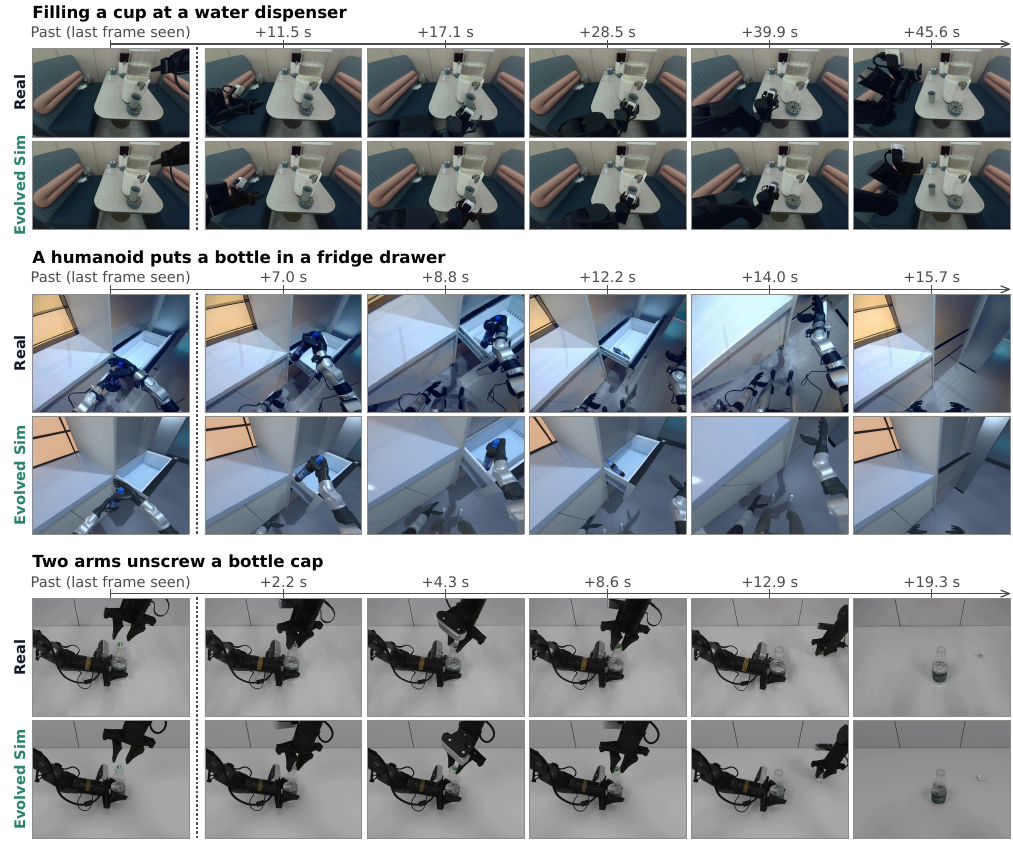}\par
  \captionof{figure}{\textbf{Evolved Sim stays photorealistic and physically faithful through long, contact-rich manipulation.}
  It follows the real future for up to 46\,s as a cup is filled at a water dispenser, a humanoid places a bottle in a fridge drawer, and two arms unscrew a bottle cap.
  Physics and rendering evolve under one next-frame loss, so the simulator learns how a scene looks together with how it moves.}
\end{minipage}\par
\clearpage
\section{Counterfactual Actions}
Evolved Sim carries one explicit 3D state and advances it through physical laws, so it can also roll a scene out under actions that the robot never took.
Research agents show these rollouts, together with novel view synthesis results, to the auditing agents that judge every result (\S\ref{sec:oversight}).
In \cref{fig:counterfactual-release,fig:counterfactual-placement}, Evolved Sim simulates each scene twice from one saved state, under the recorded actions and under a counterfactual action, and shows both from the robot camera and from a novel view.
Only the first column shows the real video, and the novel views and counterfactual actions have none to compare with.
\par\medskip
\noindent\begin{minipage}{\textwidth}
  \centering
  \captionsetup[figure]{position=below,hypcap=false}
  \includegraphics[width=\textwidth,height=0.785\textheight,keepaspectratio]{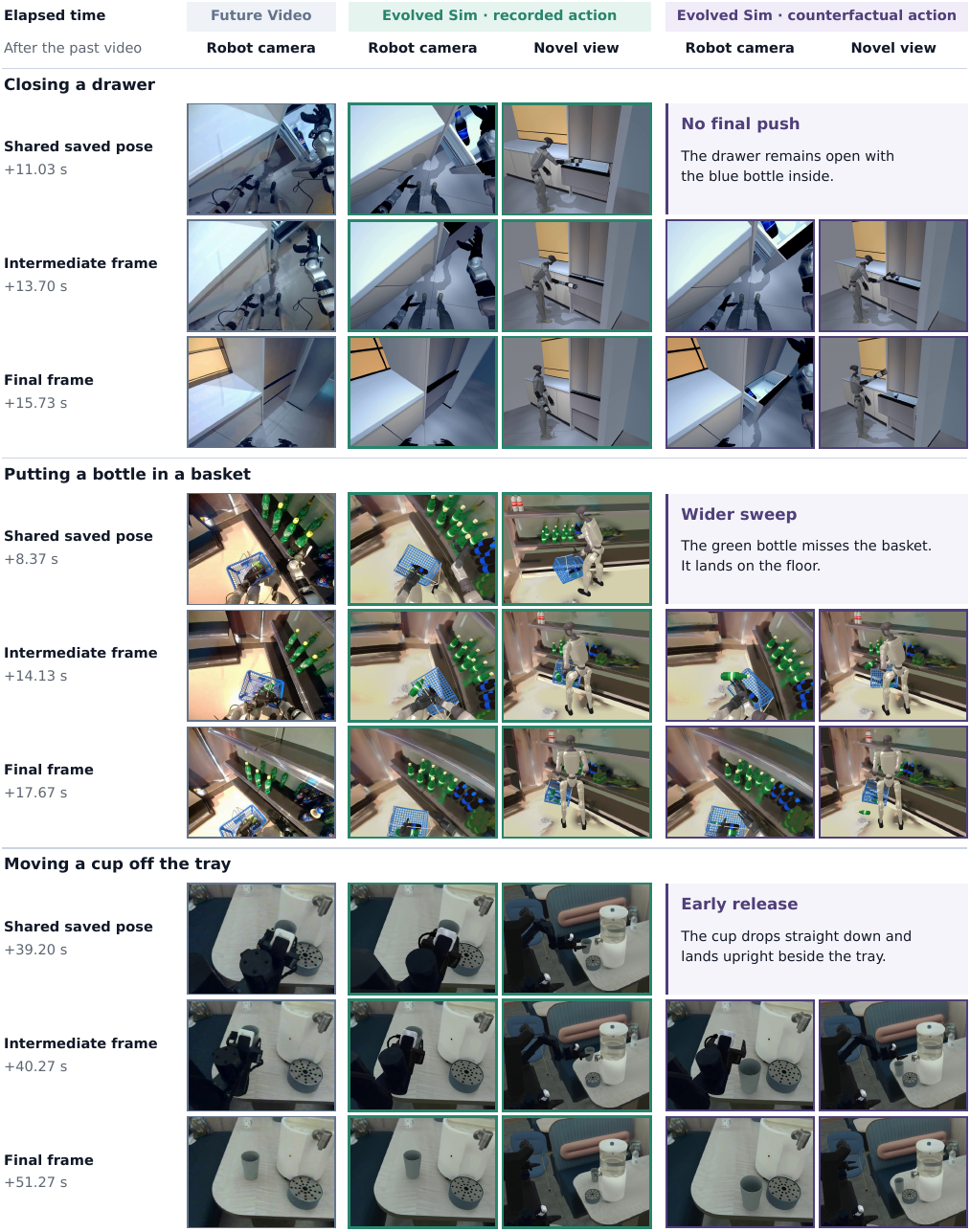}\par
  \captionof{figure}{\textbf{Under actions that the robot never took in the real world, Evolved Sim predicts physically plausible outcomes.} Without the final push, the drawer stays open; a wider sweep sends the bottle past the basket; an early release drops the cup upright beside the tray. From the same state, a different action leads to a different future, which is what makes a simulator a world model.}
  \label{fig:counterfactual-release}
\end{minipage}\par
\clearpage
\noindent\begin{minipage}{\textwidth}
  \centering
  \captionsetup[figure]{position=below,hypcap=false}
  \includegraphics[width=\textwidth,height=0.895\textheight,keepaspectratio]{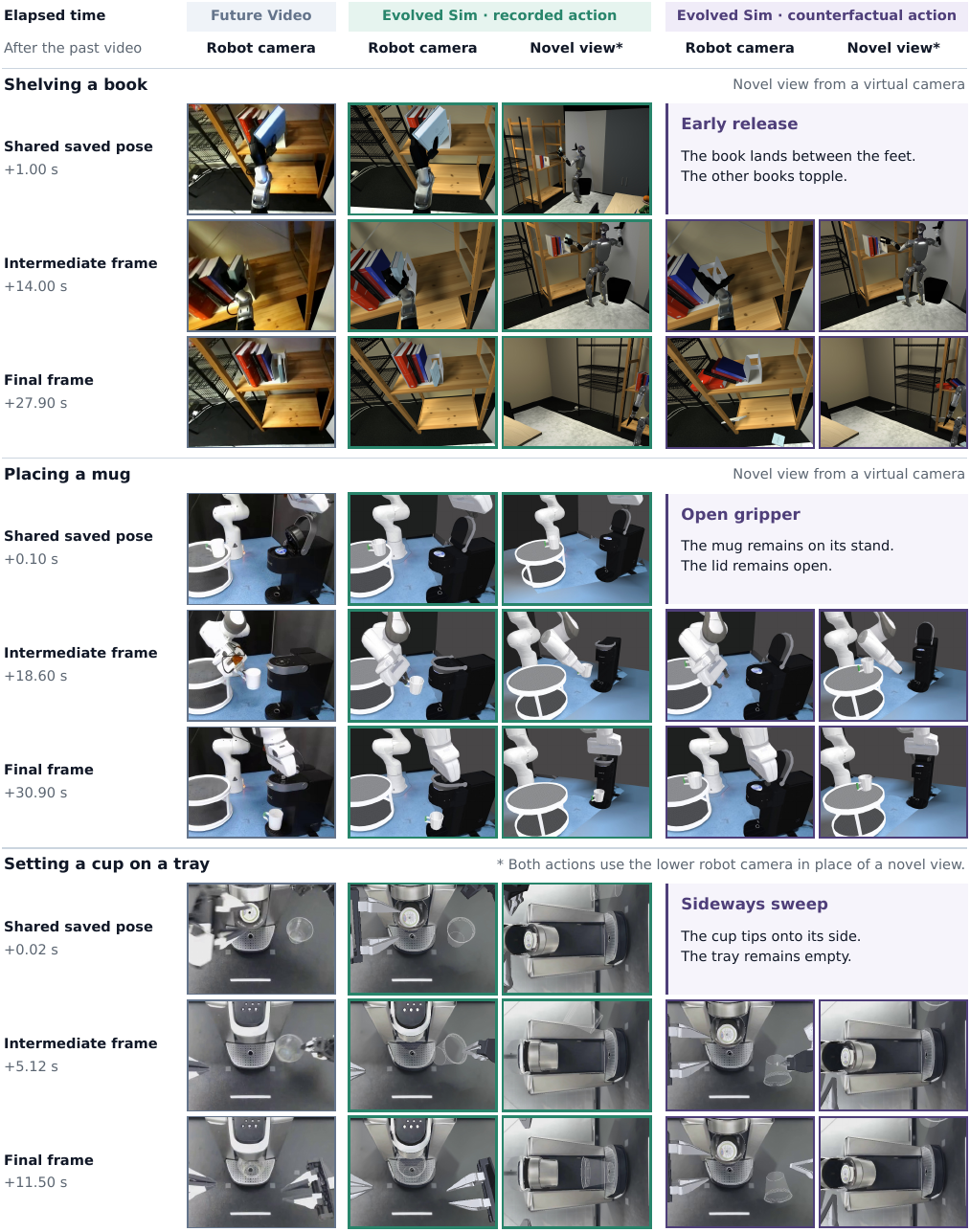}\par
  \captionof{figure}{\textbf{Mechanistic world models get novel view synthesis for free, without having to train for it.} As in \cref{fig:counterfactual-release}, a counterfactual action changes the outcome: the book lands between the robot's feet, the mug stays on its stand, and the cup tips over. The novel views in both figures come from a virtual camera (for the tray, from a second robot camera). Every view, recorded or novel, is a rendering of the same explicit 3D state, so all views are consistent by construction.}
  \label{fig:counterfactual-placement}
\end{minipage}\par


\begin{thebibliography}{165}
\providecommand{\natexlab}[1]{#1}
\providecommand{\url}[1]{\texttt{#1}}
\expandafter\ifx\csname urlstyle\endcsname\relax
  \providecommand{\doi}[1]{doi: #1}\else
  \providecommand{\doi}{doi: \begingroup \urlstyle{rm}\Url}\fi

\bibitem[Abe \& Sano(2026)Abe and Sano]{abe2026snap}
Abe, T. and Sano, T.~G.
\newblock {(Dis)continuous} buckling transition in elastic shell mediated by
  contact.
\newblock \emph{Physical Review Research}, 8:\penalty0 013065, 2026.
\newblock \doi{10.1103/kph8-2zhf}.
\newblock arXiv:2503.20670; Zenodo doi:10.5281/zenodo.18294888.

\bibitem[Abraham et~al.(2015)Abraham, Murtola, Schulz, P{\'a}ll, Smith, Hess,
  and Lindahl]{abraham2015gromacs}
Abraham, M.~J., Murtola, T., Schulz, R., P{\'a}ll, S., Smith, J.~C., Hess, B.,
  and Lindahl, E.
\newblock {GROMACS}: High performance molecular simulations through multi-level
  parallelism from laptops to supercomputers.
\newblock \emph{SoftwareX}, 1--2:\penalty0 19--25, 2015.

\bibitem[Acosta et~al.(2022)Acosta, Yang, and Posa]{acosta2022impacts}
Acosta, B., Yang, W., and Posa, M.
\newblock Validating robotics simulators on real-world impacts.
\newblock \emph{IEEE Robotics and Automation Letters}, 7\penalty0 (3):\penalty0
  6471--6478, 2022.
\newblock \doi{10.1109/LRA.2022.3174367}.

\bibitem[Akinci et~al.(2012)Akinci, Ihmsen, Akinci, Solenthaler, and
  Teschner]{akinci2012versatile}
Akinci, N., Ihmsen, M., Akinci, G., Solenthaler, B., and Teschner, M.
\newblock Versatile rigid-fluid coupling for incompressible {SPH}.
\newblock \emph{ACM Transactions on Graphics}, 31\penalty0 (4):\penalty0 1--8,
  2012.
\newblock \doi{10.1145/2185520.2185558}.

\bibitem[Ball et~al.(2025)Ball, Bauer, Belletti, Brownfield, Ephrat, Fruchter,
  Gupta, Holsheimer, Holynski, Hron, Kaplanis, Limont, McGill, Oliveira,
  Parker-Holder, Perbet, Scully, Shar, Spencer, Tov, Villegas, Wang, Yung,
  Baetu, Berbel, Bridson, Bruce, Buttimore, Chakera, Chandra, Collins, Cullum,
  Damoc, Dasagi, Gazeau, Gbadamosi, Han, Hirst, Kachra, Kerley, Kjems,
  Knoepfel, Koriakin, Lo, Lu, Mehring, Moufarek, Nandwani, Oliveira, Pardo,
  Park, Pierson, Poole, Ran, Salimans, Sanchez, Saprykin, Shen, Sidhwani,
  Smith, Stanton, Tomlinson, Vijaykumar, Wang, Wingfield, Wong, Xu, Yew, Young,
  Zubov, Eck, Erhan, Kavukcuoglu, Hassabis, Ghahramani, Hadsell, van~den Oord,
  Mosseri, Bolton, Singh, and Rockt{\"a}schel]{ball2025genie3}
Ball, P.~J., Bauer, J., Belletti, F., Brownfield, B., Ephrat, A., Fruchter, S.,
  Gupta, A., Holsheimer, K., Holynski, A., Hron, J., Kaplanis, C., Limont, M.,
  McGill, M., Oliveira, Y., Parker-Holder, J., Perbet, F., Scully, G., Shar,
  J., Spencer, S., Tov, O., Villegas, R., Wang, E., Yung, J., Baetu, C.,
  Berbel, J., Bridson, D., Bruce, J., Buttimore, G., Chakera, S., Chandra, B.,
  Collins, P., Cullum, A., Damoc, B., Dasagi, V., Gazeau, M., Gbadamosi, C.,
  Han, W., Hirst, E., Kachra, A., Kerley, L., Kjems, K., Knoepfel, E.,
  Koriakin, V., Lo, J., Lu, C., Mehring, Z., Moufarek, A., Nandwani, H.,
  Oliveira, V., Pardo, F., Park, J., Pierson, A., Poole, B., Ran, H., Salimans,
  T., Sanchez, M., Saprykin, I., Shen, A., Sidhwani, S., Smith, D., Stanton,
  J., Tomlinson, H., Vijaykumar, D., Wang, L., Wingfield, P., Wong, N., Xu, K.,
  Yew, C., Young, N., Zubov, V., Eck, D., Erhan, D., Kavukcuoglu, K., Hassabis,
  D., Ghahramani, Z., Hadsell, R., van~den Oord, A., Mosseri, I., Bolton, A.,
  Singh, S., and Rockt{\"a}schel, T.
\newblock {Genie} 3: A new frontier for world models.
\newblock
  \url{https://deepmind.google/blog/genie-3-a-new-frontier-for-world-models/},
  2025.

\bibitem[Baraff \& Witkin(1998)Baraff and Witkin]{baraff1998large}
Baraff, D. and Witkin, A.
\newblock Large steps in cloth simulation.
\newblock In \emph{Proceedings of SIGGRAPH 98, Computer Graphics Proceedings,
  Annual Conference Series}, pp.\  43--54, 1998.
\newblock \doi{10.1145/280814.280821}.

\bibitem[Belkhale et~al.(2023)Belkhale, Cui, and Sadigh]{belkhale2023hydra}
Belkhale, S., Cui, Y., and Sadigh, D.
\newblock {HYDRA}: Hybrid robot actions for imitation learning.
\newblock In \emph{Conference on Robot Learning (CoRL)}, pp.\  2113--2133,
  2023.

\bibitem[Bengio et~al.(2003)Bengio, Ducharme, Vincent, and
  Jauvin]{bengio2003neural}
Bengio, Y., Ducharme, R., Vincent, P., and Jauvin, C.
\newblock A neural probabilistic language model.
\newblock \emph{Journal of Machine Learning Research}, 3:\penalty0 1137--1155,
  2003.

\bibitem[Bittencourt et~al.(2010)Bittencourt, Wernholt, Sander-Tavallaey, and
  Brog{\aa}rdh]{bittencourt2010extended}
Bittencourt, A.~C., Wernholt, E., Sander-Tavallaey, S., and Brog{\aa}rdh, T.
\newblock An extended friction model to capture load and temperature effects in
  robot joints.
\newblock In \emph{IEEE/RSJ International Conference on Intelligent Robots and
  Systems (IROS)}, pp.\  6161--6167, 2010.
\newblock \doi{10.1109/IROS.2010.5650358}.

\bibitem[Black et~al.(2025{\natexlab{a}})Black, Brown, Darpinian, Dhabalia,
  Driess, Esmail, Equi, Finn, Fusai, Galliker, Ghosh, Groom, Hausman, Ichter,
  Jakubczak, Jones, Ke, LeBlanc, Levine, Li-Bell, Mothukuri, Nair, Pertsch,
  Ren, Shi, Smith, Springenberg, Stachowicz, Tanner, Vuong, Walke, Walling,
  Wang, Yu, and Zhilinsky]{black2025pi05}
Black, K., Brown, N., Darpinian, J., Dhabalia, K., Driess, D., Esmail, A.,
  Equi, M.~R., Finn, C., Fusai, N., Galliker, M.~Y., Ghosh, D., Groom, L.,
  Hausman, K., Ichter, B., Jakubczak, S., Jones, T., Ke, L., LeBlanc, D.,
  Levine, S., Li-Bell, A., Mothukuri, M., Nair, S., Pertsch, K., Ren, A.~Z.,
  Shi, L.~X., Smith, L., Springenberg, J.~T., Stachowicz, K., Tanner, J.,
  Vuong, Q., Walke, H., Walling, A., Wang, H., Yu, L., and Zhilinsky, U.
\newblock {$\pi_{0.5}$}: a vision-language-action model with open-world
  generalization.
\newblock In \emph{Conference on Robot Learning (CoRL)}, pp.\  17--40,
  2025{\natexlab{a}}.

\bibitem[Black et~al.(2025{\natexlab{b}})Black, Brown, Driess, Esmail, Equi,
  Finn, Fusai, Groom, Hausman, Ichter, Jakubczak, Jones, Ke, Levine, Li-Bell,
  Mothukuri, Nair, Pertsch, Shi, Smith, Tanner, Vuong, Walling, Wang, and
  Zhilinsky]{black2025pi0}
Black, K., Brown, N., Driess, D., Esmail, A., Equi, M.~R., Finn, C., Fusai, N.,
  Groom, L., Hausman, K., Ichter, B., Jakubczak, S., Jones, T., Ke, L., Levine,
  S., Li-Bell, A., Mothukuri, M., Nair, S., Pertsch, K., Shi, L.~X., Smith, L.,
  Tanner, J., Vuong, Q., Walling, A., Wang, H., and Zhilinsky, U.
\newblock {$\pi_0$}: A vision-language-action flow model for general robot
  control.
\newblock In \emph{Robotics: Science and Systems (RSS)}, 2025{\natexlab{b}}.

\bibitem[Boiko et~al.(2023)Boiko, MacKnight, Kline, and
  Gomes]{boiko2023coscientist}
Boiko, D.~A., MacKnight, R., Kline, B., and Gomes, G.
\newblock Autonomous chemical research with large language models.
\newblock \emph{Nature}, 624\penalty0 (7992):\penalty0 570--578, 2023.
\newblock \doi{10.1038/s41586-023-06792-0}.

\bibitem[Boom et~al.(2025)Boom, Truscott, Fish, and Habtour]{boom2025tuning}
Boom, B., Truscott, T., Fish, F.~E., and Habtour, E.
\newblock Tuning body shape and stiffness to reduce water slamming forces.
\newblock \emph{Ocean Engineering}, 339:\penalty0 121655, 2025.
\newblock \doi{10.1016/j.oceaneng.2025.121655}.

\bibitem[Bran et~al.(2024)Bran, Cox, Schilter, Baldassari, White, and
  Schwaller]{bran2024chemcrow}
Bran, A.~M., Cox, S., Schilter, O., Baldassari, C., White, A.~D., and
  Schwaller, P.
\newblock Augmenting large language models with chemistry tools.
\newblock \emph{Nature Machine Intelligence}, 6\penalty0 (5):\penalty0
  525--535, 2024.
\newblock \doi{10.1038/s42256-024-00832-8}.

\bibitem[Brooks et~al.(2024)Brooks, Peebles, Holmes, DePue, Guo, Jing, Schnurr,
  Taylor, Luhman, Luhman, Ng, Wang, and Ramesh]{brooks2024video}
Brooks, T., Peebles, B., Holmes, C., DePue, W., Guo, Y., Jing, L., Schnurr, D.,
  Taylor, J., Luhman, T., Luhman, E., Ng, C., Wang, R., and Ramesh, A.
\newblock Video generation models as world simulators.
\newblock
  \url{https://openai.com/index/video-generation-models-as-world-simulators/},
  2024.

\bibitem[Brown et~al.(2020)Brown, Mann, Ryder, Subbiah, Kaplan, Dhariwal,
  Neelakantan, Shyam, Sastry, Askell, Agarwal, Herbert-Voss, Krueger, Henighan,
  Child, Ramesh, Ziegler, Wu, Winter, Hesse, Chen, Sigler, Litwin, Gray, Chess,
  Clark, Berner, McCandlish, Radford, Sutskever, and Amodei]{brown2020gpt3}
Brown, T.~B., Mann, B., Ryder, N., Subbiah, M., Kaplan, J., Dhariwal, P.,
  Neelakantan, A., Shyam, P., Sastry, G., Askell, A., Agarwal, S.,
  Herbert-Voss, A., Krueger, G., Henighan, T., Child, R., Ramesh, A., Ziegler,
  D.~M., Wu, J., Winter, C., Hesse, C., Chen, M., Sigler, E., Litwin, M., Gray,
  S., Chess, B., Clark, J., Berner, C., McCandlish, S., Radford, A., Sutskever,
  I., and Amodei, D.
\newblock Language models are few-shot learners.
\newblock In \emph{Advances in Neural Information Processing Systems
  (NeurIPS)}, volume~33, pp.\  1877--1901, 2020.

\bibitem[Bruce et~al.(2024)Bruce, Dennis, Edwards, Parker-Holder, Shi, Hughes,
  Lai, Mavalankar, Steigerwald, Apps, Aytar, Bechtle, Behbahani, Chan, Heess,
  Gonzalez, Osindero, Ozair, Reed, Zhang, Zolna, Clune, de~Freitas, Singh, and
  Rockt{\"a}schel]{bruce2024genie}
Bruce, J., Dennis, M.~D., Edwards, A., Parker-Holder, J., Shi, Y., Hughes, E.,
  Lai, M., Mavalankar, A., Steigerwald, R., Apps, C., Aytar, Y., Bechtle, S.
  M.~E., Behbahani, F., Chan, S. C.~Y., Heess, N., Gonzalez, L., Osindero, S.,
  Ozair, S., Reed, S., Zhang, J., Zolna, K., Clune, J., de~Freitas, N., Singh,
  S., and Rockt{\"a}schel, T.
\newblock {Genie}: Generative interactive environments.
\newblock In \emph{International Conference on Machine Learning (ICML)}, pp.\
  4603--4623, 2024.

\bibitem[Brunton et~al.(2016)Brunton, Proctor, and Kutz]{brunton2016sindy}
Brunton, S.~L., Proctor, J.~L., and Kutz, J.~N.
\newblock Discovering governing equations from data by sparse identification of
  nonlinear dynamical systems.
\newblock \emph{Proceedings of the National Academy of Sciences}, 113\penalty0
  (15):\penalty0 3932--3937, 2016.
\newblock \doi{10.1073/pnas.1517384113}.

\bibitem[Cadene et~al.(2026)Cadene, Alibert, Capuano, Aractingi, Zouitine,
  Kooijmans, Choghari, Russi, Pascal, Palma, Shukor, Moss, Soare, Aubakirova,
  Lhoest, Gallou{\'e}dec, and Wolf]{cadene2026lerobot}
Cadene, R., Alibert, S., Capuano, F., Aractingi, M., Zouitine, A., Kooijmans,
  P., Choghari, J., Russi, M., Pascal, C., Palma, S., Shukor, M., Moss, J.,
  Soare, A., Aubakirova, D., Lhoest, Q., Gallou{\'e}dec, Q., and Wolf, T.
\newblock {LeRobot}: An open-source library for end-to-end robot learning.
\newblock In \emph{International Conference on Learning Representations
  (ICLR)}, 2026.

\bibitem[Camacho \& Ortiz(1996)Camacho and Ortiz]{camacho1996impact}
Camacho, G.~T. and Ortiz, M.
\newblock Computational modelling of impact damage in brittle materials.
\newblock \emph{International Journal of Solids and Structures}, 33\penalty0
  (20--22):\penalty0 2899--2938, 1996.

\bibitem[Carlini(2026)]{carlini2026compiler}
Carlini, N.
\newblock Building a {C} compiler with a team of parallel {Claudes}.
\newblock \url{https://www.anthropic.com/research/building-c-compiler}, 2026.

\bibitem[Chen et~al.(2024)Chen, Liu, Yang, and Yuksel]{chen2024vbd}
Chen, A.~H., Liu, Z., Yang, Y., and Yuksel, C.
\newblock Vertex block descent.
\newblock \emph{ACM Transactions on Graphics}, 43\penalty0 (4):\penalty0 1--16,
  2024.

\bibitem[Chen et~al.(2026{\natexlab{a}})Chen, Hsu, Ayman, and
  Macklin]{chen2026divide}
Chen, A.~H., Hsu, J., Ayman, Y., and Macklin, M.
\newblock Divide and truncate: A penetration and inversion free framework for
  coupled multi-physics system.
\newblock In \emph{ACM SIGGRAPH 2026 Conference Papers}, pp.\  1--10,
  2026{\natexlab{a}}.

\bibitem[Chen et~al.(2026{\natexlab{b}})Chen, Xia, Peng, Zhang, Jing, Ma, Qian,
  Cheng, Jiao, Zhou, Qu, Ye, Zhang, Wang, Zeng, Chen, Yang, Zeng, Luo, Wang,
  Liu, Yuille, Shi, Zheng, Li, Jiang, and Chen]{chen2026agenticreal2sim}
Chen, G., Xia, Q., Peng, J., Zhang, H., Jing, P., Ma, B., Qian, J., Cheng, Y.,
  Jiao, Z., Zhou, B., Qu, Y., Ye, L., Zhang, K., Wang, K., Zeng, W., Chen, Y.,
  Yang, P., Zeng, Z., Luo, S., Wang, H., Liu, C., Yuille, A., Shi, F., Zheng,
  C., Li, Y., Jiang, C., and Chen, P.~Y.
\newblock Agentic {Real2Sim}: Physics-based world modeling with vision-language
  agents.
\newblock \emph{arXiv preprint arXiv:2607.19190}, 2026{\natexlab{b}}.

\bibitem[Chen et~al.(2021{\natexlab{a}})Chen, Tworek, Jun, Yuan,
  de~Oliveira~Pinto, Kaplan, Edwards, Burda, Joseph, Brockman, Ray, Puri,
  Krueger, Petrov, Khlaaf, Sastry, Mishkin, Chan, Gray, Ryder, Pavlov, Power,
  Kaiser, Bavarian, Winter, Tillet, Such, Cummings, Plappert, Chantzis, Barnes,
  Herbert-Voss, Guss, Nichol, Paino, Tezak, Tang, Babuschkin, Balaji, Jain,
  Saunders, Hesse, Carr, Leike, Achiam, Misra, Morikawa, Radford, Knight,
  Brundage, Murati, Mayer, Welinder, McGrew, Amodei, McCandlish, Sutskever, and
  Zaremba]{chen2021codex}
Chen, M., Tworek, J., Jun, H., Yuan, Q., de~Oliveira~Pinto, H.~P., Kaplan, J.,
  Edwards, H., Burda, Y., Joseph, N., Brockman, G., Ray, A., Puri, R., Krueger,
  G., Petrov, M., Khlaaf, H., Sastry, G., Mishkin, P., Chan, B., Gray, S.,
  Ryder, N., Pavlov, M., Power, A., Kaiser, {\L}., Bavarian, M., Winter, C.,
  Tillet, P., Such, F.~P., Cummings, D., Plappert, M., Chantzis, F., Barnes,
  E., Herbert-Voss, A., Guss, W.~H., Nichol, A., Paino, A., Tezak, N., Tang,
  J., Babuschkin, I., Balaji, S., Jain, S., Saunders, W., Hesse, C., Carr,
  A.~N., Leike, J., Achiam, J., Misra, V., Morikawa, E., Radford, A., Knight,
  M., Brundage, M., Murati, M., Mayer, K., Welinder, P., McGrew, B., Amodei,
  D., McCandlish, S., Sutskever, I., and Zaremba, W.
\newblock Evaluating large language models trained on code.
\newblock \emph{arXiv preprint arXiv:2107.03374}, 2021{\natexlab{a}}.

\bibitem[Chen et~al.(2021{\natexlab{b}})Chen, Chen, Kaufman, Skouras, and
  Vouga]{chen2021wrinkling}
Chen, Z., Chen, H.-Y., Kaufman, D.~M., Skouras, M., and Vouga, E.
\newblock Fine wrinkling on coarsely meshed thin shells.
\newblock \emph{ACM Transactions on Graphics}, 40\penalty0 (5):\penalty0 1--32,
  2021{\natexlab{b}}.

\bibitem[Cui et~al.(2026)Cui, Wu, Li, Yang, Li, Wang, Bai, Ban, and
  Hsieh]{cui2025selfforcingpp}
Cui, J., Wu, J., Li, M., Yang, T., Li, X., Wang, R., Bai, A., Ban, Y., and
  Hsieh, C.-J.
\newblock {Self-Forcing++}: Towards minute-scale high-quality video generation.
\newblock In \emph{International Conference on Learning Representations
  (ICLR)}, 2026.

\bibitem[{de Jong} et~al.(1986){de Jong}, Snaith, and
  Michie]{dejong1986compression}
{de Jong}, S., Snaith, J.~W., and Michie, N.~A.
\newblock A mechanical model for the lateral compression of woven fabrics.
\newblock \emph{Textile Research Journal}, 56\penalty0 (12):\penalty0 759--767,
  1986.

\bibitem[De~Pascali et~al.(2022)De~Pascali, Naselli, Palagi, Scharff, and
  Mazzolai]{depascali2022grace}
De~Pascali, C., Naselli, G.~A., Palagi, S., Scharff, R. B.~N., and Mazzolai, B.
\newblock {3D}-printed biomimetic artificial muscles using soft actuators that
  contract and elongate.
\newblock \emph{Science Robotics}, 7\penalty0 (68):\penalty0 eabn4155, 2022.
\newblock \doi{10.1126/scirobotics.abn4155}.

\bibitem[Dharmadasa et~al.(2020)Dharmadasa, McCallum, Mierunalan, Dassanayake,
  Mallikarachchi, and {L{\'o}pez Jim{\'e}nez}]{dharmadasa2020formation}
Dharmadasa, B.~Y., McCallum, M.~W., Mierunalan, S., Dassanayake, S.~P.,
  Mallikarachchi, C. H. M.~Y., and {L{\'o}pez Jim{\'e}nez}, F.
\newblock Formation of plastic creases in thin polyimide films.
\newblock \emph{Journal of Applied Mechanics}, 87\penalty0 (5):\penalty0
  051009, 2020.
\newblock \doi{10.1115/1.4046002}.

\bibitem[{DONG3344}(2026)]{dong2026fourinone}
{DONG3344}.
\newblock {4in1}: {Unitree G1} teleoperation datasets.
\newblock \url{https://huggingface.co/datasets/DONG3344/4in1}, 2026.
\newblock Hugging Face dataset.

\bibitem[Duclusaud et~al.(2025)Duclusaud, Passault, Padois, and
  Ly]{duclusaud2025extended}
Duclusaud, M., Passault, G., Padois, V., and Ly, O.
\newblock Extended friction models for the physics simulation of servo
  actuators.
\newblock In \emph{IEEE International Conference on Robotics and Automation
  (ICRA)}, pp.\  12091--12097, 2025.
\newblock \doi{10.1109/ICRA55743.2025.11128640}.

\bibitem[Dunatunga \& Kamrin(2015)Dunatunga and Kamrin]{dunatunga2015mpm}
Dunatunga, S. and Kamrin, K.
\newblock Continuum modelling and simulation of granular flows through their
  many phases.
\newblock \emph{Journal of Fluid Mechanics}, 779:\penalty0 483--513, 2015.
\newblock \doi{10.1017/jfm.2015.383}.

\bibitem[Economon et~al.(2016)Economon, Palacios, Copeland, Lukaczyk, and
  Alonso]{economon2016su2}
Economon, T.~D., Palacios, F., Copeland, S.~R., Lukaczyk, T.~W., and Alonso,
  J.~J.
\newblock {SU2}: An open-source suite for multiphysics simulation and design.
\newblock \emph{AIAA Journal}, 54\penalty0 (3):\penalty0 828--846, 2016.

\bibitem[Ellis et~al.(2021)Ellis, Wong, Nye, Sabl{\'e}-Meyer, Morales, Hewitt,
  Cary, Solar-Lezama, and Tenenbaum]{ellis2021dreamcoder}
Ellis, K., Wong, L., Nye, M., Sabl{\'e}-Meyer, M., Morales, L., Hewitt, L.,
  Cary, L., Solar-Lezama, A., and Tenenbaum, J.~B.
\newblock {DreamCoder}: Bootstrapping inductive program synthesis with
  wake-sleep library learning.
\newblock In \emph{Proceedings of the 42nd ACM SIGPLAN International Conference
  on Programming Language Design and Implementation}, pp.\  835--850, 2021.
\newblock \doi{10.1145/3453483.3454080}.

\bibitem[Fang et~al.(2024)Fang, Fang, Tang, Liu, Wang, Wang, Zhu, and
  Lu]{fang2024rh20t}
Fang, H.-S., Fang, H., Tang, Z., Liu, J., Wang, C., Wang, J., Zhu, H., and Lu,
  C.
\newblock {RH20T}: A comprehensive robotic dataset for learning diverse skills
  in one-shot.
\newblock In \emph{IEEE International Conference on Robotics and Automation
  (ICRA)}, pp.\  653--660, 2024.

\bibitem[Farkas et~al.(2002)Farkas, Bartels, Unger, and
  Wolf]{farkas2002frictional}
Farkas, Z., Bartels, G., Unger, T., and Wolf, D.~E.
\newblock Frictional coupling between sliding and spinning motion.
\newblock \emph{arXiv preprint arXiv:physics/0210024v1}, 2002.

\bibitem[Farkas et~al.(2003)Farkas, Bartels, Unger, and
  Wolf]{farkas2003frictional}
Farkas, Z., Bartels, G., Unger, T., and Wolf, D.~E.
\newblock Frictional coupling between sliding and spinning motion.
\newblock \emph{Physical Review Letters}, 90:\penalty0 248302, 2003.
\newblock \doi{10.1103/PhysRevLett.90.248302}.

\bibitem[Finn et~al.(2016)Finn, Goodfellow, and Levine]{finn2016video}
Finn, C., Goodfellow, I., and Levine, S.
\newblock Unsupervised learning for physical interaction through video
  prediction.
\newblock In \emph{Advances in Neural Information Processing Systems
  (NeurIPS)}, volume~29, 2016.

\bibitem[Fu et~al.(2024)Fu, Zhao, and Finn]{fu2024mobilealoha}
Fu, Z., Zhao, T.~Z., and Finn, C.
\newblock Mobile {ALOHA}: Learning bimanual mobile manipulation using low-cost
  whole-body teleoperation.
\newblock In \emph{Conference on Robot Learning (CoRL)}, pp.\  4066--4083,
  2024.

\bibitem[Fukumoto et~al.(2026)Fukumoto, Ebata, Sharma, and
  Katsuragi]{fukumoto2026depth}
Fukumoto, T., Ebata, H., Sharma, I., and Katsuragi, H.
\newblock Depth and slip ratio dependencies of friction for a sphere rolling on
  a granular slope.
\newblock \emph{Physica Scripta}, 101\penalty0 (14):\penalty0 145922, 2026.
\newblock \doi{10.1088/1402-4896/ae57af}.

\bibitem[Gingold et~al.(2004)Gingold, Secord, Han, Grinspun, and
  Zorin]{gingold2004discrete}
Gingold, Y., Secord, A., Han, J.~Y., Grinspun, E., and Zorin, D.
\newblock A discrete model for inelastic deformation of thin shells.
\newblock Technical report, Courant Institute of Mathematical Sciences, New
  York University, August 2004.

\bibitem[Gong et~al.(2026)Gong, Mao, Yang, Lu, Wang, and
  Komura]{gong2026fabric101}
Gong, D., Mao, N., Yang, X., Lu, X., Wang, H., and Komura, T.
\newblock Learnable persistent wrinkle formation in cloth simulation.
\newblock In \emph{{SIGGRAPH} Asia 2026 Conference Papers}, pp.\  1--11, 2026.
\newblock arXiv:2609.13707; Fabric-101 dataset.

\bibitem[{Google DeepMind} \& {NVIDIA}(2025){Google DeepMind} and
  {NVIDIA}]{mujocowarp2025}
{Google DeepMind} and {NVIDIA}.
\newblock {MuJoCo Warp}: {GPU}-optimized version of the {MuJoCo} physics
  simulator.
\newblock \url{https://github.com/google-deepmind/mujoco_warp}, 2025.

\bibitem[Gorham \& Kharaz(2000)Gorham and Kharaz]{gorham2000measurement}
Gorham, D.~A. and Kharaz, A.~H.
\newblock The measurement of particle rebound characteristics.
\newblock \emph{Powder Technology}, 112\penalty0 (3):\penalty0 193--202, 2000.

\bibitem[Gottweis et~al.(2026)Gottweis, Weng, Daryin, Tu, Sirkovic, Myaskovsky,
  Glowaty, Weissenberger, Orlandi, Popovici, Palepu, Rong, Tanno, Saab, Zhang,
  Blum, Carroll, Kulkarni, Toma{\v{s}}ev, Zverinski, Rendulic, Vedadi, Hasler,
  Rimanic, Boia, Budiselic, Feinstein, Bellaiche, Sheffer, Freyberg, Ratcliff,
  Bertolli, Chou, Hassidim, Gokturk, Vahdat, Guan, Dhillon, Vaishnav, Lee,
  Costa, Penad{\'e}s, Peltz, Matias, Manyika, Hassabis, Xu, Kohli, Pawlosky,
  Karthikesalingam, and Natarajan]{gottweis2026aicoscientist}
Gottweis, J., Weng, W.-H., Daryin, A., Tu, T., Sirkovic, P., Myaskovsky, A.,
  Glowaty, G., Weissenberger, F., Orlandi, A., Popovici, D., Palepu, A., Rong,
  K., Tanno, R., Saab, K., Zhang, F., Blum, J., Carroll, A., Kulkarni, K.,
  Toma{\v{s}}ev, N., Zverinski, D., Rendulic, I., Vedadi, E., Hasler, F.,
  Rimanic, L., Boia, M., Budiselic, I., Feinstein, B., Bellaiche, M., Sheffer,
  T., Freyberg, J., Ratcliff, J., Bertolli, O., Chou, K., Hassidim, A.,
  Gokturk, B., Vahdat, A., Guan, Y., Dhillon, V., Vaishnav, E.~D., Lee, B.,
  Costa, T. R.~D., Penad{\'e}s, J.~R., Peltz, G., Matias, Y., Manyika, J.,
  Hassabis, D., Xu, Y., Kohli, P., Pawlosky, A., Karthikesalingam, A., and
  Natarajan, V.
\newblock Accelerating scientific discovery with {Co-Scientist}.
\newblock \emph{Nature}, 655\penalty0 (8122):\penalty0 487--496, 2026.
\newblock \doi{10.1038/s41586-026-10644-y}.

\bibitem[Goyal et~al.(1991)Goyal, Ruina, and Papadopoulos]{goyal1991planar}
Goyal, S., Ruina, A., and Papadopoulos, J.
\newblock Planar sliding with dry friction {P}art 1. {L}imit surface and moment
  function.
\newblock \emph{Wear}, 143\penalty0 (2):\penalty0 307--330, 1991.
\newblock \doi{10.1016/0043-1648(91)90104-3}.

\bibitem[Gu et~al.(2026)Gu, Chen, Cao, Shen, Sui, Zheng, Xiao, Lu, Xu, Shi,
  Shi, Zhang, Zhan, Tomizuka, and Wu]{gu2026real2worlds2real}
Gu, J., Chen, J., Cao, X., Shen, Y., Sui, H., Zheng, S., Xiao, X., Lu, H., Xu,
  F., Shi, L., Shi, D., Zhang, R., Zhan, W., Tomizuka, M., and Wu, R.
\newblock {Real2Worlds2Real}: Scaling self-improving agentic {Real2Sim2Real}
  for robot manipulation.
\newblock \emph{arXiv preprint arXiv:2611.31098}, 2026.

\bibitem[Guo et~al.(2025{\natexlab{a}})Guo, Yang, Zhang, Song, Wang, Zhu, Xu,
  Zhang, Ma, Bi, et~al.]{guo2025deepseekr1}
Guo, D., Yang, D., Zhang, H., Song, J., Wang, P., Zhu, Q., Xu, R., Zhang, R.,
  Ma, S., Bi, X., et~al.
\newblock {DeepSeek-R1} incentivizes reasoning in {LLMs} through reinforcement
  learning.
\newblock \emph{Nature}, 645\penalty0 (8081):\penalty0 633--638,
  2025{\natexlab{a}}.
\newblock \doi{10.1038/s41586-025-09422-z}.

\bibitem[Guo et~al.(2006)Guo, Li, Bao, Gu, and Qin]{guo2006meshless}
Guo, X., Li, X., Bao, Y., Gu, X., and Qin, H.
\newblock Meshless thin-shell simulation based on global conformal
  parameterization.
\newblock \emph{IEEE Transactions on Visualization and Computer Graphics},
  12\penalty0 (3):\penalty0 375--385, 2006.

\bibitem[Guo et~al.(2025{\natexlab{b}})Guo, Wu, Xiong, Xu, Zhou, Xu, Xu, Sun,
  Wang, Chen, Ye, Liu, and Wang]{guo2025genesis}
Guo, X., Wu, Z., Xiong, K., Xu, Z., Zhou, L., Xu, G., Xu, S., Sun, H., Wang,
  B., Chen, G., Ye, H., Liu, W., and Wang, X.
\newblock {Genesis}: Multimodal driving scene generation with spatio-temporal
  and cross-modal consistency.
\newblock In \emph{Advances in Neural Information Processing Systems
  (NeurIPS)}, 2025{\natexlab{b}}.

\bibitem[G{\"u}rtler et~al.(2023)G{\"u}rtler, Blaes, Kolev, Widmaier,
  W{\"u}thrich, Bauer, Sch{\"o}lkopf, and Martius]{gurtler2023trifinger}
G{\"u}rtler, N., Blaes, S., Kolev, P., Widmaier, F., W{\"u}thrich, M., Bauer,
  S., Sch{\"o}lkopf, B., and Martius, G.
\newblock Benchmarking offline reinforcement learning on real-robot hardware.
\newblock In \emph{International Conference on Learning Representations
  (ICLR)}, 2023.

\bibitem[Ha \& Schmidhuber(2018)Ha and Schmidhuber]{ha2018worldmodels}
Ha, D. and Schmidhuber, J.
\newblock Recurrent world models facilitate policy evolution.
\newblock In \emph{Advances in Neural Information Processing Systems
  (NeurIPS)}, volume~31, 2018.

\bibitem[Hafner et~al.(2025{\natexlab{a}})Hafner, Pasukonis, Ba, and
  Lillicrap]{hafner2025dreamerv3}
Hafner, D., Pasukonis, J., Ba, J., and Lillicrap, T.
\newblock Mastering diverse control tasks through world models.
\newblock \emph{Nature}, 640\penalty0 (8059):\penalty0 647--653,
  2025{\natexlab{a}}.

\bibitem[Hafner et~al.(2025{\natexlab{b}})Hafner, Yan, and
  Lillicrap]{hafner2025dreamer4}
Hafner, D., Yan, W., and Lillicrap, T.
\newblock Training agents inside of scalable world models.
\newblock \emph{arXiv preprint arXiv:2509.24527}, 2025{\natexlab{b}}.

\bibitem[He et~al.(2025)He, Gao, Xiao, Zhang, Wang, Wang, Luo, He, Sobanbabu,
  Pan, Yi, Qu, Kitani, Hodgins, Fan, Zhu, Liu, and Shi]{he2025asap}
He, T., Gao, J., Xiao, W., Zhang, Y., Wang, Z., Wang, J., Luo, Z., He, G.,
  Sobanbabu, N., Pan, C., Yi, Z., Qu, G., Kitani, K., Hodgins, J.~K., Fan, L.,
  Zhu, Y., Liu, C., and Shi, G.
\newblock {ASAP}: Aligning simulation and real-world physics for learning agile
  humanoid whole-body skills.
\newblock In \emph{Robotics: Science and Systems (RSS)}, 2025.

\bibitem[Heo et~al.(2023)Heo, Lee, Lee, and Lim]{heo2023furniturebench}
Heo, M., Lee, Y., Lee, D., and Lim, J.~J.
\newblock {FurnitureBench}: Reproducible real-world benchmark for long-horizon
  complex manipulation.
\newblock In \emph{Robotics: Science and Systems (RSS)}, 2023.

\bibitem[Howe \& Cutkosky(1996)Howe and Cutkosky]{howe1996practical}
Howe, R.~D. and Cutkosky, M.~R.
\newblock Practical force-motion models for sliding manipulation.
\newblock \emph{The International Journal of Robotics Research}, 15\penalty0
  (6):\penalty0 557--572, 1996.
\newblock \doi{10.1177/027836499601500603}.

\bibitem[Howell et~al.(2022)Howell, Gileadi, Tunyasuvunakool, Zakka, Erez, and
  Tassa]{howell2022predictive}
Howell, T., Gileadi, N., Tunyasuvunakool, S., Zakka, K., Erez, T., and Tassa,
  Y.
\newblock Predictive sampling: Real-time behaviour synthesis with {MuJoCo}.
\newblock \emph{arXiv preprint arXiv:2212.00541}, 2022.

\bibitem[Hu et~al.(2026)Hu, Wang, Liu, Huang, Chen, Zhao, Tang, Shu, Jiang, Li,
  Wang, Su, Wang, and Yang]{hu2026fabricbench}
Hu, W., Wang, H., Liu, L., Huang, W., Chen, Y., Zhao, M., Tang, X., Shu, Z.,
  Jiang, L., Li, W., Wang, Z., Su, Z., Wang, H., and Yang, R.
\newblock {FabricBench}: A standardized policy benchmark for bimanual fabric
  manipulation with a contact-driven deformable simulator.
\newblock \emph{arXiv preprint arXiv:2611.31577}, 2026.

\bibitem[Huang et~al.(2024)Huang, Yang, and Guibas]{huang2024blenderalchemy}
Huang, I., Yang, G., and Guibas, L.
\newblock {BlenderAlchemy}: Editing {3D} graphics with vision-language models.
\newblock In \emph{European Conference on Computer Vision (ECCV)}, pp.\
  297--314, 2024.

\bibitem[Hure et~al.(2012)Hure, Roman, and Bico]{hure2012stamping}
Hure, J., Roman, B., and Bico, J.
\newblock Stamping and wrinkling of elastic plates.
\newblock \emph{Physical Review Letters}, 109\penalty0 (5):\penalty0 054302,
  2012.

\bibitem[Jatavallabhula et~al.(2021)Jatavallabhula, Macklin, Golemo, Voleti,
  Petrini, Weiss, Considine, Parent-L{\'e}vesque, Xie, Erleben, Paull, Shkurti,
  Nowrouzezahrai, and Fidler]{jatavallabhula2021gradsim}
Jatavallabhula, K.~M., Macklin, M., Golemo, F., Voleti, V., Petrini, L., Weiss,
  M., Considine, B., Parent-L{\'e}vesque, J., Xie, K., Erleben, K., Paull, L.,
  Shkurti, F., Nowrouzezahrai, D., and Fidler, S.
\newblock {gradSim}: Differentiable simulation for system identification and
  visuomotor control.
\newblock In \emph{International Conference on Learning Representations
  (ICLR)}, 2021.

\bibitem[Jiang et~al.(2025)Jiang, Hsu, Zhang, Yu, Wang, and
  Li]{jiang2025phystwin}
Jiang, H., Hsu, H.-Y., Zhang, K., Yu, H.-N., Wang, S., and Li, Y.
\newblock {PhysTwin}: Physics-informed reconstruction and simulation of
  deformable objects from videos.
\newblock In \emph{IEEE/CVF International Conference on Computer Vision
  (ICCV)}, pp.\  7219--7230, 2025.

\bibitem[Jiang et~al.(2026)Jiang, Yuan, Liu, Lu, Cui, Liu, Cheng, Gao, Xu, and
  Zhao]{jiang2025galaxea}
Jiang, T., Yuan, T., Liu, Y., Lu, C., Cui, J., Liu, X., Cheng, S., Gao, J., Xu,
  H., and Zhao, H.
\newblock {Galaxea Open-World Dataset} and {G0} dual-system {VLA} model.
\newblock In \emph{IEEE International Conference on Robotics and Automation
  (ICRA)}, pp.\  20749--20756, 2026.

\bibitem[Jimenez et~al.(2024)Jimenez, Yang, Wettig, Yao, Pei, Press, and
  Narasimhan]{jimenez2024swebench}
Jimenez, C.~E., Yang, J., Wettig, A., Yao, S., Pei, K., Press, O., and
  Narasimhan, K.
\newblock {SWE-bench}: Can language models resolve real-world {GitHub} issues?
\newblock In \emph{International Conference on Learning Representations
  (ICLR)}, 2024.

\bibitem[Jimenez \& Luciani(1993)Jimenez and Luciani]{jimenez1993animation}
Jimenez, S. and Luciani, A.
\newblock Animation of interacting objects with collisions and prolonged
  contacts.
\newblock In \emph{Modeling in Computer Graphics}, pp.\  129--141. Springer,
  1993.

\bibitem[Jop et~al.(2006)Jop, Forterre, and Pouliquen]{jop2006constitutive}
Jop, P., Forterre, Y., and Pouliquen, O.
\newblock A constitutive law for dense granular flows.
\newblock \emph{Nature}, 441\penalty0 (7094):\penalty0 727--730, 2006.

\bibitem[Kepler(1609)]{kepler1609astronomia}
Kepler, J.
\newblock Astronomia nova, 1609.
\newblock English translation by William H. Donahue: \emph{New Astronomy},
  Cambridge University Press, 1992.

\bibitem[Kerbl et~al.(2023)Kerbl, Kopanas, Leimk{\"u}hler, and
  Drettakis]{kerbl2023gaussian}
Kerbl, B., Kopanas, G., Leimk{\"u}hler, T., and Drettakis, G.
\newblock {3D} {Gaussian} splatting for real-time radiance field rendering.
\newblock \emph{ACM Transactions on Graphics}, 42\penalty0 (4):\penalty0 1--14,
  2023.

\bibitem[Kharaz et~al.(2001)Kharaz, Gorham, and Salman]{kharaz2001oblique}
Kharaz, A.~H., Gorham, D.~A., and Salman, A.~D.
\newblock An experimental study of the elastic rebound of spheres.
\newblock \emph{Powder Technology}, 120\penalty0 (3):\penalty0 281--291, 2001.
\newblock \doi{10.1016/S0032-5910(01)00283-2}.

\bibitem[Khazatsky et~al.(2024)Khazatsky, Pertsch, Nair, Balakrishna, Dasari,
  Karamcheti, Nasiriany, Srirama, Chen, Ellis, et~al.]{khazatsky2024droid}
Khazatsky, A., Pertsch, K., Nair, S., Balakrishna, A., Dasari, S., Karamcheti,
  S., Nasiriany, S., Srirama, M.~K., Chen, L.~Y., Ellis, K., et~al.
\newblock {DROID}: A large-scale in-the-wild robot manipulation dataset.
\newblock In \emph{Robotics: Science and Systems (RSS)}, 2024.

\bibitem[Kim(1998)]{kim1998mind}
Kim, J.
\newblock \emph{Mind in a Physical World: An Essay on the Mind-Body Problem and
  Mental Causation}.
\newblock MIT Press, Cambridge, MA, 1998.
\newblock \doi{10.7551/mitpress/4629.001.0001}.

\bibitem[Kim et~al.(2026)Kim, Gao, Lin, Lin, Ge, Lam, Liang, Song, Liu, Finn,
  and Gu]{kim2026cosmospolicy}
Kim, M.~J., Gao, Y., Lin, T.-Y., Lin, Y.-C., Ge, Y., Lam, G., Liang, P., Song,
  S., Liu, M.-Y., Finn, C., and Gu, J.
\newblock {Cosmos Policy}: Fine-tuning video models for visuomotor control and
  planning.
\newblock In \emph{International Conference on Learning Representations
  (ICLR)}, 2026.

\bibitem[Koschier \& Bender(2017)Koschier and Bender]{koschier2017density}
Koschier, D. and Bender, J.
\newblock Density maps for improved {SPH} boundary handling.
\newblock In \emph{ACM SIGGRAPH / Eurographics Symposium on Computer Animation
  (SCA)}, pp.\  1--10, 2017.
\newblock \doi{10.1145/3099564.3099565}.

\bibitem[Kuhn(1962)]{kuhn1962structure}
Kuhn, T.~S.
\newblock \emph{The Structure of Scientific Revolutions}.
\newblock University of Chicago Press, Chicago, IL, 1962.

\bibitem[Kuindersma et~al.(2016)Kuindersma, Deits, Fallon, Valenzuela, Dai,
  Permenter, Koolen, Marion, and Tedrake]{kuindersma2016optimization}
Kuindersma, S., Deits, R., Fallon, M., Valenzuela, A., Dai, H., Permenter, F.,
  Koolen, T., Marion, P., and Tedrake, R.
\newblock Optimization-based locomotion planning, estimation, and control
  design for the {Atlas} humanoid robot.
\newblock \emph{Autonomous Robots}, 40\penalty0 (3):\penalty0 429--455, 2016.

\bibitem[Kumar et~al.(2026)Kumar, Khurana, and Narain]{kumar2026wrinkling}
Kumar, R., Khurana, S., and Narain, R.
\newblock Dynamic wrinkling on coarsely meshed cloth.
\newblock \emph{Computer Graphics Forum}, 2026.

\bibitem[Kut et~al.(2023)Kut, Pasowicz, and Stachowicz]{kut2023springback}
Kut, S., Pasowicz, G., and Stachowicz, F.
\newblock On the springback and load in three-point air bending of the
  {AW-2024} aluminium alloy sheet with {AW-1050A} aluminium cladding.
\newblock \emph{Materials}, 16\penalty0 (8):\penalty0 2945, 2023.
\newblock \doi{10.3390/ma16082945}.

\bibitem[Lakatos(1970)]{lakatos1970methodology}
Lakatos, I.
\newblock Falsification and the methodology of scientific research programmes.
\newblock In Lakatos, I. and Musgrave, A. (eds.), \emph{Criticism and the
  Growth of Knowledge}, pp.\  91--196. Cambridge University Press, Cambridge,
  UK, 1970.

\bibitem[Lamoureux et~al.(2025)Lamoureux, Ramananarivo, Melancon, and
  Gosselin]{lamoureux2025simulating}
Lamoureux, D., Ramananarivo, S., Melancon, D., and Gosselin, F.~P.
\newblock Simulating flow-induced reconfiguration by coupling corotational
  plate finite elements with a simplified pressure drag.
\newblock \emph{Extreme Mechanics Letters}, 74:\penalty0 102271, 2025.

\bibitem[Lazarus et~al.(2012)Lazarus, Florijn, and Reis]{lazarus2012geometry}
Lazarus, A., Florijn, H. C.~B., and Reis, P.~M.
\newblock Geometry-induced rigidity in nonspherical pressurized elastic shells.
\newblock \emph{Physical Review Letters}, 109:\penalty0 144301, 2012.
\newblock \doi{10.1103/PhysRevLett.109.144301}.

\bibitem[Lehman et~al.(2020)Lehman, Clune, Misevic, Adami, Altenberg, Beaulieu,
  Bentley, Bernard, Beslon, Bryson, et~al.]{lehman2020surprising}
Lehman, J., Clune, J., Misevic, D., Adami, C., Altenberg, L., Beaulieu, J.,
  Bentley, P.~J., Bernard, S., Beslon, G., Bryson, D.~M., et~al.
\newblock The surprising creativity of digital evolution: A collection of
  anecdotes from the evolutionary computation and artificial life research
  communities.
\newblock \emph{Artificial Life}, 26\penalty0 (2):\penalty0 274--306, 2020.
\newblock \doi{10.1162/artl_a_00319}.

\bibitem[Li et~al.(2026)Li, Zhang, Wei, Zhang, Yuan, Zhi, Li, Guo, Gao, Yang,
  and Zhang]{li2026omega0}
Li, Z., Zhang, Z., Wei, Y., Zhang, W., Yuan, X., Zhi, P., Li, G., Guo, X., Gao,
  F., Yang, J., and Zhang, S.
\newblock {$\omega$-0: A Latent Predictive World Action Model for Concurrent
  Humanoid Loco-Manipulation}.
\newblock \emph{arXiv preprint arXiv:2608.06375}, 2026.
\newblock \doi{10.48550/arXiv.2608.06375}.
\newblock URL \url{https://arxiv.org/abs/2608.06375}.

\bibitem[Liang et~al.(2023)Liang, Huang, Xia, Xu, Hausman, Ichter, Florence,
  and Zeng]{liang2023cap}
Liang, J., Huang, W., Xia, F., Xu, P., Hausman, K., Ichter, B., Florence, P.,
  and Zeng, A.
\newblock Code as policies: Language model programs for embodied control.
\newblock In \emph{IEEE International Conference on Robotics and Automation
  (ICRA)}, pp.\  9493--9500, 2023.

\bibitem[Liang et~al.(2026)Liang, Ku, Hui, Nie, and Chen]{liang2026visphyworld}
Liang, J., Ku, M., Hui, K.-H., Nie, P., and Chen, W.
\newblock {VisPhyWorld}: Probing physical reasoning via code-driven video
  reconstruction.
\newblock \emph{arXiv preprint arXiv:2602.13294}, 2026.

\bibitem[Lin(2026)]{lin2026scaling}
Lin, W.
\newblock Scaling long-running autonomous coding.
\newblock \url{https://cursor.com/blog/scaling-agents}, 2026.

\bibitem[Liu \& Shorinwa(2026)Liu and Shorinwa]{liu2026clap}
Liu, K. and Shorinwa, O.
\newblock {CLAP}: Cross-embodiment video world models are zero-shot physical
  simulators.
\newblock \emph{arXiv preprint arXiv:2608.27406}, 2026.

\bibitem[Lotter et~al.(2017)Lotter, Kreiman, and Cox]{lotter2017prednet}
Lotter, W., Kreiman, G., and Cox, D.
\newblock Deep predictive coding networks for video prediction and unsupervised
  learning.
\newblock In \emph{International Conference on Learning Representations
  (ICLR)}, 2017.

\bibitem[Lu et~al.(2024)Lu, Lu, Lange, Foerster, Clune, and
  Ha]{lu2024aiscientist}
Lu, C., Lu, C., Lange, R.~T., Foerster, J., Clune, J., and Ha, D.
\newblock The {AI} {S}cientist: Towards fully automated open-ended scientific
  discovery.
\newblock \emph{arXiv preprint arXiv:2408.06292}, 2024.

\bibitem[Lu et~al.(2026{\natexlab{a}})Lu, Lu, Lange, Yamada, Hu, Foerster, Ha,
  and Clune]{lu2026aiscientist}
Lu, C., Lu, C., Lange, R.~T., Yamada, Y., Hu, S., Foerster, J., Ha, D., and
  Clune, J.
\newblock Towards end-to-end automation of {AI} research.
\newblock \emph{Nature}, 651\penalty0 (8107):\penalty0 914--919,
  2026{\natexlab{a}}.

\bibitem[Lu et~al.(2026{\natexlab{b}})Lu, Fang, Lim, Wu, Wang, Chen, Qian,
  Liao, Chow, Kong, Huang, Yang, Yang, Huang, Liang, Wang, Wang, Li, Chen,
  Wang, Ooi, Shou, and Yan]{lu2026orbia}
Lu, D., Fang, G., Lim, H., Wu, Y., Wang, Y., Chen, H., Qian, S., Liao, Y.,
  Chow, W., Kong, L., Huang, T., Yang, Y., Yang, H., Huang, J., Liang, A.,
  Wang, Y., Wang, Z., Li, R., Chen, H., Wang, X., Ooi, W.~T., Shou, M.~Z., and
  Yan, S.
\newblock {Orbia}: Do generated videos form a consistent {3D} world?
\newblock \emph{arXiv preprint arXiv:2610.20693}, 2026{\natexlab{b}}.

\bibitem[Lyashenko et~al.(2026)Lyashenko, Willert, and
  Popov]{lyashenko2026oblique}
Lyashenko, I.~A., Willert, E., and Popov, V.~L.
\newblock Oblique frictional impact of a sphere on an elastic half-space:
  Numerically exact solution and experimental validation.
\newblock \emph{Spectrum of Mechanical Engineering and Operational Research},
  3\penalty0 (1):\penalty0 79--91, 2026.
\newblock \doi{10.31181/smeor31202655}.

\bibitem[Ma et~al.(2024)Ma, Wang, Guo, Sun, Tenenbaum, Rus, Gan, and
  Matusik]{ma2024bilevel}
Ma, P., Wang, T.-H., Guo, M., Sun, Z., Tenenbaum, J.~B., Rus, D., Gan, C., and
  Matusik, W.
\newblock {LLM} and simulation as bilevel optimizers: A new paradigm to advance
  physical scientific discovery.
\newblock In \emph{International Conference on Machine Learning (ICML)}, pp.\
  33940--33962, 2024.

\bibitem[Macklin \& M{\"u}ller(2013)Macklin and M{\"u}ller]{macklin2013pbf}
Macklin, M. and M{\"u}ller, M.
\newblock Position based fluids.
\newblock \emph{ACM Transactions on Graphics}, 32\penalty0 (4):\penalty0 1--12,
  2013.
\newblock \doi{10.1145/2461912.2461984}.

\bibitem[Masterjohn et~al.(2022)Masterjohn, Guoy, Shepherd, and
  Castro]{masterjohn2022velocity}
Masterjohn, J., Guoy, D., Shepherd, J., and Castro, A.
\newblock Velocity level approximation of pressure field contact patches.
\newblock \emph{IEEE Robotics and Automation Letters}, 7\penalty0 (4):\penalty0
  11593--11600, 2022.

\bibitem[Mathieu et~al.(2016)Mathieu, Couprie, and LeCun]{mathieu2016deep}
Mathieu, M., Couprie, C., and LeCun, Y.
\newblock Deep multi-scale video prediction beyond mean square error.
\newblock In \emph{International Conference on Learning Representations
  (ICLR)}, 2016.

\bibitem[Mora et~al.(2025)Mora, Pugno, and Misseroni]{mora2025viscoelastic}
Mora, S., Pugno, N.~M., and Misseroni, D.
\newblock Programming the energy landscape of {3D}-printed {Kresling} origami
  via crease geometry and viscosity.
\newblock \emph{Extreme Mechanics Letters}, 77:\penalty0 102314, 2025.
\newblock \doi{10.1016/j.eml.2025.102314}.

\bibitem[Moreno-Mateos \& Steinmann(2024)Moreno-Mateos and
  Steinmann]{moreno2024soft}
Moreno-Mateos, M.~A. and Steinmann, P.
\newblock Crosslinking degree variations enable programming and controlling
  soft fracture via sideways cracking.
\newblock \emph{npj Computational Materials}, 10\penalty0 (1):\penalty0 282,
  2024.
\newblock \doi{10.1038/s41524-024-01489-y}.

\bibitem[Murphy(2026)]{murphy2026modeldiscovery}
Murphy, K.
\newblock {Model Discovery Agent}: {LLM}-assisted {Bayesian} experiment design
  for data-efficient discovery of mechanistic world models.
\newblock \emph{arXiv preprint arXiv:2608.09696}, 2026.

\bibitem[Nagel \& Pederson(1973)Nagel and Pederson]{nagel1973spice}
Nagel, L.~W. and Pederson, D.~O.
\newblock {SPICE} ({Simulation Program with Integrated Circuit Emphasis}).
\newblock Technical Report UCB/ERL M382, University of California, Berkeley,
  1973.

\bibitem[Narain et~al.(2013)Narain, Pfaff, and O'Brien]{narain2013folding}
Narain, R., Pfaff, T., and O'Brien, J.~F.
\newblock Folding and crumpling adaptive sheets.
\newblock \emph{ACM Transactions on Graphics}, 32\penalty0 (4):\penalty0 1--8,
  2013.

\bibitem[Newton(1687)]{newton1687principia}
Newton, I.
\newblock \emph{Philosophi{\ae} Naturalis Principia Mathematica}.
\newblock Royal Society, London, 1687.

\bibitem[Novikov et~al.(2025)Novikov, V{\~u}, Eisenberger, Dupont, Huang,
  Wagner, Shirobokov, Kozlovskii, Ruiz, Mehrabian, Kumar, See, Chaudhuri,
  Holland, Davies, Nowozin, Kohli, and Balog]{novikov2025alphaevolve}
Novikov, A., V{\~u}, N., Eisenberger, M., Dupont, E., Huang, P.-S., Wagner,
  A.~Z., Shirobokov, S., Kozlovskii, B., Ruiz, F. J.~R., Mehrabian, A., Kumar,
  M.~P., See, A., Chaudhuri, S., Holland, G., Davies, A., Nowozin, S., Kohli,
  P., and Balog, M.
\newblock {AlphaEvolve}: A coding agent for scientific and algorithmic
  discovery.
\newblock \emph{arXiv preprint arXiv:2506.13131}, 2025.

\bibitem[{NVIDIA}(2025)]{nvidia2025cosmos}
{NVIDIA}.
\newblock {Cosmos} world foundation model platform for physical {AI}.
\newblock \emph{arXiv preprint arXiv:2501.03575}, 2025.

\bibitem[{NVIDIA}(2026{\natexlab{a}})]{nvidia2026cosmos3}
{NVIDIA}.
\newblock {Cosmos 3}: Omnimodal world models for physical {AI}.
\newblock \emph{arXiv preprint arXiv:2606.02800}, 2026{\natexlab{a}}.

\bibitem[{NVIDIA}(2026{\natexlab{b}})]{nvidia2026gr00tn17}
{NVIDIA}.
\newblock {NVIDIA} {Isaac} {GR00T} {N1.7}: A foundation model for generalist
  robots.
\newblock \url{https://github.com/NVIDIA/Isaac-GR00T}, 2026{\natexlab{b}}.
\newblock Release n1.7.

\bibitem[{NVIDIA} et~al.(2025){NVIDIA}, Bjorck, Casta{\~n}eda, Cherniadev, Da,
  Ding, Fan, Fang, Fox, Hu, Huang, Jang, Jiang, Kautz, Kundalia, Lao, Li, Lin,
  Lin, Liu, Llontop, Magne, Mandlekar, Narayan, Nasiriany, Reed, Tan, Wang,
  Wang, Wang, Wang, Xiang, Xie, Xu, Xu, Ye, Yu, Zhang, Zhang, Zhao, Zheng, and
  Zhu]{nvidia2025gr00t}
{NVIDIA}, Bjorck, J., Casta{\~n}eda, F., Cherniadev, N., Da, X., Ding, R., Fan,
  L.~J., Fang, Y., Fox, D., Hu, F., Huang, S., Jang, J., Jiang, Z., Kautz, J.,
  Kundalia, K., Lao, L., Li, Z., Lin, Z., Lin, K., Liu, G., Llontop, E., Magne,
  L., Mandlekar, A., Narayan, A., Nasiriany, S., Reed, S., Tan, Y.~L., Wang,
  G., Wang, Z., Wang, J., Wang, Q., Xiang, J., Xie, Y., Xu, Y., Xu, Z., Ye, S.,
  Yu, Z., Zhang, A., Zhang, H., Zhao, Y., Zheng, R., and Zhu, Y.
\newblock {GR00T} {N1}: An open foundation model for generalist humanoid
  robots.
\newblock \emph{arXiv preprint arXiv:2503.14734}, 2025.

\bibitem[Oberkampf \& Trucano(2002)Oberkampf and
  Trucano]{oberkampf2002verification}
Oberkampf, W.~L. and Trucano, T.~G.
\newblock Verification and validation in computational fluid dynamics.
\newblock \emph{Progress in Aerospace Sciences}, 38\penalty0 (3):\penalty0
  209--272, 2002.

\bibitem[Oh et~al.(2015)Oh, Guo, Lee, Lewis, and Singh]{oh2015action}
Oh, J., Guo, X., Lee, H., Lewis, R.~L., and Singh, S.
\newblock Action-conditional video prediction using deep networks in {Atari}
  games.
\newblock In \emph{Advances in Neural Information Processing Systems
  (NeurIPS)}, volume~28, 2015.

\bibitem[Oller et~al.(2026)Oller, Dang, and Fazeli]{oller2025hydrosoft}
Oller, M., Dang, A., and Fazeli, N.
\newblock Hydrosoft: Non-holonomic hydroelastic models for compliant tactile
  manipulation.
\newblock In \emph{IEEE International Conference on Robotics and Automation
  (ICRA)}, pp.\  1338--1345, 2026.

\bibitem[{Open X-Embodiment Collaboration}(2024)]{openx2023}
{Open X-Embodiment Collaboration}.
\newblock {Open X-Embodiment}: Robotic learning datasets and {RT-X} models.
\newblock In \emph{IEEE International Conference on Robotics and Automation
  (ICRA)}, pp.\  6892--6903, 2024.

\bibitem[{OpenAI}(2024)]{openai2024o1}
{OpenAI}.
\newblock {OpenAI} o1 system card.
\newblock \emph{arXiv preprint arXiv:2412.16720}, 2024.

\bibitem[Pfrommer et~al.(2020)Pfrommer, Halm, and
  Posa]{pfrommer2020contactnets}
Pfrommer, S., Halm, M., and Posa, M.
\newblock {ContactNets}: Learning discontinuous contact dynamics with smooth,
  implicit representations.
\newblock In \emph{Conference on Robot Learning (CoRL)}, pp.\  2279--2291,
  2020.

\bibitem[Phaal \& Calladine(1992)Phaal and Calladine]{phaal1992shell2}
Phaal, R. and Calladine, C.~R.
\newblock A simple class of finite elements for plate and shell problems. {II}:
  An element for thin shells, with only translational degrees of freedom.
\newblock \emph{International Journal for Numerical Methods in Engineering},
  35\penalty0 (5):\penalty0 979--996, 1992.
\newblock \doi{10.1002/nme.1620350503}.

\bibitem[{Physical Intelligence}(2025)]{pifoundation2025droid}
{Physical Intelligence}.
\newblock {OpenPI} models and the {$\pi_{0.5}$}-{DROID} checkpoint.
\newblock \url{https://github.com/Physical-Intelligence/openpi}, 2025.

\bibitem[Popper(1959)]{popper1959logic}
Popper, K.~R.
\newblock \emph{The Logic of Scientific Discovery}.
\newblock Hutchinson, London, UK, 1959.

\bibitem[Posner et~al.(2026)Posner, Lei, and
  Sch{\"o}lkopf]{posner2026mechanistic}
Posner, I., Lei, A., and Sch{\"o}lkopf, B.
\newblock From observation to insight: Mechanistic world models and the quest
  for autonomous discovery.
\newblock \emph{arXiv preprint arXiv:2607.12474}, 2026.

\bibitem[Qiu et~al.(2026)Qiu, Zhang, Cygan, and Hughes]{qiu2026vid2sid}
Qiu, K., Zhang, Y., Cygan, M., and Hughes, J.
\newblock {Vid2Sid}: Videos can help close the {Sim2Real} gap.
\newblock \emph{arXiv preprint arXiv:2602.19359}, 2026.

\bibitem[Ranzato et~al.(2014)Ranzato, Szlam, Bruna, Mathieu, Collobert, and
  Chopra]{ranzato2014video}
Ranzato, M., Szlam, A., Bruna, J., Mathieu, M., Collobert, R., and Chopra, S.
\newblock Video (language) modeling: A baseline for generative models of
  natural videos.
\newblock \emph{arXiv preprint arXiv:1412.6604}, 2014.

\bibitem[Roels et~al.(2026)Roels, {Costa Cornell{\`a}}, and
  Brancart]{roels2025elastomer}
Roels, E., {Costa Cornell{\`a}}, A., and Brancart, J.
\newblock A standardized framework for elastomer characterization in soft
  robotics.
\newblock \emph{Advanced Intelligent Systems}, 8\penalty0 (3):\penalty0
  e202500699, 2026.
\newblock \doi{10.1002/aisy.202500699}.

\bibitem[Romera-Paredes et~al.(2024)Romera-Paredes, Barekatain, Novikov, Balog,
  Kumar, Dupont, Ruiz, Ellenberg, Wang, Fawzi, Kohli, and
  Fawzi]{romeraparedes2024funsearch}
Romera-Paredes, B., Barekatain, M., Novikov, A., Balog, M., Kumar, M.~P.,
  Dupont, E., Ruiz, F. J.~R., Ellenberg, J.~S., Wang, P., Fawzi, O., Kohli, P.,
  and Fawzi, A.
\newblock Mathematical discoveries from program search with large language
  models.
\newblock \emph{Nature}, 625\penalty0 (7995):\penalty0 468--475, 2024.

\bibitem[Sanchez-Gonzalez et~al.(2018)Sanchez-Gonzalez, Heess, Springenberg,
  Merel, Riedmiller, Hadsell, and Battaglia]{sanchezgonzalez2018graph}
Sanchez-Gonzalez, A., Heess, N., Springenberg, J.~T., Merel, J., Riedmiller,
  M., Hadsell, R., and Battaglia, P.
\newblock Graph networks as learnable physics engines for inference and
  control.
\newblock In \emph{International Conference on Machine Learning (ICML)}, pp.\
  4470--4479, 2018.

\bibitem[Sanchez-Gonzalez et~al.(2020)Sanchez-Gonzalez, Godwin, Pfaff, Ying,
  Leskovec, and Battaglia]{sanchezgonzalez2020gns}
Sanchez-Gonzalez, A., Godwin, J., Pfaff, T., Ying, R., Leskovec, J., and
  Battaglia, P.
\newblock Learning to simulate complex physics with graph networks.
\newblock In \emph{International Conference on Machine Learning (ICML)}, pp.\
  8459--8468, 2020.

\bibitem[Schmidt \& Lipson(2009)Schmidt and Lipson]{schmidt2009distilling}
Schmidt, M. and Lipson, H.
\newblock Distilling free-form natural laws from experimental data.
\newblock \emph{Science}, 324\penalty0 (5923):\penalty0 81--85, 2009.

\bibitem[Schouveiler \& Boudaoud(2006)Schouveiler and
  Boudaoud]{schouveiler2006rolling}
Schouveiler, L. and Boudaoud, A.
\newblock The rolling up of sheets in a steady flow.
\newblock \emph{Journal of Fluid Mechanics}, 563:\penalty0 71--80, 2006.
\newblock \doi{10.1017/S0022112006000851}.

\bibitem[Shi et~al.(2026)Shi, Yang, Chao, Wan, Shao, Lei, Qian, Le, Chaudhari,
  Daniilidis, Wen, and Jayaraman]{shi2026maestro}
Shi, J., Yang, R., Chao, K., Wan, S.~B., Shao, Y., Lei, J., Qian, J., Le, L.,
  Chaudhari, P., Daniilidis, K., Wen, C., and Jayaraman, D.
\newblock {MAESTRO}: Orchestrating robotics modules with coding agents for
  zero-shot generalist robots.
\newblock In \emph{Conference on Robot Learning (CoRL)}, 2026.

\bibitem[Shojaee et~al.(2025)Shojaee, Meidani, Gupta, {Barati Farimani}, and
  Reddy]{shojaee2025llmsr}
Shojaee, P., Meidani, K., Gupta, S., {Barati Farimani}, A., and Reddy, C.~K.
\newblock {LLM-SR}: Scientific equation discovery via programming with large
  language models.
\newblock In \emph{International Conference on Learning Representations
  (ICLR)}, 2025.

\bibitem[Simatos et~al.(2025)Simatos, Tsintzira, Chatziathanasiou, and
  Polygerinos]{simatos2025inflatable}
Simatos, O., Tsintzira, K., Chatziathanasiou, G.~M., and Polygerinos, P.
\newblock A unified framework for soft inflatable fabric actuators.
\newblock \emph{Scientific Reports}, 15\penalty0 (1):\penalty0 41629, 2025.
\newblock \doi{10.1038/s41598-025-25643-8}.

\bibitem[Skamarock et~al.(2019)Skamarock, Klemp, Dudhia, Gill, Liu, Berner,
  Wang, Powers, Duda, Barker, and Huang]{skamarock2019wrf}
Skamarock, W.~C., Klemp, J.~B., Dudhia, J., Gill, D.~O., Liu, Z., Berner, J.,
  Wang, W., Powers, J.~G., Duda, M.~G., Barker, D.~M., and Huang, X.-Y.
\newblock A description of the {Advanced Research WRF} model version 4.
\newblock NCAR Technical Note NCAR/TN-556+STR, National Center for Atmospheric
  Research, 2019.

\bibitem[Sperl et~al.(2022)Sperl, S{\'a}nchez-Banderas, Li, Wojtan, and
  Otaduy]{sperl2022yarn}
Sperl, G., S{\'a}nchez-Banderas, R.~M., Li, M., Wojtan, C., and Otaduy, M.~A.
\newblock Estimation of yarn-level simulation models for production fabrics.
\newblock \emph{ACM Transactions on Graphics}, 41\penalty0 (4):\penalty0
  65:1--65:15, 2022.
\newblock \doi{10.1145/3528223.3530167}.

\bibitem[Sutton(1991)]{sutton1991dyna}
Sutton, R.~S.
\newblock {Dyna}, an integrated architecture for learning, planning, and
  reacting.
\newblock \emph{ACM SIGART Bulletin}, 2\penalty0 (4):\penalty0 160--163, 1991.
\newblock \doi{10.1145/122344.122377}.

\bibitem[Swanson et~al.(2025)Swanson, Wu, Bulaong, Pak, and
  Zou]{swanson2025virtuallab}
Swanson, K., Wu, W., Bulaong, N.~L., Pak, J.~E., and Zou, J.
\newblock The {Virtual Lab} of {AI} agents designs new {SARS-CoV-2} nanobodies.
\newblock \emph{Nature}, 646\penalty0 (8085):\penalty0 716--723, 2025.
\newblock \doi{10.1038/s41586-025-09442-9}.

\bibitem[Tang et~al.(2026)Tang, Zhang, Yang, Yan, Zhou, Mao, Han, Cao, Xu, He,
  Fu, Feng, and Huang]{tang2026video2world}
Tang, J., Zhang, Z., Yang, J., Yan, Y., Zhou, K., Mao, L., Han, R., Cao, J.,
  Xu, W., He, L., Fu, M., Feng, F., and Huang, B.
\newblock {Video2World}: Benchmarking coding agents for interactive world
  modeling from embodied videos.
\newblock \emph{arXiv preprint arXiv:2610.04432}, 2026.

\bibitem[Tassa et~al.(2012)Tassa, Erez, and Todorov]{tassa2012synthesis}
Tassa, Y., Erez, T., and Todorov, E.
\newblock Synthesis and stabilization of complex behaviors through online
  trajectory optimization.
\newblock In \emph{IEEE/RSJ International Conference on Intelligent Robots and
  Systems (IROS)}, pp.\  4906--4913, 2012.

\bibitem[{The Newton Contributors}(2025)]{newton2025}
{The Newton Contributors}.
\newblock {Newton}: {GPU}-accelerated physics simulation for robotics and
  simulation research.
\newblock \url{https://github.com/newton-physics/newton}, 2025.

\bibitem[Todorov et~al.(2012)Todorov, Erez, and Tassa]{todorov2012mujoco}
Todorov, E., Erez, T., and Tassa, Y.
\newblock {MuJoCo}: A physics engine for model-based control.
\newblock In \emph{IEEE/RSJ International Conference on Intelligent Robots and
  Systems (IROS)}, pp.\  5026--5033, 2012.

\bibitem[{Trossen Robotics Community}(2025)]{trossen2025tshirt}
{Trossen Robotics Community}.
\newblock {aloha\_fold\_tshirt}.
\newblock
  \url{https://huggingface.co/datasets/TrossenRoboticsCommunity/aloha_fold_tshirt},
  2025.
\newblock Hugging Face dataset.

\bibitem[Tuna et~al.(2026)Tuna, Frey, Fu, Patterson, Xu, Fallon, Cadena, and
  Hutter]{tuna2026grandtour}
Tuna, T., Frey, J., Fu, L. F.~T., Patterson, K., Xu, T., Fallon, M., Cadena,
  C., and Hutter, M.
\newblock {GrandTour}: A legged robotics dataset in the wild for multi-modal
  perception and state estimation.
\newblock \emph{The International Journal of Robotics Research}, 2026.
\newblock \doi{10.1177/02783649261480737}.
\newblock Online first.

\bibitem[Udrescu \& Tegmark(2020)Udrescu and Tegmark]{udrescu2020aifeynman}
Udrescu, S.-M. and Tegmark, M.
\newblock {AI Feynman}: A physics-inspired method for symbolic regression.
\newblock \emph{Science Advances}, 6\penalty0 (16):\penalty0 eaay2631, 2020.
\newblock \doi{10.1126/sciadv.aay2631}.

\bibitem[{Unitree Robotics}(2026)]{unitree2026wbt}
{Unitree Robotics}.
\newblock {UnifoLM\_WBT\_Dataset V1.0}.
\newblock
  \url{https://huggingface.co/collections/unitreerobotics/unifolm-wbt-dataset-v10},
  2026.
\newblock Hugging Face collection.

\bibitem[Virk et~al.(2026)Virk, Edds, Xia, and Zhang]{virk2026swarmresearch}
Virk, Y., Edds, Z., Xia, C.~S., and Zhang, L.
\newblock {SwarmResearch}: Orchestrating coding agents for open-ended
  discovery.
\newblock \emph{arXiv preprint arXiv:2607.02807}, 2026.

\bibitem[Walke et~al.(2023)Walke, Black, Lee, Kim, Du, Zheng, Zhao,
  Hansen-Estruch, Vuong, He, Myers, Fang, Finn, and
  Levine]{walke2023bridgedata}
Walke, H., Black, K., Lee, A., Kim, M.~J., Du, M., Zheng, C., Zhao, T.,
  Hansen-Estruch, P., Vuong, Q., He, A., Myers, V., Fang, K., Finn, C., and
  Levine, S.
\newblock {BridgeData V2}: A dataset for robot learning at scale.
\newblock In \emph{Conference on Robot Learning (CoRL)}, pp.\  1723--1736,
  2023.

\bibitem[Waltersson \& Karayiannidis(2024)Waltersson and
  Karayiannidis]{waltersson2024planar}
Waltersson, G.~A. and Karayiannidis, Y.
\newblock Planar friction modeling with {LuGre} dynamics and limit surfaces.
\newblock \emph{IEEE Transactions on Robotics}, 40:\penalty0 3166--3180, 2024.
\newblock \doi{10.1109/TRO.2024.3410455}.

\bibitem[Wang et~al.(2024)Wang, Xian, Chen, Wang, Wang, Fragkiadaki, Erickson,
  Held, and Gan]{wang2024robogen}
Wang, Y., Xian, Z., Chen, F., Wang, T.-H., Wang, Y., Fragkiadaki, K., Erickson,
  Z., Held, D., and Gan, C.
\newblock {RoboGen}: Towards unleashing infinite data for automated robot
  learning via generative simulation.
\newblock In \emph{International Conference on Machine Learning (ICML)}, pp.\
  51936--51983, 2024.

\bibitem[Wang et~al.(2004)Wang, Bovik, Sheikh, and Simoncelli]{wang2004ssim}
Wang, Z., Bovik, A.~C., Sheikh, H.~R., and Simoncelli, E.~P.
\newblock Image quality assessment: From error visibility to structural
  similarity.
\newblock \emph{IEEE Transactions on Image Processing}, 13\penalty0
  (4):\penalty0 600--612, 2004.

\bibitem[Weinberg(1992)]{weinberg1992dreams}
Weinberg, S.
\newblock \emph{Dreams of a Final Theory}.
\newblock Pantheon Books, New York, NY, 1992.

\bibitem[Wicke et~al.(2005)Wicke, Steinemann, and Gross]{wicke2005shells}
Wicke, M., Steinemann, D., and Gross, M.
\newblock Efficient animation of point-sampled thin shells.
\newblock \emph{Computer Graphics Forum}, 24\penalty0 (3):\penalty0 667--676,
  2005.

\bibitem[Wigner(1964)]{wigner1964events}
Wigner, E.~P.
\newblock Events, laws of nature, and invariance principles.
\newblock \emph{Science}, 145\penalty0 (3636):\penalty0 995--999, 1964.
\newblock \doi{10.1126/science.145.3636.995}.

\bibitem[Wu et~al.(2025)Wu, Liu, Xie, Wang, Li, Yang, Li, Zhu, Wu, Liu,
  et~al.]{wu2025robocoin}
Wu, S., Liu, X., Xie, S., Wang, P., Li, X., Yang, B., Li, Z., Zhu, K., Wu, H.,
  Liu, Y., et~al.
\newblock {RoboCOIN}: An open-sourced bimanual robotic data collection for
  integrated manipulation.
\newblock \emph{arXiv preprint arXiv:2511.17441}, 2025.

\bibitem[Xiao et~al.(2025)Xiao, Lan, Zhou, Ouyang, Yang, Zeng, and
  Pan]{xiao2025worldmem}
Xiao, Z., Lan, Y., Zhou, Y., Ouyang, W., Yang, S., Zeng, Y., and Pan, X.
\newblock {WorldMem}: Long-term consistent world simulation with memory.
\newblock In \emph{Advances in Neural Information Processing Systems
  (NeurIPS)}, volume~38, 2025.
\newblock \doi{10.52202/085713-1659}.

\bibitem[Yamada et~al.(2025)Yamada, Lange, Lu, Hu, Lu, Foerster, Clune, and
  Ha]{yamada2025aiscientistv2}
Yamada, Y., Lange, R.~T., Lu, C., Hu, S., Lu, C., Foerster, J., Clune, J., and
  Ha, D.
\newblock The {AI} {S}cientist-v2: Workshop-level automated scientific
  discovery via agentic tree search.
\newblock \emph{arXiv preprint arXiv:2504.08066}, 2025.

\bibitem[Yang et~al.(2024)Yang, Jimenez, Wettig, Lieret, Yao, Narasimhan, and
  Press]{yang2024sweagent}
Yang, J., Jimenez, C.~E., Wettig, A., Lieret, K., Yao, S., Narasimhan, K., and
  Press, O.
\newblock {SWE-agent}: Agent-computer interfaces enable automated software
  engineering.
\newblock In \emph{Advances in Neural Information Processing Systems
  (NeurIPS)}, volume~37, pp.\  50528--50652, 2024.

\bibitem[Ye et~al.(2026)Ye, Ge, Zheng, Gao, Yu, Kurian, Indupuru, Tan, Zhu,
  Xiang, Malik, Lee, Liang, Ranawaka, Gu, Xu, Wang, Hu, Narayan, Bjorck, Wang,
  Kim, Niu, Zheng, Xie, Wu, Wang, Julian, Xu, Du, Chebotar, Reed, Kautz, Zhu,
  Fan, and Jang]{ye2026dreamzero}
Ye, S., Ge, Y., Zheng, K., Gao, S., Yu, S., Kurian, G., Indupuru, S., Tan,
  Y.~L., Zhu, C., Xiang, J., Malik, A., Lee, K., Liang, W., Ranawaka, N., Gu,
  J., Xu, Y., Wang, G., Hu, F., Narayan, A., Bjorck, J., Wang, J., Kim, G.,
  Niu, D., Zheng, R., Xie, Y., Wu, J., Wang, Q., Julian, R., Xu, D., Du, Y.,
  Chebotar, Y., Reed, S., Kautz, J., Zhu, Y., Fan, L., and Jang, J.
\newblock World action models are zero-shot policies.
\newblock In \emph{Conference on Robot Learning (CoRL)}, 2026.

\bibitem[Yu et~al.(2025)Yu, Liang, Ho, and Ren]{yu2025satlution}
Yu, C., Liang, R., Ho, C.-T., and Ren, H.
\newblock Autonomous code evolution meets {NP}-completeness.
\newblock \emph{arXiv preprint arXiv:2509.07367}, 2025.

\bibitem[Yu et~al.(2016)Yu, Bauza, Fazeli, and Rodriguez]{yu2016more}
Yu, K.-T., Bauza, M., Fazeli, N., and Rodriguez, A.
\newblock More than a million ways to be pushed: A high-fidelity experimental
  dataset of planar pushing.
\newblock In \emph{IEEE/RSJ International Conference on Intelligent Robots and
  Systems (IROS)}, pp.\  30--37, 2016.
\newblock \doi{10.1109/IROS.2016.7758091}.

\bibitem[Yu et~al.(2023)Yu, Gileadi, Fu, Kirmani, Lee, Arenas, Chiang, Erez,
  Hasenclever, Humplik, Ichter, Xiao, Xu, Zeng, Zhang, Heess, Sadigh, Tan,
  Tassa, and Xia]{yu2023l2r}
Yu, W., Gileadi, N., Fu, C., Kirmani, S., Lee, K.-H., Arenas, M.~G., Chiang,
  H.-T.~L., Erez, T., Hasenclever, L., Humplik, J., Ichter, B., Xiao, T., Xu,
  P., Zeng, A., Zhang, T., Heess, N., Sadigh, D., Tan, J., Tassa, Y., and Xia,
  F.
\newblock Language to rewards for robotic skill synthesis.
\newblock In \emph{Conference on Robot Learning (CoRL)}, pp.\  374--404, 2023.

\bibitem[Zhang et~al.(2025)Zhang, Li, Hauser, and Li]{zhang2025pgnd}
Zhang, K., Li, B., Hauser, K., and Li, Y.
\newblock Particle-grid neural dynamics for learning deformable object models
  from {RGB-D} videos.
\newblock In \emph{Robotics: Science and Systems (RSS)}, 2025.

\bibitem[Zhang et~al.(2024)Zhang, Xiong, Yang, Casas, Hu, and
  Urtasun]{zhang2024copilot4d}
Zhang, L., Xiong, Y., Yang, Z., Casas, S., Hu, R., and Urtasun, R.
\newblock {Copilot4D}: Learning unsupervised world models for autonomous
  driving via discrete diffusion.
\newblock In \emph{International Conference on Learning Representations
  (ICLR)}, 2024.

\bibitem[Zhang et~al.(2018)Zhang, Isola, Efros, Shechtman, and
  Wang]{zhang2018lpips}
Zhang, R., Isola, P., Efros, A.~A., Shechtman, E., and Wang, O.
\newblock The unreasonable effectiveness of deep features as a perceptual
  metric.
\newblock In \emph{IEEE/CVF Conference on Computer Vision and Pattern
  Recognition (CVPR)}, pp.\  586--595, 2018.

\bibitem[Zhao et~al.(2023)Zhao, Kumar, Levine, and Finn]{zhao2023aloha}
Zhao, T.~Z., Kumar, V., Levine, S., and Finn, C.
\newblock Learning fine-grained bimanual manipulation with low-cost hardware.
\newblock In \emph{Robotics: Science and Systems (RSS)}, 2023.

\bibitem[Zhao et~al.(2026)Zhao, Jing, Liu, Mao, Jha, Yang, Xue, Zakharov,
  Guizilini, and Wang]{zhao2025humanoideveryday}
Zhao, Z., Jing, H., Liu, X., Mao, J., Jha, A., Yang, H., Xue, R., Zakharov, S.,
  Guizilini, V., and Wang, Y.
\newblock {Humanoid Everyday}: A comprehensive robotic dataset for open-world
  humanoid manipulation.
\newblock In \emph{IEEE International Conference on Robotics and Automation
  (ICRA)}, pp.\  6415--6422, 2026.

\bibitem[Zhou et~al.(2023)Zhou, Dean, Srirama, Rajeswaran, Pari, Hatch, Jain,
  Yu, Abbeel, Pinto, Finn, and Gupta]{zhou2023toto}
Zhou, G., Dean, V., Srirama, M.~K., Rajeswaran, A., Pari, J., Hatch, K., Jain,
  A., Yu, T., Abbeel, P., Pinto, L., Finn, C., and Gupta, A.
\newblock Train offline, test online: A real robot learning benchmark.
\newblock In \emph{IEEE International Conference on Robotics and Automation
  (ICRA)}, pp.\  9197--9203, 2023.

\bibitem[Zitkovich et~al.(2023)Zitkovich, Yu, Xu, Xu, Xiao, Xia, Wu, Wohlhart,
  Welker, Wahid, Vuong, Vanhoucke, Tran, Soricut, Singh, Singh, Sermanet,
  Sanketi, Salazar, Ryoo, Reymann, Rao, Pertsch, Mordatch, Michalewski, Lu,
  Levine, Lee, Lee, Leal, Kuang, Kalashnikov, Julian, Joshi, Irpan, Ichter,
  Hsu, Herzog, Hausman, Gopalakrishnan, Fu, Florence, Finn, Dubey, Driess,
  Ding, Choromanski, Chen, Chebotar, Carbajal, Brown, Brohan, Arenas, and
  Han]{zitkovich2023rt2}
Zitkovich, B., Yu, T., Xu, S., Xu, P., Xiao, T., Xia, F., Wu, J., Wohlhart, P.,
  Welker, S., Wahid, A., Vuong, Q., Vanhoucke, V., Tran, H., Soricut, R.,
  Singh, A., Singh, J., Sermanet, P., Sanketi, P.~R., Salazar, G., Ryoo, M.~S.,
  Reymann, K., Rao, K., Pertsch, K., Mordatch, I., Michalewski, H., Lu, Y.,
  Levine, S., Lee, L., Lee, T.-W.~E., Leal, I., Kuang, Y., Kalashnikov, D.,
  Julian, R., Joshi, N.~J., Irpan, A., Ichter, B., Hsu, J., Herzog, A.,
  Hausman, K., Gopalakrishnan, K., Fu, C., Florence, P., Finn, C., Dubey,
  K.~A., Driess, D., Ding, T., Choromanski, K.~M., Chen, X., Chebotar, Y.,
  Carbajal, J., Brown, N., Brohan, A., Arenas, M.~G., and Han, K.
\newblock {RT-2}: Vision-language-action models transfer web knowledge to
  robotic control.
\newblock In \emph{Conference on Robot Learning (CoRL)}, pp.\  2165--2183,
  2023.

\bibitem[Zouari et~al.(2006)Zouari, Daniel, and Boisse]{zouari2006woven}
Zouari, B., Daniel, J.-L., and Boisse, P.
\newblock A woven reinforcement forming simulation method. {I}nfluence of the
  shear stiffness.
\newblock \emph{Computers \& Structures}, 84\penalty0 (5--6):\penalty0
  351--363, 2006.
\newblock \doi{10.1016/j.compstruc.2005.09.031}.

\end{thebibliography}
\end{document}